%% file: RankKV.tex
\documentclass{article}
\ifdefined\pdfminorversion\pdfminorversion=7\relax\fi
\usepackage{iclr2027_conference,times}

\usepackage{microtype}
\usepackage{graphicx}
\usepackage{float}
\usepackage{placeins}
\usepackage{subcaption}
\usepackage{booktabs}
\usepackage{tikz}
\usetikzlibrary{arrows.meta,positioning,calc}
\usepackage{multirow}
\usepackage{enumitem}
\usepackage{needspace}
\usepackage{colortbl}
\input{figures/paper_palette.tex}

\usepackage{amsmath}
\usepackage{amssymb}
\usepackage{mathtools}
\usepackage{amsthm}
\usepackage{algorithm}
\usepackage{algorithmic}


\usepackage{hyperref}
\usepackage{url}
\usepackage[capitalize,noabbrev]{cleveref}
\hypersetup{
  pdftitle={RankKV: Reversing the Matthew Split in KV Retention},
  pdfauthor={Guoli Wu and Zeyi Wen},
  colorlinks=true, linkcolor=blue!60!black, citecolor=blue!60!black, urlcolor=blue!60!black
}

\theoremstyle{plain}
\newtheorem{theorem}{Theorem}[section]
\newtheorem{proposition}[theorem]{Proposition}
\newtheorem{lemma}[theorem]{Lemma}

\theoremstyle{definition}
\newtheorem{definition}[theorem]{Definition}
\theoremstyle{remark}

\newcommand{\cO}{\mathcal{O}}
\DeclareMathOperator*{\argmax}{arg\,max}

\DeclareMathOperator{\Gini}{Gini}
\DeclareMathOperator{\IDF}{IDF}

\newcommand{\NDCG}{\mathrm{NDCG}}
\newcommand{\FRI}{\mathrm{FRI}}
\newcommand{\HtO}{H$_2$O}
\newcommand{\blankcell}{\mbox{---}}

\title{Reversing the Matthew Split in KV Retention}

\iclrfinalcopy
\newcommand{\rankkvauthor}[2]{%
  \parbox[t]{0.48\textwidth}{%
    \centering\normalfont\small
    {\large #1}\\[1pt]
    Hong Kong University of Science\\
    and Technology (Guangzhou)\\
    Guangzhou, China\\
    \href{mailto:#2}{\textcolor{black}{#2}}%
  }%
}

\author{%
  \rankkvauthor{Guoli Wu}{gwu260@connect.hkust-gz.edu.cn}%
  \rankkvauthor{Zeyi Wen\textsuperscript{*}}{wenzeyi@hkust-gz.edu.cn}%
}

\begin{document}
\maketitle

\begin{abstract}
  KV pairs are evicted once the cache exceeds its budget—a common practice in long-context serving. Existing compression methods default to greedy eviction on a single metric (e.g., accumulated attention). We observe that this greedy rule produces a bipolar “Matthew split” quality distribution: some retain or even surpass the uncompressed baseline, while others degrade significantly, so some answers markedly worsen. Motivated by this observation, we develop a training-free re-ranking post-process, named RankKV, which reallocates the host keep set using multiple criteria while retaining a minimum share of the host’s attention score. RankKV balances the two poles of this Matthew split, which we attribute to the local optimum induced by single-surrogate greedy eviction. Our experimental results show that behind mainstream compressors (e.g., H2O, SnapKV), the post-process yields a positive gain across a wide range of settings. RankKV maintains the host’s already-good prompts while substantially lifting the badly damaged ones. Moreover, it hot-plugs behind existing compressors at no training cost, and reverses this Matthew split. \looseness=1\relax Our code is available at \mbox{\url{https://github.com/WuGL-CS/RankKV}}.
\end{abstract}

\section{Introduction}
\label{sec:intro}

KV pairs are evicted once the cache exceeds its budget---a common practice in long-context serving.
Existing compression methods default to greedy eviction on a single metric (e.g., accumulated attention)~\citep{zhang2023h2o,li2024snapkv,cai2024pyramidkv,xiao2024streamingllm,zhong2024zigzagkv,ni2026dbudgetkv}.
Attention-based compressors retain positions used by the next-token predictor; removing high-attention positions can cause perplexity spikes~\citep{xiao2024streamingllm,zhang2023h2o}. The original compressor is the \emph{host} (or \emph{wrap}); its retention policy selects which KV positions remain.

\begin{figure}[t]
  \centering
  \includegraphics[width=0.84\linewidth]{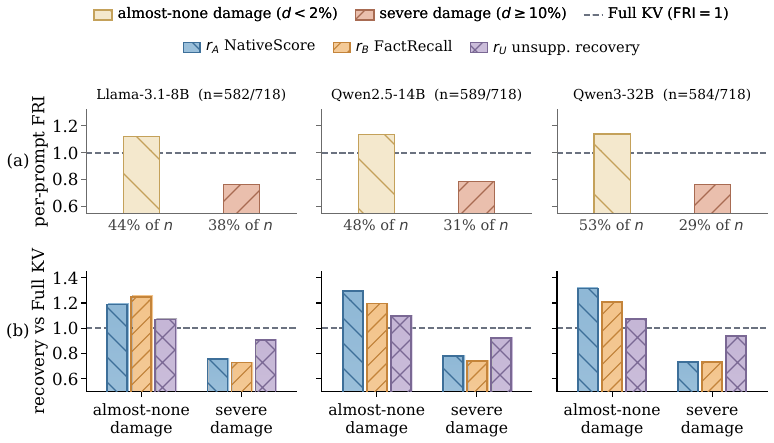}
  \caption{Attention-greedy \HtO{} ($B/T{=}0.5$) splits prompts into almost-none damage ($d{<}2\%$) and severe damage ($d{\ge}10\%$) versus Full KV---wrap only.
  (a)~Mean per-prompt FRI; x-axis percentages are bin shares of finite prompts; dashed line is Full KV ($\FRI{=}1$).
  (b)~Same prompts decomposed into NativeScore, FactRecall and unsupported-rate recovery $r_U$.
  One column per model---Llama-3.1-8B, Qwen2.5-14B, Qwen3-32B---each pooling QMSum, GovReport and arXiv (finite FRI $n{=}582/589/584$ of $718$).
  Per-task shares range 38--58\% almost-none damage vs.\ 22--48\% severe damage.}
  \label{fig:matthew}
\end{figure}

We observe that this greedy rule produces a bipolar “Matthew split” in output quality: some prompts preserve or even exceed the quality of the uncompressed baseline, whereas others degrade substantially. We use the term “Matthew split” to describe this uneven distribution of compression damage across prompts (\cref{fig:matthew}; host only), by analogy with the Matthew effect of cumulative advantage~\citep{merton1968matthew}.
The \emph{Full-Referenced Index} (FRI) is the geometric mean of recovery ratios for task quality (NativeScore), factual recall (FactRecall), and source support, each relative to the same model with an uncompressed cache (Full KV; \cref{sec:analysis}).
With \HtO{} at a 50\% budget, pooling QMSum, GovReport and arXiv \emph{within} each model, 44\% of Llama-3.1-8B prompts with finite FRI lose less than 2\% of Full-KV fidelity while 38\% lose 10\% or more; the corresponding shares are 48\%/31\% on Qwen2.5-14B and 53\%/29\% on Qwen3-32B.
The severe-damage group loses both task quality and factual recall. The source-support ratio $r_U$, termed \emph{unsupported-rate recovery}, stays closer to one; source support is one minus the fraction of output factual units absent from the source (\cref{fig:matthew}b).

\needspace{6\baselineskip}
Motivated by this observation, we develop a training-free re-ranking post-process, named RankKV, to find a trade-off among the two poles of this Matthew split, rather than a new compressor from scratch.
We attribute the Matthew split to the local optimum induced by single-surrogate greedy eviction.
Replacing attention by another single criterion is the other pole, not the remedy: discarding the host compressor's eviction policy altogether is likely to make quality worse.
The hard part is that intervention strength must be controllable---too strong a rewrite hurts already-healthy prompts; too weak a rewrite cannot lift the damaged tail.

To ensure controllable intervention, RankKV tunes a continuous coefficient under a floor on retained host attention, measured by a flat-discount set adaptation of \emph{normalized discounted cumulative gain} (NDCG)~\citep{jarvelin2002cumulated} (\cref{sec:constrained}). Retained positions have no ranking-dependent discount. Setting the intervention coefficient to zero recovers the host's original retention policy.
To escape single-score greed, it pairs that floor with a query-independent information-value score $v_i$: token rarity within the input blended with the cached value-vector $\ell_2$ norm at layer~0, and the norm alone at deeper layers (\cref{sec:info_score}).
Our experimental results show that behind mainstream compressors (e.g., \HtO{}, SnapKV; \cref{fig:architecture,fig:eviction_qual}), the post-process yields a positive gain across a wide range of settings.
RankKV maintains the host's already-good prompts while substantially lifting the badly damaged ones, hot-plugs at no training cost, and reverses this Matthew split.

\paragraph{Contributions.}
\begin{enumerate}[leftmargin=1.4em,itemsep=2pt,topsep=3pt]
  \item \textbf{Diagnosis.} The Matthew split is a structural failure of single-surrogate KV eviction: damage versus Full KV is bipolar, and the severe-damage bin drops both NativeScore and FactRecall (\cref{fig:matthew,sec:analysis}).
  \item \textbf{Method.} RankKV does not retune the attention surrogate or bucket size, but is a training-free post-process behind the host compressor that rewrites its keep set $S^*$ under an NDCG floor, with intervention strength that can adaptively recover the original retention policy (\cref{sec:method}).
  \item \textbf{Evidence.} Behind mainstream compressors, RankKV improves model-level task-averaged fidelity in the original summarization evaluation, while maintaining already-good prompts and lifting the damaged tail (\cref{sec:experiments}). We evaluate this redistributive trade together with overall performance.
\end{enumerate}
\section{Related Work}
\label{sec:related}

\paragraph{Attention-greedy eviction and budget allocation.}
Most KV cache compressors assume tokens with high attention mass are the most critical for generation. Policies like \HtO{}~\citep{zhang2023h2o}, Scissorhands~\citep{liu2023scissorhands}, SnapKV~\citep{li2024snapkv}, and StreamingLLM~\citep{xiao2024streamingllm} retain heavy hitters and local windows. Subsequent refinements modify the eviction statistic~\citep{oren2024tova,adnan2024keyformer,ge2024fastgen,chen2024nacl,cai2025rkv,tang2024quest,zhang2024cam,wan2025d2o} or reallocate the cache budget $\{B_\ell\}$ across layers and heads~\citep{cai2024pyramidkv,qin2025cake,feng2024adakv,xiao2025duoattention,zhong2024zigzagkv,ni2026dbudgetkv}. Yet, regardless of budget shape, these methods remain strictly attention-greedy within each bucket, leaving them vulnerable to structural blind spots when attention monopolies form.

\paragraph{Heterogeneous damage and long-context factuality.}
The failure mode of attention-greedy eviction is highly heterogeneous: damage is task- and prompt-dependent~\citep{chen2026pitfalls,liu2025holdonto,liu2025semanticintegrity}. While some prompts survive compression flawlessly, others suffer severe degradation in factual grounding~\citep{liu2024lostmiddle,xu2024retrieval}. Prior work traces this to rich-get-richer cumulative attention dynamics~\citep{gould2026countercausal} and structural-role bias~\citep{mandal2026adaptivefiltering}. We build on these observations by measuring factuality with a Full-KV-referenced index (FRI) and explicitly binning this heterogeneous damage per prompt.

\paragraph{Hot-plug post-processes and our positioning.}
Role-aware filters~\citep{mandal2026adaptivefiltering}, K-Norm heuristics and CAOTE~\citep{goel2025caote} refine token importance or candidate selection. Earlier, VATP~\citep{guo2024vatp} multiplied attention scores by value-vector $\ell_1$ norms for KV scoring, reflecting their complementary roles. CriticalKV~\citep{feng2025criticalkv} characterizes the tradeoff between retained attention mass and projected-value contributions through output-perturbation upper bounds, providing a theoretical basis for two-stage joint selection. RankKV also uses value information. To control its influence, we draw on FairSort~\citep{wu2025fairsort}, which uses binary search to improve provider fairness under an NDCG floor for each recommendation list. For each input and layer, we select the largest tested $\mu$ that preserves the required fraction of host attention. RankKV focuses on recovering damaged inputs while preserving overall utility. Our experiments compare overall fidelity and healthy--unhealthy tradeoffs on common hosts.

\paragraph{Orthogonal compression.}
RankKV operates purely on the logical retention policy, making it orthogonal to and composable with KV quantization~\citep{hooper2024kvquant,liu2024kivi}, learned memory~\citep{nawrot2024dynamic}, prompt compression~\citep{jiang2023llmlingua}, and paged memory management~\citep{kwon2023vllm}.

\section{Problem: Attention Monopoly}
\label{sec:analysis}

This section introduces the notation used throughout the paper, formally defines the Matthew split of \cref{fig:matthew} in the Full-referenced recoveries $r_A$, $r_B$, $r_U$ and their geometric mean $\FRI$, and formulates the post-process problem as a bounded rewrite of the attention-greedy keep set.

\paragraph{Setup.}
Consider one transformer layer at decoding step $t$ with $T$ cached positions and a budget $B<T$.
Following StreamingLLM and \HtO{}, the first $P$ sink tokens and the most recent $W$ tokens are never evicted; retention decisions concern the \emph{middle region} of $T{-}P{-}W$ positions and its budget $B_{\text{mid}}=B{-}P{-}W$ (we write $B$ for $B_{\text{mid}}$ when no confusion arises).
Each middle-region position $i$ carries two scores: the \textbf{attention score} $a_i\ge 0$ is the attention mass key $i$ has accumulated from all queries processed so far (prefill and decode), averaged over heads and min--max normalized to $[0,1]$ at every eviction event---the same statistic \HtO{} ranks by.
The \textbf{information-value score} $v_i\in[0,1]$ is a query-independent, training-free estimate of the unique content a position carries (\cref{sec:info_score}).

\paragraph{Fidelity metrics.}
We score every method $M$ against Full KV on the same prompts.
\textbf{NativeScore} (NS) is the task's LongBench ROUGE-L scorer with a repetition penalty.
\textbf{FactRecall} (FR) is the fraction of the reference's factual units---named entities, numbers, years, proper-noun phrases, technical terms---that appear in the output.
\textbf{UnsupportedRate} (U) is the fraction of the output's factual units that are absent from the source (lower is better).
\textbf{Rep4} is the 4-gram repetition rate of the output.
Let $\bar s_A^{(M)}$, $\bar s_B^{(M)}$, $\bar s_U^{(M)}$ be column means of NS, FR and U.
Full-referenced recovery ratios of $M$ versus Full KV are
\begin{equation}
  r_A=\frac{\bar s_A^{(M)}}{\bar s_A^{(\mathrm{Full})}},\quad
  r_B=\frac{\bar s_B^{(M)}}{\bar s_B^{(\mathrm{Full})}},\quad
  r_U=\frac{1-\bar s_U^{(M)}}{1-\bar s_U^{(\mathrm{Full})}}.
  \label{eq:ratios}
\end{equation}
The \textbf{Full-Referenced Index} is the geometric mean $\FRI(M)=(r_A\,r_B\,r_U)^{1/3}$.
$\FRI{=}1$ is Full-KV fidelity: fabricating units or losing fluency is not rewarded.
$\Delta\FRI$ is FRI of (wrap$+$RankKV) minus FRI of the wrap on the same subset.
Llama-3.1-8B, Qwen2.5-14B and Qwen3-32B are reported as separate series; a task mean is that model's tasks.
Let $d=\max(0,1-\FRI_{\text{prompt}}(\text{\HtO}))$ be greedy damage versus Full KV; \cref{fig:matthew} bins prompts at $d<2\%$ (almost-none damage) and $d\ge 10\%$ (severe damage).

\paragraph{The post-process problem.}
Let $S^*=\argmax_{|S|=B}\sum_{i\in S}a_i$ be the attention-greedy keep set proposed by the wrap.
A post-process may rewrite $S^*$ into another $B$-set $S$, but must not spend the wrap's attention coverage without a bound.
Informally: inject $v$ by swapping evicted tokens into $S^*$ subject to keeping at least a fraction $\delta$ of $\sum_{S^*}a_i$.
\Cref{sec:constrained} turns this into set-NDCG-constrained reranking; $\delta{=}1$ is a copy of the wrap.
The bound may be tight: not every prompt needs a rewrite of $S^*$.

\begin{definition}[Attention monopoly index]
\label{def:monopoly}
The monopoly index of a layer is the Gini coefficient of attention inside the greedy keep set,
\begin{equation}
  \mathcal{M}(S^*) = \Gini\bigl(a[S^*]\bigr)=\frac{\sum_{j,k\in S^*}|a_j-a_k|}{2|S^*|\sum_{j\in S^*}a_j}\in[0,1).
  \label{eq:gini}
\end{equation}
\end{definition}
A large $\mathcal{M}$ means retained attention mass sits on a small fraction of kept positions: the budget is nominally full, but most slots are occupied by tokens kept only because everything else scored even lower.
RankKV uses this concentration statistic to set how much retained attention may change (\cref{sec:constrained}).

\section{Method: RankKV}
\label{sec:method}

RankKV is a within-layer post-processor (\cref{fig:architecture}): the wrap proposes a keep set, RankKV scores and re-ranks the middle region, a bisection finds the largest NDCG-feasible $\mu^*$, and a bounded swap writes the new $B$-set.
An overflow buffer amortizes reranking; RankKV sets the floor using keep-Gini.

\subsection{NDCG-Bounded Reranking}
\label{sec:constrained}

Let $S^*$ be the wrap's attention-greedy keep set from \cref{sec:analysis}.
Cached positions are accessed in parallel, so there is no order inside $S$ and the position discount is flat:
\begin{equation}
  \NDCG(S,S^*)=\frac{\sum_{i\in S}a_i}{\sum_{i\in S^*}a_i}\in[0,1],
  \label{eq:ndcg}
\end{equation}
the fraction of greedy attention mass that $S$ retains---a \emph{constraint}, not a new training objective.
We combine the two scores through a single trade-off $\mu\ge 0$,
\begin{equation}
  r_i(\mu)=a_i+\mu\,v_i,\qquad S(\mu)=\text{top-}B\text{ by } r_i(\mu),
  \label{eq:priority}
\end{equation}
and ask for the most content-aware set that still honours a floor $\delta\in(0,1]$:
\begin{equation}
  \mu^*=\max\bigl\{\mu\ge 0:\ \NDCG(S(\mu),S^*)\ge\delta\bigr\},\qquad S\leftarrow S(\mu^*).
  \label{eq:rankkv_problem}
\end{equation}
Every token that overtakes into $S(\mu)$ displaces a greedy token with higher attention and lower value.
We adapt the utility floor of FairSort~\citep{wu2025fairsort} to unordered sets. By \cref{eq:rankkv_problem}, the retained set may lose at most a fraction $1{-}\delta$ of the greedy set's attention mass.

\input{figures/fig1_rankkv_schematic.tex}

\paragraph{Adapting the coverage floor.}
A fixed coefficient in $a_i+\mu v_i$ can produce very different retained-attention shares across inputs and layers. RankKV instead constrains this share and adapts $\mu^*$ to each layer's scores.
After the host proposes $S^*$, we map $\mathcal{M}(S^*)$ through three frozen cut-points $(0.24,0.28,0.32)$ to a discrete floor $\delta\in\{1.00,0.95,0.90,0.85\}$: $\mathcal{M}\le 0.24$ leaves the host unchanged ($\delta{=}1$). A higher keep-set Gini selects a lower coverage floor, allowing more host-attention mass to be exchanged for higher-value entries. Reversing this mapping reduces FRI gains in the ablation study (\cref{sec:ablation}).
The cut-points were fixed once on Llama development prompts and reused for both Qwen models and all four wraps.
Which tokens enter versus leave is the bounded swap of \cref{fig:architecture}(a); a same-layer wrap vs RankKV keep-set is \cref{fig:eviction_qual}.

\subsection{Solver: Explore Up, Refine Down}
\label{sec:bisection}

$\NDCG(\mu)\coloneqq\NDCG(S(\mu),S^*)$ is non-increasing in $\mu$ with $\NDCG(0)=1$ (\cref{lem:monotone}).
The feasible set of \cref{eq:rankkv_problem} is an interval $[0,\mu^*]$.
\Cref{alg:rankkv} uses one shared probe budget: uplink computation runs first---it probes $\mu_0$ and doubles while the floor holds, taking the \emph{right} (larger) feasible endpoint---and leftover uplink capacity is given to downlink bisection, which returns the \emph{left} endpoint.
If uplink never leaves the feasible set, residual is unused and the call returns without downlink; if the leftover downlink budget is $0$, downlink is skipped as well.
Each $\textsc{Feasible}$ probe is one top-$B$ selection; $S$ is updated on feasible probes and returned (a fixed probe budget, not that many quicksorts).

\begin{algorithm}[t]
  \caption{RankKV: NDCG-bounded reranking for one layer and one eviction event. One shared probe budget (uplink leftover $\to$ downlink).}
  \label{alg:rankkv}
  \small
  \algsetup{indent=1em}
  \begin{algorithmic}[1]
    \STATE {\bfseries Input:} scores $\{a_i\},\{v_i\}$ on the middle region, budget $B$, floor $\delta$, probe $\mu_0$, doubling cap $E$, halving budget $H$
    \STATE $S^*\leftarrow$ top-$B$ by $a_i$;\quad $A^*\leftarrow\sum_{i\in S^*}a_i$
    \STATE $\mu_{\mathrm{lo}}\leftarrow 0$;\quad $\mu_{\mathrm{hi}}\leftarrow\mu_0$;\quad $e\leftarrow 0$
    \STATE \textbf{define} $\textsc{Feasible}(\mu)$: $\sum a_i$ on top-$B$ by $a_i+\mu v_i$ is at least $\delta A^*$
    \STATE {\bfseries Upward exploration} (take the right feasible endpoint):
    \WHILE{$\textsc{Feasible}(\mu_{\mathrm{hi}})$ \AND $e<E$}
      \STATE $\mu_{\mathrm{lo}}\leftarrow\mu_{\mathrm{hi}}$;\quad $\mu_{\mathrm{hi}}\leftarrow 2\mu_{\mathrm{hi}}$;\quad $e\leftarrow e+1$
    \ENDWHILE
    \STATE \textbf{if} $\textsc{Feasible}(\mu_{\mathrm{hi}})$ \textbf{then return} top-$B$ by $a_i+\mu_{\mathrm{hi}} v_i$
    \STATE {\bfseries Downward refinement} (left endpoint; leftover uplink $\to$ downlink; materialize $S$ once):
    \FOR{$H+(E-e)$ steps}
      \STATE $\mu\leftarrow(\mu_{\mathrm{lo}}+\mu_{\mathrm{hi}})/2$
      \STATE \textbf{if} $\textsc{Feasible}(\mu)$ \textbf{then} $\mu_{\mathrm{lo}}\leftarrow\mu$ \textbf{else} $\mu_{\mathrm{hi}}\leftarrow\mu$
    \ENDFOR
    \STATE \textbf{return} top-$B$ by $a_i+\mu_{\mathrm{lo}} v_i$
  \end{algorithmic}
\end{algorithm}

\paragraph{Cost.}
Each $\textsc{Feasible}$ probe is one top-$B$ selection on the $m$ middle-region keys, implemented by introselect (\texttt{numpy.argpartition}): expected $\Theta(m)$, worst-case $\cO(m\log m)$---not linear time in the worst case.
A full sort is $\cO(m\log m)$ on every call; RankKV uses selection, not a full sort.
The probe count is one shared budget, not two independent $E$/$H$ caps: the initial probe of $\mu_0$, an uplink allotment of $E$ doublings, and a base downlink of $H$ bisections, with unused uplink given to downlink.
We use $E{=}3$ and $H{=}6$, so at most $K{=}1{+}E{+}H{=}10$ probes per eviction event---and fewer if uplink never brackets or residual downlink is unused.
The wrap already forms $S^*$ with one top-$B$ (or equivalent) on the same middle region.
RankKV adds at most those $K$ selections on $m\le(1+\rho)B$ (the overflow buffer), not a scan of the full context $T$.
The extra work is a small constant-factor overhead in the same selection class as the wrap's keep-set construction; RankKV is not cheaper than the wrap.

\subsection{Information-Value Score}
\label{sec:info_score}

$v_i$ must be cheap, query-independent and available at every layer.
We combine two training-free signals.
\emph{In-context token rarity.} Inspired by inverse document frequency (IDF)~\citep{sparckjones1972specificity}, we compute $\IDF(w_i)=\log(N/n_{w_i})$ once at prefill. Here $N$ is the prompt length and $n_{w_i}$ counts occurrences of input token $w_i$ in that prompt, rather than documents containing it.
\emph{Value-vector norm.} $\lVert V_i^{(\ell)}\rVert_2$, the $\ell_2$ norm of the cached value vector of position $i$ at layer $\ell$, averaged over KV heads; it is free because the vector is already in the cache.
Both are min--max normalized over the middle region.
Layer 0 blends token rarity with the norm; every deeper layer uses the value-vector norm alone (lower-case $v_i$ is RankKV's scalar signal, upper-case $V_i^{(\ell)}$ the transformer's value vector).

\subsection{Buffer-Overflow Eviction and Two-Level Allocation}
\label{sec:watermark}

Rather than running \cref{alg:rankkv} at every decoding step, RankKV lets the cache grow to $B_{\max}=\lfloor(1+\rho)B\rfloor$ and then reranks once, returning to $B$; prefill is left to the wrap, which compresses once from $T$ to $B$.
The overflow ratio $\rho$ is a scheduler parameter; experiments use $\rho{=}0.1$.
The budget $B_\ell$ itself comes from outside: a macro scheduler such as PyramidKV~\citep{cai2024pyramidkv} or Ada-KV~\citep{feng2024adakv} decides how much memory each layer or head receives; RankKV decides which tokens fill it.

\section{Theoretical Analysis}
\label{sec:theory}

FairSort~\citep{wu2025fairsort} proves NDCG monotonicity via adjacent swaps in a ranked list.
For set coverage~\eqref{eq:ndcg}, \cref{lem:monotone} compares tokens entering and leaving the top-$B$ set to establish the monotonicity needed for bisection.

\begin{lemma}[NDCG monotonicity]
\label{lem:monotone}
For any non-negative $a,v$ and budget $B$, with ties in $r_i(\mu)$ broken by index, $\NDCG(\mu)$ is non-increasing in $\mu\ge0$ and $\NDCG(0)=1$.
Whenever $S(\mu_2)\ne S(\mu_1)$ for $\mu_2>\mu_1$, every token that enters has value at least as large, and attention at most as large, as every token that leaves.
\end{lemma}

\begin{theorem}[Feasibility and minimum utility]
\label{thm:feasibility}
For every $\delta\le 1$, \cref{alg:rankkv} returns a set $S$ with $|S|=B$ and $\NDCG(S,S^*)\ge\delta$.
In exact arithmetic, the returned feasible endpoint satisfies the floor; finite search does not imply exact equality to the floor or attainment of the supremum. If an infeasible upper endpoint is discovered, bisection refines that bracket; otherwise the algorithm returns a feasible probed set.
It uses one greedy top-$B$ to form $S^*$ plus at most $1{+}E{+}H$ feasibility probes under the shared budget (uplink first; leftover capacity flows to downlink).
The implementation explicitly returns the host on $\delta{=}1$, preserving its tie handling.
\end{theorem}

A short proof of \cref{lem:monotone} is in \cref{app:proofs}; \cref{thm:feasibility} is then the standard bisection invariant for a monotone floor.

\paragraph{Why constrain attention coverage?}
CriticalKV~\citep{feng2025criticalkv} bounds fixed-attention output perturbation by
\[
\mathcal{L}\le C-\left(2-\frac{1}{p_S}\right)T_S,\quad
p_S=\sum_i N_iA_i,\quad T_S=\sum_iN_iA_i\|\mathcal{V}_{i,:}\|_1,
\]
where $A$ is normalized attention, $N$ a retention mask, $\mathcal{V}=VW^O$, and $C=\sum_i A_i\|\mathcal{V}_{i,:}\|_1$. At fixed $p_S>1/2$, increasing $T_S$ tightens this bound. With $M=\max_i\|\mathcal{V}_{i,:}\|_1$, \cref{app:coverage_bound} proves $\mathcal L\le2M(1-p_S)$, isolating coverage while omitting value differences. If host scores are proportional to $A$, the floor gives $p_S\ge\delta p_*$, where $p_*>0$ is the host's absolute retained mass; $\delta p_*>1/2$ suffices for $2-1/p_S>0$. Accumulated host scores need not satisfy this assumption; downstream quality remains empirical.

\section{Experiments}
\label{sec:experiments}
We organize the evidence around four questions: effectiveness and unequal damage; intervention control; comparison with other post-processors; and transfer of the recovery--preservation trade. We also examine sample-count and budget sensitivity.

\subsection{Setup}
\label{sec:setup}

\input{figures/fig_exp_protocol.tex}

\paragraph{Implementation and tasks.}
We evaluate physical KV cropping during generation with streaming per-layer attention hooks and 1024-token prefill chunks. We evaluate Llama-3.1-8B-Instruct, Qwen2.5-14B-Instruct and Qwen3-32B on QMSum ($n{=}124$, 256 new tokens), GovReport ($n{=}194$, 1024) and arXiv summarization~\citep{cohan-etal-2018-discourse} ($n{=}400$, 512). Contexts are truncated to 16k; all methods receive identical prompts.

\paragraph{Hosts and controls.}
We use official \HtO{}~\citep{zhang2023h2o}, PyramidKV~\citep{cai2024pyramidkv} ($\beta{=}20$), SnapKV~\citep{li2024snapkv} and Ada-SnapKV~\citep{feng2024adakv}; Ada-SnapKV's head-adaptive scores are collapsed to one keep set per layer. All hosts share the sink, recent window and total budget. Controls are Full KV, the host without post-processing ($\mu=0$), and random middle-region eviction (10 seeds; 8 on arXiv). RQ2 compares development-tuned fixed $\mu$ and historical pure value ($\mu\to+\infty$; reused across hosts) on 300 paired prompts per setting (Tables~\ref{tab:logic2_strategy_master}--\ref{tab:logic2_strategy_ada}).

\paragraph{Settings and metrics.}
RankKV uses $P{=}4$, $W{=}512$ and $\rho{=}0.1$. The main budget is $B/T{=}0.5$; the predeclared Llama sweep uses $\{0.35,0.50,0.65\}$ (\cref{fig:budget}). We report NativeScore, FactRecall, UnsupportedRate, Rep4, output length, FRI and $\Delta$FRI, as defined in \cref{sec:analysis}.

\subsection{RQ1: Does post-processing improve fidelity and redistribute damage?}
\label{sec:main_results}
\setlength{\intextsep}{3pt plus 1pt minus 1pt}

\begin{figure}[ht]
  \centering
  \captionsetup{font=small}
  \includegraphics[width=0.86\linewidth,trim=0 5bp 0 4bp,clip]{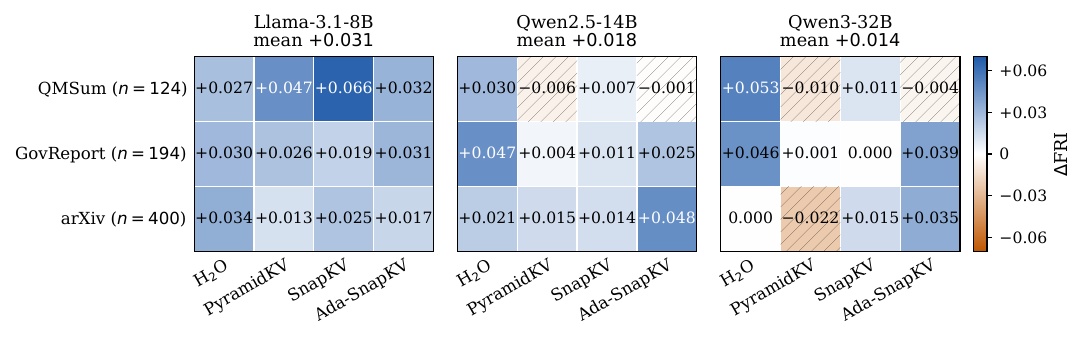}
  \caption{RankKV is net-positive per model on the $3{\times}3{\times}4$ cube; five of 24 Qwen cells are negative, all behind PyramidKV or Ada-SnapKV.
  Cell colour is lexical $\Delta$FRI (wrap$+$RankKV $-$ wrap): blue $=$ RankKV better, hatched orange $=$ wrap better.
  Uniform \HtO{} is the most consistent column; PyramidKV leaves the least headroom on the two Qwen models.}
  \label{fig:cube}
\end{figure}

\Cref{fig:cube} reports all 36 lexical $\Delta$FRI cells. Tables~\ref{tab:wrap_h2o}--\ref{tab:wrap_ada} give component metrics, averaged equally over each model's tasks.

\paragraph{Recovery behind the mean.}
\label{sec:micro}

\begin{figure}[ht]
  \centering
  \captionsetup{font=small}
  \includegraphics[width=0.86\linewidth]{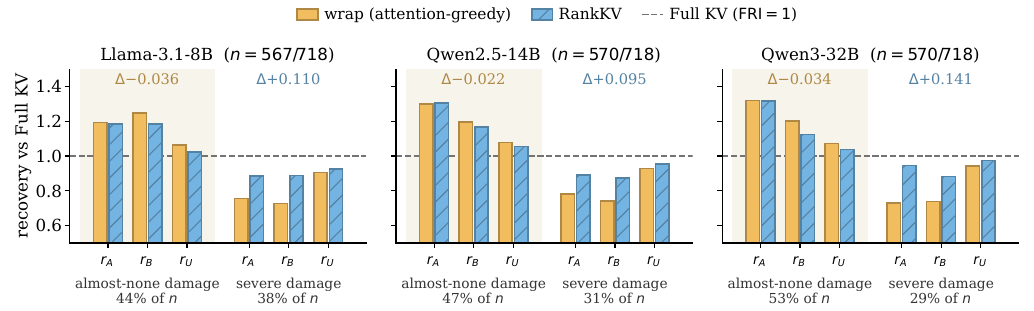}
  \caption{The almost-none-damage dip is the redistributive trade: the host's good regime is largely kept (near-host), and RankKV recovers NativeScore and FactRecall on the severe-damage bin.
  One panel per model---Llama-3.1-8B, Qwen2.5-14B, Qwen3-32B---of \HtO{} vs RankKV on the bins of \cref{fig:matthew} ($d=\max(0,1-\FRI_{\mathrm{prompt}}(\text{\HtO}))$ vs Full KV).
  Each panel pools QMSum, GovReport and arXiv for that model (finite pairs $n{=}567/570/570$ of $718$).
  Solid orange $=$ wrap (attention-greedy); hatched blue $=$ RankKV; cream band $=$ almost-none damage ($d{<}2\%$).
  Metrics: NativeScore $r_A$, FactRecall $r_B$, unsupported-rate recovery $r_U$.
  SnapKV, PyramidKV and Ada-SnapKV: the same per-model bins (\cref{fig:q2_wraps}).}
  \label{fig:q2}
\end{figure}

In the almost-none-damage bin ($d<2\%$), RankKV minus host FRI is $-0.036$ for Llama ($n{=}247/567$), $-0.022$ for Qwen2.5-14B ($269/570$), and $-0.034$ for Qwen3-32B ($302/570$). Severe-bin gains ($d\ge10\%$) are $+0.110$ ($n{=}217$), $+0.095$ ($178$), and $+0.141$ ($163$). The larger recovery in the damaged group accompanies the positive model-level means, with a smaller average loss in the preserved group. \Cref{fig:q2,fig:q2_wraps} retain component metrics and all four hosts.

\subsection{RQ2: Why control the attention--value tradeoff?}
\label{sec:ablation}\label{sec:controls300}
\paragraph{Signal and intervention.}
The original H2O ablations separate the value signal, generation restart and Gini schedule (\cref{tab:shuffle_v,tab:guard_h2o,tab:polarity}). Shuffling value scores does not improve on RankKV in eight of nine scenes; disabling the restart leaves point-positive gains in all nine. Reversing the Gini-to-floor direction lowers $\Delta$FRI by .030 on QMSum and .022 on GovReport. These results support using informative value scores and controlling where intervention is applied.

\paragraph{Fixed versus adaptive $\mu$.}
On 300 paired prompts in each of twelve model/host settings, RankKV wins 9/12 FRI comparisons against Base, 9/12 against tuned fixed $\mu$, and 6/12 against pure value ($\mu\to+\infty$). Nine weights are evaluated on 71 development prompts from 42 disjoint documents; task weights .1/.1/.3 are then frozen. Tables~\ref{tab:logic2_strategy_master}--\ref{tab:logic2_strategy_ada} show the four strategies' component scores, and \cref{fig:scoring_family300} compares their recovery and preservation on identical groups. Pure value ($\mu\to+\infty$) remains competitive; the comparisons evaluate the recovery--preservation trade of each strategy.

\paragraph{Why constrain coverage?}
\Cref{fig:fixed_coverage} gives two complementary observations. First, on identical inputs within twelve fixed-weight-coverage groups, RankKV has higher mean per-prompt FRI in ten groups; five direct paired 95\% intervals are positive. This supports the benefit of input-adaptive intervention. Second, several low-coverage groups have negative fixed-weight gains over Base: sacrificing more host attention can accompany lower quality. Together with the perturbation bound in \cref{app:coverage_bound}, these results motivate a coverage floor. Unlike a boundary window, RankKV permits exchanges throughout the eligible region and returns to Base when $\delta=1$.

\subsection{RQ3: How does RankKV compare with other post-processors?}
\label{sec:external_comparison}
Tables~\ref{tab:critical_fri}--\ref{tab:critical_components_ada} report the same component metrics for Base, RankKV, CriticalKV and Random on the twelve 300-prompt settings; \cref{fig:external_methods300} uses the same paired-group layout as RQ2. RankKV exceeds the CriticalKV adaptation in 9/12 settings on FRI. It has greater unhealthy-group recovery in eight settings, and both greater recovery and better healthy preservation in four. On Llama/SnapKV, the unhealthy-group advantage is +.0997 [.0460, .1513]. Random is included as a reference: RankKV exceeds it in 11/12 settings on FRI. Random also produces group reversal, so distributional direction alone does not establish the cause of recovery. The comparison connects overall fidelity with recovery depth and preservation cost.

\subsection{Robustness: sample count and cache budget}
\label{sec:budget}

\begin{figure}[ht]
  \centering
  \captionsetup{font=small}
  \includegraphics[width=0.86\linewidth,trim=0 5bp 0 4bp,clip]{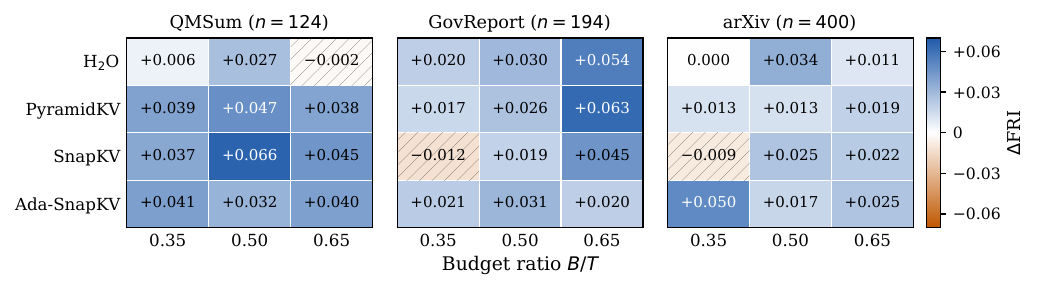}
  \caption{FRI lift under the sealed E5 Llama resource constraints / compression thresholds $\{0.35,0.50,0.65\}$ ($0.50$ cited from the cube).
  Same sign encoding as \cref{fig:cube}; no denser $B/T$ grid is on disk.}
  \label{fig:budget}
\end{figure}

\Cref{fig:budget} is every sealed E5 ratio---four wraps $\times$ three thresholds $\times$ three tasks.
The lift is not 50\%-only: \HtO{}$+$RankKV stays point-positive at $B/T{=}0.35$ on QMSum ($+0.006$) and GovReport ($+0.020$), and grows further on GovReport at $0.65$ ($+0.054$; Pyramid $+0.063$); QMSum Pyramid/Snap/Ada stay in $+0.037$--$+0.045$ at both off-cube ratios.

\Cref{tab:nested_fri_wins} retains every nested 150/200/250/300 endpoint: FRI wins over fixed $\mu$ are 9/12, 10/12, 8/12 and 9/12, and over CriticalKV 9/12, 8/12, 9/12 and 9/12. These shared-prefix stages complement the budget sweep; they are sample-size sensitivity, not independent replications. Intervals use paired source-document resampling (\cref{app:robustness}).

\input{sections/nested_wins.tex}

\Needspace{8\baselineskip}
\subsection{RQ4: Does redistributive recovery transfer beyond summarization?}
\label{sec:logic4_final}\label{sec:longbench_extension}
We evaluate all sixteen English/code LongBench datasets, two models and 40\%/20\% retention (3,750 inputs/model), plus all thirteen RULER tasks at 16k with both models, three hosts and both budgets (100 inputs/task; 1,300 inputs/configuration). Each task uses its official score; overall scores weight tasks equally. We ask the same question as in summarization: does stronger recovery justify its preservation cost?

\paragraph{Fix the groups, then account for the trade.}
Using Full and Base official scores (0--100), unhealthy U means Full$\ge50$ and loss$\ge20$; healthy H means Full$\ge50$ and loss$\le5$. Middle and low-Full inputs remain in overall scores. \Cref{tab:transfer_story} puts the overall result beside the U/H contrast; \cref{tab:transfer_account} shows each method's U/H change from Base alongside group sizes and shares. On LongBench, SnapKV gains 2.81--4.45 points over Base in all four settings. Relative to CriticalKV, RankKV recovers more U-group score in all four, with greater H-group loss.

\input{sections/transfer_story.tex}

\paragraph{RULER: recovery translates into large overall gains.}
On SnapKV, RankKV improves over Base in all four RULER settings by +11.63--30.05 points, and over same-host CriticalKV by +6.32--11.51; all four direct paired intervals are above zero. RankKV recovers more U-group score throughout, despite greater H loss in three settings. Here U comprises 55.2--71.9\% of inputs, compared with 7.7--13.0\% on native LongBench. On RULER/Llama/40\%, the score rises from 45.23 to 75.28: U recovery contributes +32.06 overall points, outweighing a 1.78-point H cost and 0.23-point cost on other inputs (\cref{app:health_recovery}). LongBench/SnapKV/Mistral/20\% shows the same favorable trade, with overall +1.41 [.56, 2.25] versus CriticalKV.

\paragraph{Where the trade changes.}
On LongBench, the other three SnapKV direct intervals include zero. Dynamic H2O/PyramidKV on Mistral recover more U-group score but lose more on H, producing negative overall differences; dynamic Llama favors preservation with weaker recovery. RULER's dynamic hosts also give mixed results: five of eight overall intervals favor CriticalKV and three include zero. \Cref{tab:transfer_account} separates recovery depth from preservation cost for all twelve settings of each benchmark. Full task scores and protocols are in \cref{app:longbench_extension}.

\section{Conclusion}
\label{sec:conclusion}
\vspace{-4pt}
RankKV introduces an explicit host-attention coverage constraint to make value-aware KV post-processing controllable and precise. Controllability comes from the attention floor $\delta$, which bounds the permitted loss of host-attention coverage. Precision comes from adapting the intervention coefficient to each input through $\hat{\mu}=\max\{\mu\in\mathcal{P}:\NDCG(\mu)\ge\delta\}$, selecting the strongest intervention while respecting that floor. Both $\delta$ and $\mu$ are determined adaptively from input statistics, reducing the need for manual tuning. Beyond average performance, these findings highlight the importance of evaluating how compression damage is distributed across inputs. RankKV thus provides a training-free framework for mitigating uneven compression damage while seeking to improve overall mean performance.

\paragraph{Limitations.}
First, we lack a reliable pre-intervention detector of attention monopolization and sample-level damage. Keep-Gini helps empirically, but its causal interpretation remains incomplete and it cannot reliably identify inputs already well served by Base. Excessive intervention can therefore reduce mean quality through preservation costs. A reliable detector could use RankKV's $\delta=1$ return-to-Base option and select intermediate floors more precisely, potentially reducing these costs. Second, value is an effective auxiliary signal in our experiments, but other signals may offer a better recovery--preservation tradeoff or lower computational cost.

\clearpage
\setlength{\intextsep}{12pt plus 2pt minus 2pt}
\section*{Reproducibility Statement}
\vspace{-2pt}
The original summarization experiments use true-dynamic eviction with streaming attention hooks (prefill chunk 1024) and the protocol of \cref{sec:setup}. The extension reports context-before-question SnapKV separately from dynamic H2O and PyramidKV. Matched budgets, official metrics, stopping rules, truncation, RULER settings, and per-task results are detailed in \cref{app:longbench_extension,app:logic4_final}.
FRI, wrap settings, Gini cut-points, decode-guard, wrap tables and ablations are in \cref{app:exp_details,app:wrap_pooled,app:q2_wraps,app:ablations,app:decode_guard}; code/subsets at \url{https://github.com/WuGL-CS/RankKV}.

\section*{AI Use Statement}
\vspace{-2pt}
Large language models (LLMs) assisted with writing, experiment implementation, result checking and preparation of the supplementary analyses. Quantitative claims are tied to archived predictions, frozen configurations and independent scoring audits; the authors are responsible for reviewing the final methods, evidence and text.
\enlargethispage{2\baselineskip}

\bibliographystyle{iclr2027_conference}
\bibliography{references}

\clearpage
\appendix
\raggedbottom

\section{Notation}
\label{app:notation}

\begin{table}[ht]
  \caption{Notation.}
  \label{tab:notation}
  \centering
  \small
  \setlength{\tabcolsep}{6pt}
  \begin{tabular}{@{}cl@{}}
    \toprule
    Symbol & Description \\
    \midrule
    $T$, $B$, $B_\ell$ & Context length, KV budget, per-layer budget \\
    $P$, $W$ & Protected sink and recent-window sizes ($4$ and $512$) \\
    $\rho$ & Overflow ratio; experiments use $0.1$ \\
    $E$, $H$ & Uplink doubling cap and base downlink halvings ($3$ and $6$) \\
    $K$ & Feasibility-probe budget per eviction ($K{=}1{+}E{+}H\le 10$) \\
    $a_i$ & Accumulated, head-averaged attention rescaled by its maximum \\
    $v_i$ & Information-value score (\cref{sec:info_score}) \\
    $V_i^{(\ell)}$ & Transformer value vector at layer $\ell$ \\
    $\mu$, $r_i(\mu)$, $S(\mu)$ & Trade-off, combined score, top-$B$ set by $r_i(\mu)$ \\
    $S^*$ & Attention-greedy keep set ($=S(0)$) \\
    $\delta$ & NDCG floor; $\delta\in\{1.00,0.95,0.90,0.85\}$ \\
    $\mathcal{M}(S^*)$ & Keep-region Gini (dose of correction) \\
    $B_{\max}$ & Overflow watermark $\lfloor(1+\rho)B\rfloor$ \\
    $\FRI$ & Full-Referenced Index vs Full KV \\
    $d$ & Greedy damage $\max(0,1-\FRI_{\mathrm{prompt}}(\text{wrap}))$ \\
    \bottomrule
  \end{tabular}
\end{table}

\section{Proof of Lemma~\ref{lem:monotone}}
\label{app:proofs}

The argument is the swap comparison specialized to set coverage~\eqref{eq:ndcg}.
At $\mu=0$, $r_i(0)=a_i$ and $S(0)=S^*$, so $\NDCG(0)=1$.
Let $\mu_1<\mu_2$ and take $j\in S(\mu_2)\setminus S(\mu_1)$, $k\in S(\mu_1)\setminus S(\mu_2)$.
Top-$B$ optimality gives $a_j+\mu_2 v_j\ge a_k+\mu_2 v_k$ and $a_k+\mu_1 v_k\ge a_j+\mu_1 v_j$.
Adding yields $(\mu_2-\mu_1)(v_j-v_k)\ge 0$, hence $v_j\ge v_k$; substituting back, $a_k\ge a_j$.
Equal-sized difference sets then imply $\sum_{S(\mu_2)}a_i\le\sum_{S(\mu_1)}a_i$.

\begin{figure}[t]
  \centering
  \includegraphics[width=0.95\textwidth]{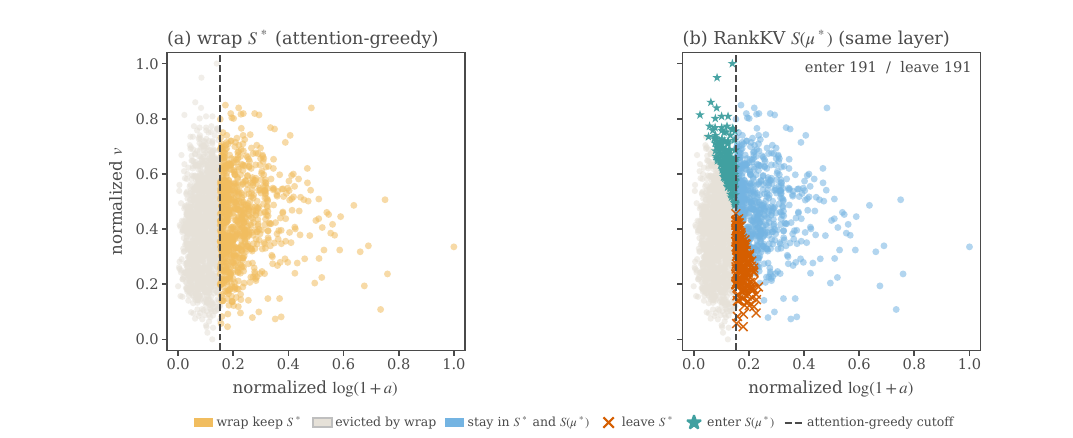}
  \caption{Same-layer wrap vs RankKV keep set (Llama-3.1-8B, one QMSum prompt, layer~7, $B/T{=}0.5$, $\delta{=}0.95$).
  (a)~Attention-greedy wrap $S^*$: a single $a$-cutoff (dashed) keeps the right-hand tokens, independent of $v$.
  (b)~RankKV $S(\mu^*)$ on the same layer: 191 high-$v$ tokens enter from below the cutoff and 191 low-$v$ tokens leave; $\NDCG(S(\mu^*),S^*){=}0.950$.
  $\delta{=}1$ is the identity $S(\mu^*){=}S^*$ ($\mu{=}0$), not a second layer.}
  \label{fig:eviction_qual}
\end{figure}

\section{Protocol Details}
\label{app:exp_details}

Prefill is processed in chunks of 1024 tokens (Qwen3 long prompts use 256 where needed for memory); per-layer streaming hooks accumulate key-side attention without materializing full attention matrices.
After prefill every arm compresses each layer once from $T$ to $B$.
PyramidKV uses the published per-layer budget formula with $\beta{=}20$ and the same total budget, sink and window as the other arms.
SnapKV applies kernel-5 average pooling to accumulated attention before top-$k$.
Ada-SnapKV computes SnapKV-style pooled per-head scores and Ada-KV head budgets, collapsed to one keep set per layer in the streaming stack; RankKV takes that set as $S^*$.
When the decode guard triggers, the sample is regenerated under the bare wrap of its own cell.
NDCG@$B$ is recorded at the prefill compression event (layer mean per prompt) and never averaged over decode micro-events.

\begin{table}[H]
  \caption{Per-task Random FRI seed range.
  Scene-level $\FRI$; range $=$ max$-$min.
  Pooled-mean seed std is much smaller ($0.005$/$0.003$) by cancellation.
  Both Random and pure value ($\mu\to+\infty$) are wrap-agnostic.}
  \label{tab:control_seed_std}
  \centering
  \small
  \setlength{\tabcolsep}{4.5pt}
  \begin{tabular}{@{}llccc@{}}
    \toprule
    Model & Task & FRI min & FRI max & range \\
    \midrule
    \multirow{3}{*}{Llama-3.1-8B}
      & QMSum & 0.871 & 0.921 & 0.050 \\
      & GovReport & 0.879 & 0.899 & 0.020 \\
      & arXiv & 0.886 & 0.909 & 0.022 \\
    \midrule
    \multirow{3}{*}{Qwen2.5-14B}
      & QMSum & 0.957 & 0.990 & 0.033 \\
      & GovReport & 0.910 & 0.938 & 0.028 \\
      & arXiv & 0.934 & 0.956 & 0.022 \\
    \midrule
    \multirow{3}{*}{Qwen3-32B}
      & QMSum & 0.958 & 1.001 & 0.043 \\
      & GovReport & 0.995 & 1.017 & 0.022 \\
      & arXiv & 0.961 & 1.023 & 0.062 \\
    \bottomrule
  \end{tabular}
\end{table}

\Needspace{26\baselineskip}
\section{Original summarization wrap summaries}
\label{app:wrap_pooled}

\begin{figure}[H]
  \centering
  \includegraphics[width=\linewidth]{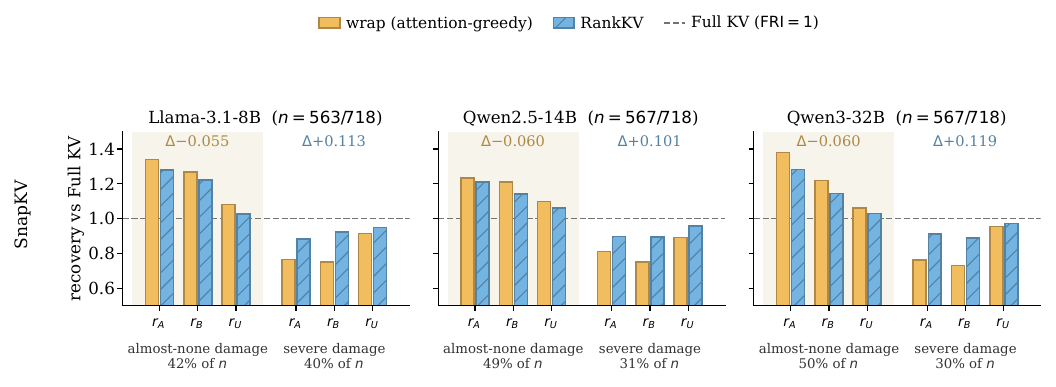}\\[0.5pt]
  \includegraphics[width=\linewidth]{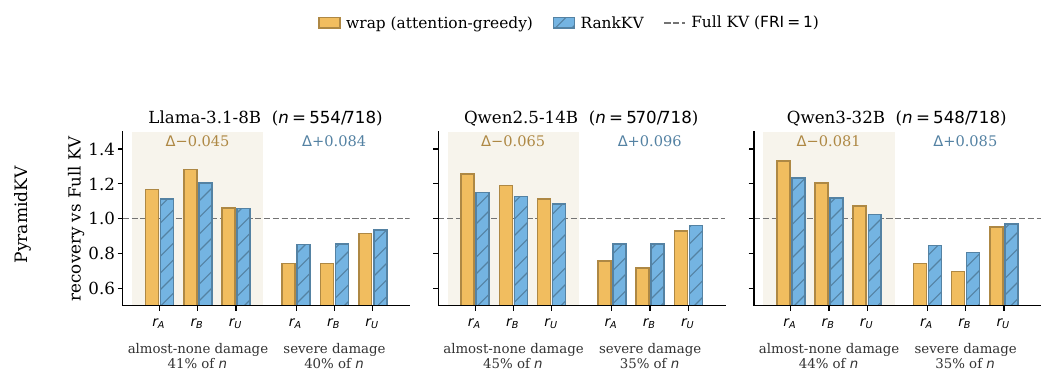}\\[0.5pt]
  \includegraphics[width=\linewidth]{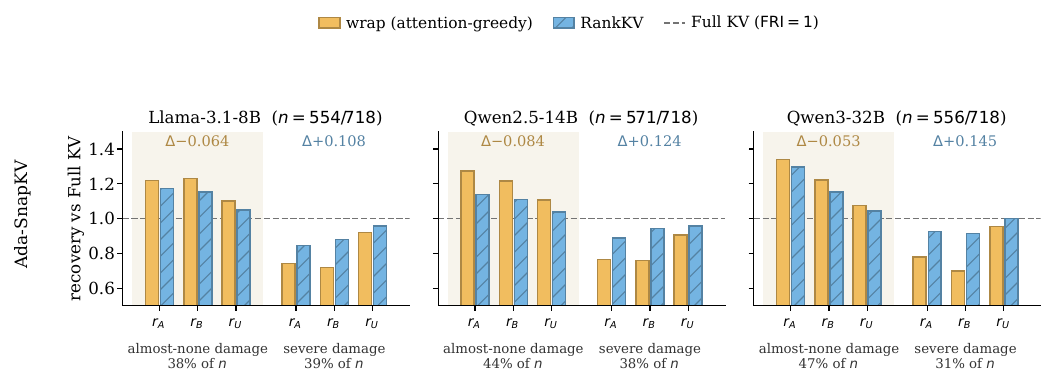}
  \caption{Same recipe as \cref{fig:q2} on SnapKV, PyramidKV and Ada-SnapKV (top to bottom).
  One panel per model; each panel pools that model's three tasks.
  Cream band $=$ almost-none damage ($d{<}2\%$); solid orange $=$ wrap; hatched blue $=$ RankKV.
  $y$-axis: recovery vs Full KV.}
  \label{fig:q2_wraps}
\end{figure}

Each table is one host compressor.
Metrics are columns; models are row-groups (Llama-3.1-8B, Qwen2.5-14B, Qwen3-32B).
Under each model the methods are Full KV, wrap, wrap$+$RankKV and Random, in that order.
A number is the unweighted mean over that model's three tasks when all three cells exist; cells are not weighted by subset size $n$.
Random is a shared host-agnostic control. Pure value ($\mu\to+\infty$) is compared on the aligned 300-prompt subset in Tables~\ref{tab:logic2_strategy_master}--\ref{tab:logic2_strategy_ada}.
$\Delta$FRI is the unweighted mean of that model's three cube values in \cref{fig:cube} (wrap$+$RankKV vs wrap), printed only on the wrap$+$RankKV row.
FRI is not a cross-model index.
QMSum $n{=}124$, GovReport $n{=}194$, arXiv $n{=}400$.
The same per-prompt almost-none / severe bins on SnapKV, PyramidKV and Ada-SnapKV: \cref{fig:q2_wraps}.

\input{figures/tab_wrap_summaries.tex}

\FloatBarrier
\paragraph{Redistributive bins on SnapKV, PyramidKV and Ada-SnapKV.}
\label{app:q2_wraps}

\Cref{fig:q2} is official \HtO{}.
\Cref{fig:q2_wraps} repeats that recipe on SnapKV, PyramidKV and Ada-SnapKV (top to bottom).
For each model we pool QMSum, GovReport and arXiv; we never average FRI across Llama and Qwen.
Damage $d=\max(0,1-\FRI_{\mathrm{prompt}}(\text{wrap}))$ versus Full KV; bins $d{<}2\%$ (almost-none) and $d{\ge}10\%$ (severe), the same edges as \cref{fig:matthew,fig:q2}.
Bars are wrap vs RankKV on NativeScore $r_A$, FactRecall $r_B$ and unsupported-rate recovery $r_U$; $\Delta$ is mean per-prompt FRI change (RankKV $-$ wrap) in that bin.
Finite pairs require the Full-KV denom gate and strictly positive $r_A$, $r_B$, $r_U$ on both arms.
Full KV is the same-model expansion Full (cited from that model's \HtO{} run when the wrap CSV has none).

\FloatBarrier
\Needspace{10\baselineskip}
\section{Mechanism Ablations}
\label{app:ablations}

Shuffle, guard-off and polarity reverse are sealed on the \HtO{} host only (mechanism checks on that wrap's scenes)---not SnapKV / PyramidKV / Ada-SnapKV, and not a second 36-cell cube.
Those other wraps were not re-run under these ablations, so we do not pool them or claim transfer.

\begin{table}[H]
  \caption{Bold marks the larger displayed gain, including ties. Permute RankKV $v$ on nine \HtO{} cells only (3 models $\times$ 3 tasks; same $a$, G4 polarity, Algorithm~1).
  SnapKV / PyramidKV / Ada-SnapKV were not re-run, so they are not pooled.
  $\Delta$ is versus \HtO{}. Shuffled $v$ is not a better signal; the only shuffle$>$RankKV cell is Qwen3-32B$\times$arXiv ($+0.003$), both near zero.}
  \label{tab:shuffle_v}
  \centering
  \small
  \setlength{\tabcolsep}{5pt}
  \begin{tabular}{@{}llccc@{}}
    \toprule
    Model & Task & $\Delta$ RankKV\ & $\Delta$ shuffle & shuffle $-$ RankKV \\
    \midrule
Llama-3.1-8B & QMSum & $\mathbf{+0.027}$ & $+0.026$ & $-0.002$ \\
Llama-3.1-8B & GovReport & $\mathbf{+0.030}$ & $+0.005$ & $-0.025$ \\
Llama-3.1-8B & arXiv & $\mathbf{+0.034}$ & $+0.012$ & $-0.022$ \\
Qwen2.5-14B & QMSum & $\mathbf{+0.030}$ & $-0.008$ & $-0.039$ \\
Qwen2.5-14B & GovReport & $\mathbf{+0.047}$ & $+0.031$ & $-0.016$ \\
Qwen2.5-14B & arXiv & $\mathbf{+0.021}$ & $+0.005$ & $-0.016$ \\
Qwen3-32B & QMSum & $\mathbf{+0.053}$ & $+0.039$ & $-0.014$ \\
Qwen3-32B & GovReport & $\mathbf{+0.046}$ & $+0.035$ & $-0.011$ \\
Qwen3-32B & arXiv & $0.000$ & $\mathbf{+0.003}$ & $+0.003$ \\
    \bottomrule
  \end{tabular}
\end{table}
\vspace{-6pt}

\begin{table}[H]
  \caption{Bold marks the larger displayed gain, including ties. Decode-Rep4 restart on/off versus the official \HtO{} wrap, all nine scenes.
  Wrap FRI and RankKV $\Delta$ are from the cube.
  $\Delta$ is versus wrap. Guard-off fallback is $0$ on every sealed cell.}
  \label{tab:guard_h2o}
  \centering
  \small
  \setlength{\tabcolsep}{4.5pt}
  \begin{tabular}{@{}llcccc@{}}
    \toprule
    Model & Task & wrap FRI & $\Delta$ off & $\Delta$ $+$guard & fb $+$g \\
    \midrule
    \multirow{3}{*}{Llama-3.1-8B}
 & QMSum & 0.947 & $\mathbf{+0.028}$ & $+0.027$ & 27/124 \\
 & GovReport & 0.936 & $+0.012$ & $\mathbf{+0.030}$ & 26/194 \\
 & arXiv & 0.931 & $\mathbf{+0.034}$ & $\mathbf{+0.034}$ & 1/400 \\
    \midrule
    \multirow{3}{*}{Qwen2.5-14B}
 & QMSum & 1.011 & $+0.025$ & $\mathbf{+0.030}$ & 7/124 \\
 & GovReport & 0.942 & $+0.009$ & $\mathbf{+0.047}$ & 91/194 \\
 & arXiv & 0.955 & $\mathbf{+0.021}$ & $\mathbf{+0.021}$ & 1/400 \\
    \midrule
    \multirow{3}{*}{Qwen3-32B}
 & QMSum & 0.987 & $+0.023$ & $\mathbf{+0.053}$ & 55/124 \\
 & GovReport & 0.981 & $+0.026$ & $\mathbf{+0.046}$ & 49/194 \\
 & arXiv & 0.971 & $\mathbf{+0.007}$ & $0.000$ & 4/400 \\
    \bottomrule
  \end{tabular}
\end{table}
\vspace{-6pt}

\begin{table}[H]
  \caption{Bold marks the larger displayed gain, including ties. Canonical vs reversed Gini$\to\delta$ on Llama-3.1-8B$\times$\HtO{} (QMSum, GovReport).
  $\Delta$ is versus this ablation's \HtO{} arm (QMSum FRI $0.954$, $n{=}119$; GovReport FRI $0.909$, $n{=}194$).}
  \label{tab:polarity}
  \centering
  \small
  \setlength{\tabcolsep}{5pt}
  \begin{tabular}{@{}lccccc@{}}
    \toprule
    Task & $n$ & \HtO{} FRI & G4 $\Delta$ & rev $\Delta$ & rev$-$G4 \\
    \midrule
QMSum & 119 & 0.954 & $\mathbf{+0.025}$ & $-0.005$ & $-0.030$ \\
GovReport & 194 & 0.909 & $\mathbf{+0.056}$ & $+0.034$ & $-0.022$ \\
    \bottomrule
  \end{tabular}
\end{table}
\vspace{-4pt}

\section{Decode Guard}
\label{app:decode_guard}

The guard monitors Rep4 at $\lfloor L_{\max}/2\rfloor$ generated tokens and at end-of-sequence.
A length-only schedule shared by all datasets and models is
\begin{equation}
  \tau(L)=\mathrm{clip}\!\left(\tau_0+\kappa\log_2\frac{L}{L_{\text{ref}}},\ \tau_0,\ \tau_{\max}\right),
  \label{eq:length_tau}
\end{equation}
with $\tau_0{=}0.3$, $L_{\text{ref}}{=}128$, $\tau_{\max}{=}0.65$ and $\kappa{=}0.15$.
A triggered sample is regenerated from scratch under the bare wrap.

\input{sections/controls.tex}
\input{sections/robustness.tex}
\input{sections/health.tex}
\input{sections/transfer_tasks.tex}

\input{sections/theory.tex}
\input{sections/repetition_sensitivity.tex}
\end{document}

%% file: figures/paper_palette.tex
\definecolor{methodBase}{HTML}{F1BD5F}
\definecolor{methodBaseEdge}{HTML}{AE8844}
\definecolor{methodBaseInk}{HTML}{856834}
\definecolor{methodBaseTint}{HTML}{FBEBCF}
\definecolor{methodRankKV}{HTML}{74B4E2}
\definecolor{methodRankKVEdge}{HTML}{5482A3}
\definecolor{methodRankKVInk}{HTML}{40637C}
\definecolor{methodRankKVTint}{HTML}{D5E8F6}
\definecolor{methodFixed}{HTML}{9BCEAF}
\definecolor{methodFixedEdge}{HTML}{70947E}
\definecolor{methodFixedInk}{HTML}{557160}
\definecolor{methodFixedTint}{HTML}{E1F0E7}
\definecolor{methodPureValue}{HTML}{BEC4CC}
\definecolor{methodPureValueEdge}{HTML}{898D93}
\definecolor{methodPureValueInk}{HTML}{696C70}
\definecolor{methodPureValueTint}{HTML}{EBEDF0}
\definecolor{methodCriticalKV}{HTML}{B3A6D4}
\definecolor{methodCriticalKVEdge}{HTML}{817899}
\definecolor{methodCriticalKVInk}{HTML}{625B75}
\definecolor{methodCriticalKVTint}{HTML}{E8E4F2}
\definecolor{methodRandom}{HTML}{E79B85}
\definecolor{methodRandomEdge}{HTML}{A67060}
\definecolor{methodRandomInk}{HTML}{7F5549}
\definecolor{methodRandomTint}{HTML}{F8E1DA}

%% file: figures/fig1_rankkv_schematic.tex
\begin{figure}[t]
\centering
\definecolor{figAttn}{RGB}{191,87,0}
\definecolor{figVal}{RGB}{0,128,128}
\definecolor{figRk}{RGB}{31,90,170}
\definecolor{figFloor}{RGB}{204,37,41}
\begin{tikzpicture}[x=1cm,y=1cm,font=\scriptsize,line width=0.5pt,
  >={Latex[length=1.5mm,width=1.1mm]},
  box/.style={draw=black!70,rounded corners=2pt,align=center,inner xsep=4pt,inner ysep=2.5pt},
  cell/.style={draw=black!45,minimum width=0.53cm,minimum height=0.34cm,inner sep=0pt},
  mk/.style={minimum width=0.24cm,minimum height=0.24cm,inner sep=0pt},
  ann/.style={text=black!65,align=left,inner sep=1pt},
  arr/.style={->,draw=black!70},
  axis/.style={->,draw=black!80},
  panel/.style={anchor=west,font=\footnotesize,inner sep=0pt},
  dot/.style={circle,inner sep=0pt,minimum size=3.2pt},
  feas/.style={dot,fill=figRk,draw=figRk},
  infeas/.style={dot,fill=white,draw=figFloor,line width=0.6pt}]
\node[panel] at (0,0) {(a)\; Plug-in position and attention monopoly};
\node[panel,anchor=east,font=\scriptsize,text=black!65] at (13.55,0)
  {cell shade $=$ $a_i$\quad teal frame $=$ fact carrier};
\node[box,minimum width=4.7cm,inner xsep=3pt,anchor=west] (W) at (0.0,-0.58)
  {{\footnotesize Greedy wrap}\\[-1pt]\HtO{}/PyramidKV/SnapKV/Ada-SnapKV};
\node[box,minimum width=4.7cm,anchor=west] (R) at (0.0,-1.45)
  {{\footnotesize\textbf{RankKV}} (Alg.~\ref{alg:rankkv}): $r_i(\mu)=a_i+\mu v_i$};
\draw[arr] (W) -- node[right,inner sep=2pt,text=black!65] {$S^*$, budget $B_\ell$} (R);
\foreach \i/\tok/\p/\f in {1/the/95/0,2/is/85/0,3/1987/30/1,4/of/55/0,5/and/40/0,6/the/90/0,
                           7/Bern/25/1,8/{,}/60/0,9/of/45/0,10/the/75/0,11/12\%/35/1,12/and/20/0}{
  \pgfmathsetmacro{\cx}{5.1+0.53*(\i-0.5)}
  \ifnum\f=1\relax
    \node[cell,fill=figAttn!\p!white,draw=figVal,line width=0.9pt,text=figVal] (c\i) at (\cx,-0.55) {\tok};
  \else\ifnum\p>60\relax
    \node[cell,fill=figAttn!\p!white,text=white] (c\i) at (\cx,-0.55) {\tok};
  \else
    \node[cell,fill=figAttn!\p!white] (c\i) at (\cx,-0.55) {\tok};
  \fi\fi
}
\foreach \i/\p in {1/95,2/85,4/55,6/90,8/60,9/45,10/75}
  \node[mk,draw=black!45,fill=figAttn!\p!white] (s\i) at (c\i |- 0,-1.0) {};
\foreach \i in {3,7,11} \node[mk,draw=figVal,dotted] (s\i) at (c\i |- 0,-1.0) {};
\foreach \i in {5,12} \node[mk,draw=black!40,dotted] (s\i) at (c\i |- 0,-1.0) {};
\foreach \i/\p in {1/95,2/85,6/90,8/60,10/75}
  \node[mk,draw=black!45,fill=figAttn!\p!white] (r\i) at (c\i |- 0,-1.45) {};
\foreach \i in {3,11} \node[mk,draw=figVal,fill=figVal!80!white] (r\i) at (c\i |- 0,-1.45) {};
\foreach \i in {4,5,9,12} \node[mk,draw=black!40,dotted] (r\i) at (c\i |- 0,-1.45) {};
\node[mk,draw=figVal,dotted] (r7) at (c7 |- 0,-1.45) {};
\draw[arr] (W.east) -- ++(0.2,0) |- (s1.west);
\draw[arr] (R.east) -- (r1.west);
\node[ann,anchor=west,inner sep=0.5pt] at (11.6,-1.0) {$S^*$: facts out};
\node[ann,anchor=west,inner sep=0.5pt] at (11.6,-1.45) {$S(\mu^*)$: 2 facts in};
\node[panel] at (0,-2.0) {(b)\; NDCG-bounded bracket-and-bisect};
\draw[axis] (0.75,-4.5) -- (7.05,-4.5) node[anchor=west,inner sep=1.5pt] {$\mu$};
\draw[axis] (0.75,-4.5) -- (0.75,-2.4);
\node[rotate=90,anchor=south,inner sep=0pt] at (0.53,-3.45) {$\NDCG(S(\mu),S^*)$};
\draw[figRk,line width=0.7pt]
  (0.75,-2.72) -- (1.566,-2.72) -- (1.566,-2.987) -- (2.518,-2.987) -- (2.518,-3.254) -- (3.81,-3.254)
  -- (3.81,-3.432) -- (5.0,-3.432);
\draw[figFloor,line width=0.65pt]
  (5.0,-3.432) -- (5.14,-3.432) -- (5.14,-3.966) -- (5.918,-3.966) -- (5.918,-4.233) -- (6.87,-4.233);
\draw[figFloor,dashed] (0.75,-3.61) -- (6.95,-3.61);
\node[anchor=east,text=figFloor,inner sep=1.5pt] at (0.75,-3.61) {$\delta$};
\node[anchor=north east,text=figFloor,inner sep=1pt] at (6.95,-3.63) {floor $\delta$};
\draw (0.7,-2.72) -- (0.8,-2.72); \node[anchor=east,inner sep=1.5pt] at (0.75,-2.72) {1};
\foreach \x/\l in {0.75/0,2.11/$\mu_0$,3.47/$2\mu_0$,6.19/$4\mu_0$}{
  \draw (\x,-4.5) -- (\x,-4.42); \node[anchor=north,inner sep=1.5pt] at (\x,-4.5) {\l};}
\draw[black!45,dotted] (5.0,-4.5) -- (5.0,-3.432);
\node[anchor=north west,inner sep=1.0pt,text=figRk] at (5.12,-4.52) {$\mu^*$};
\node[feas] at (5.0,-3.432) {};
\node[feas] at (2.11,-2.987) {}; \node[anchor=south,inner sep=1.5pt] at (2.11,-2.987) {1};
\node[feas] at (3.47,-3.254) {}; \node[anchor=south,inner sep=1.5pt] at (3.47,-3.254) {2};
\node[infeas] at (6.19,-4.233) {}; \node[anchor=south,inner sep=1.5pt] at (6.19,-4.233) {3};
\node[feas] at (4.35,-3.432) {}; \node[anchor=south,inner sep=1.4pt] at (4.35,-3.432) {4};
\node[infeas] at (5.32,-3.966) {}; \node[anchor=north,inner sep=2.0pt] at (5.32,-4.00) {6};
\node[infeas] at (5.88,-3.966) {}; \node[anchor=south,inner sep=1.4pt] at (5.88,-3.966) {5};
\node[ann,anchor=west] at (0.95,-2.5) {$\mu{=}0$ recovers $S^*$: always feasible};
\node[ann,anchor=north west,align=left] at (5.05,-2.48) {\textcolor{figRk}{$\mu^*$}: last feasible ($\NDCG\ge\delta$);\\return $S(\mu^*)$};
\node[feas] at (1.0,-3.85) {}; \node[ann,anchor=west] at (1.1,-3.85) {feasible: $\NDCG(S(\mu),S^*)\ge\delta$};
\node[infeas] at (1.0,-4.15) {}; \node[ann,anchor=west] at (1.1,-4.15) {infeasible;\; digits $=$ evaluation order};
\node[panel] at (7.6,-2.0) {(c)\; Keep-Gini dosing: $\mathcal{M}(S^*)\to\delta$};
\draw[axis] (8.45,-4.5) -- (12.85,-4.5) node[anchor=west,inner sep=1.5pt] {$\mathcal{M}(S^*)$};
\draw[axis] (8.45,-4.5) -- (8.45,-2.4);
\node[rotate=90,anchor=south,inner sep=0pt] at (7.75,-3.45) {floor $\delta$};
\draw[figRk,line width=0.9pt] (8.6,-2.86) -- (9.95,-2.86);
\draw[figRk,line width=0.9pt] (9.95,-3.29) -- (10.95,-3.29);
\draw[figRk,line width=0.9pt] (10.95,-3.72) -- (11.95,-3.72);
\draw[figRk,line width=0.9pt] (11.95,-4.15) -- (12.7,-4.15);
\draw[figRk,dotted] (9.95,-2.86) -- (9.95,-3.29) (10.95,-3.29) -- (10.95,-3.72) (11.95,-3.72) -- (11.95,-4.15);
\draw[black!35,dotted] (9.95,-3.29) -- (9.95,-4.5) (10.95,-3.72) -- (10.95,-4.5) (11.95,-4.15) -- (11.95,-4.5);
\foreach \x/\l in {9.95/0.24,10.95/0.28,11.95/0.32}{
  \draw (\x,-4.5) -- (\x,-4.42); \node[anchor=north,inner sep=1.5pt] at (\x,-4.5) {\l};}
\foreach \y/\l in {-2.86/1.00,-3.29/0.95,-3.72/0.90,-4.15/0.85}{
  \draw (8.45,\y) -- (8.53,\y); \node[anchor=east,inner sep=1.5pt] at (8.45,\y) {\l};}
\draw[arr,draw=black!55] (10.1,-2.7) -- (12.5,-3.5);
\node[ann,anchor=north east,align=right] at (13.50,-2.08) {stronger monopoly\\$\to$ lower $\delta$};
\node[ann,anchor=north west,align=left] at (8.62,-2.98) {$\mathcal{M}\le0.24$\\$\delta{=}1$, $S{=}S^*$};
\end{tikzpicture}
\caption{RankKV as a within-layer post-process (schematic). (a)~A greedy wrap proposes $S^*$ under the layer budget $B_\ell$; RankKV only rewrites which tokens fill it: heavy hitters crowd fact carriers out of $S^*$, and $S(\mu^*)$ swaps a bounded number back (same-layer wrap vs RankKV keep-set: \cref{fig:eviction_qual}). (b)~Set-NDCG is non-increasing from $1$ at $\mu{=}0$; $\mu^*$ is the last feasible point ($\NDCG\ge\delta$), on or above the floor---empty markers after it are infeasible. \cref{alg:rankkv} uses one shared probe budget (uplink leftover $\to$ downlink): explore $\mu$ upward, spend leftover capacity on downlink, and materialize $S$ once. RankKV is not cheaper than the wrap. (c)~Keep-Gini $\mathcal{M}(S^*)$ selects the floor $\delta$: stronger monopoly, lower $\delta$, more correction.}
\label{fig:architecture}
\end{figure}

%% file: figures/fig_exp_protocol.tex
\begin{figure}[ht]
\centering
\input{figures/fig_exp_protocol_tikz.tex}
\caption{Summarization protocol on a $3{\times}3{\times}4$ wrap cube, with Random, pure value ($\mu{\to}+\infty$) and fixed $\mu$ controls.
(a)~Nine scenes: three models $\times$ three long-form tasks.
(b)~The original eleven behaviors per scene are Full KV, four greedy wraps, four wrap$+$RankKV post-processors ($3{\times}3{\times}4{=}36$ cells), Random KV and pure value ($\mu{\to}+\infty$). The last two are shared across wraps; RQ2 adds fixed $\mu$ separately for each wrap on the aligned 300-prompt subset (\cref{tab:wrap_h2o,tab:logic2_strategy_master}).
(c)~One row of equal chips: NativeScore, FactRecall, unsupported rate, Rep4, length, FRI and $\Delta$ versus the wrap.}
\label{fig:protocol}
\end{figure}

%% file: figures/fig_exp_protocol_tikz.tex
\begingroup%
\fontfamily{phv}\selectfont%
\colorlet{figAttn}{methodBase}%
\definecolor{figVal}{RGB}{0,128,128}%
\colorlet{figRk}{methodRankKV}%
\definecolor{figFloor}{RGB}{204,37,41}%
\definecolor{protocolInk}{HTML}{26364A}%
\definecolor{protocolMuted}{HTML}{596779}%
\definecolor{protocolLine}{HTML}{DCE3EA}%
\definecolor{protocolSurface}{HTML}{F8FAFC}%
\begin{tikzpicture}[x=1cm,y=1cm,
  font=\fontsize{8}{9}\selectfont,text=protocolInk,
  line width=0.45pt,line cap=round,line join=round,
  >={Latex[length=1.5mm,width=1.15mm]},
  band/.style={draw=protocolLine,fill=white,rounded corners=4pt},
  hdr/.style={anchor=west,font=\fontsize{9}{10.5}\selectfont\bfseries,
    inner sep=0pt},
  ann/.style={text=protocolMuted,inner sep=0pt,align=center,
    font=\fontsize{6}{7.5}\selectfont},
  badge/.style={ann,anchor=east,fill=protocolSurface,rounded corners=3pt,
    inner xsep=5pt,inner ysep=3pt,font=\fontsize{7}{8}\selectfont},
  arr/.style={->,draw=protocolMuted!65,line width=0.65pt,
    shorten >=1.8pt,shorten <=1.8pt},
  gtitle/.style={font=\fontsize{8}{9}\selectfont\bfseries,inner sep=0pt},
  chip/.style={rounded corners=2.5pt,align=center,
    inner xsep=1.5pt,inner ysep=1.8pt,minimum height=0.56cm,outer sep=0pt},
  scenecell/.style={draw=figVal!22,fill=figVal!15,
    rounded corners=2.2pt,minimum width=2.82cm,minimum height=0.29cm,
    inner sep=0pt,outer sep=0pt,line width=0.35pt},
  wrapchip/.style={chip,draw=methodBaseEdge,fill=methodBaseTint,minimum width=1.57cm,
    font=\fontsize{7}{8}\selectfont},
  rkchip/.style={chip,draw=methodRankKVEdge,fill=methodRankKVTint,
    minimum width=1.80cm,text width=1.68cm,font=\fontsize{7}{8}\selectfont},
  metchip/.style={chip,draw=protocolLine,fill=white,
    minimum height=0.46cm,minimum width=1.74cm,inner xsep=1pt,
    font=\fontsize{7}{8}\selectfont},
  frichip/.style={metchip,draw=figRk!85,line width=0.8pt}]
\draw[band,fill=figVal!1.5] (0,0) rectangle (13.55,-2.36);
\draw[figVal,line width=2.2pt] (0.22,-0.19) -- (0.22,-0.42);
\node[hdr] at (0.40,-0.305) {(a)\; Scene layer};
\node[badge,fill=figVal!7,text=figVal!55!black] at (13.22,-0.305)
  {$3{\times}3{=}9$ scenes};
\foreach \j/\name/\nn in {0/QMSum/124,1/GovReport/194,2/arXiv/400}{
  \pgfmathsetmacro{\cx}{4.93+3.17*\j}
  \node[gtitle] at (\cx,-0.82) {\name};
  \node[ann] at (\cx,-1.10) {$n{=}\nn$};
}
\foreach \i/\mname in {0/Llama-3.1-8B,1/Qwen2.5-14B,2/Qwen3-32B}{
  \pgfmathsetmacro{\cy}{-1.45-0.35*\i}
  \node[anchor=east,inner sep=0pt] at (3.20,\cy) {\mname};
  \foreach \j in {0,1,2}{
    \pgfmathsetmacro{\cx}{4.93+3.17*\j}
    \node[scenecell] at (\cx,\cy) {};
  }
}
\draw[arr] (6.775,-2.36) -- (6.775,-2.70);
\draw[band] (0,-2.70) rectangle (13.55,-5.52);
\draw[protocolMuted,line width=2.2pt] (0.22,-2.89) -- (0.22,-3.12);
\node[hdr] at (0.40,-3.005) {(b)\; Behavior layer};
\node[badge] at (13.22,-3.005) {11 original + fixed $\mu$ (RQ2)};
\draw[band,fill=protocolSurface] (0.20,-3.36) rectangle (1.92,-5.33);
\node[chip,draw=protocolLine,fill=white,minimum width=1.42cm]
  at (1.06,-4.15) {Full KV};
\node[ann] at (1.06,-4.85) {no eviction};
\draw[band,draw=figAttn!25,fill=figAttn!4]
  (2.08,-3.36) rectangle (5.58,-5.33);
\node[gtitle,text=methodBaseInk] at (3.83,-3.60) {4 wraps};
\node[wrapchip] at (2.98,-4.15) {\HtO{}};
\node[wrapchip] at (4.68,-4.15) {PyramidKV};
\node[wrapchip] at (2.98,-4.85) {SnapKV};
\node[wrapchip] at (4.68,-4.85) {Ada-SnapKV};
\draw[band,draw=figRk!48,fill=figRk!5,line width=0.7pt]
  (5.74,-3.36) rectangle (9.78,-5.33);
\node[gtitle,text=methodRankKVInk] at (7.76,-3.60) {4 wrap{+}$\,$RankKV};
\node[rkchip] at (6.77,-4.15) {\HtO{}\\[0.7pt]
  {\fontsize{6}{7}\selectfont\color{methodRankKVInk}+RankKV}};
\node[rkchip] at (8.75,-4.15) {PyramidKV\\[0.7pt]
  {\fontsize{6}{7}\selectfont\color{methodRankKVInk}+RankKV}};
\node[rkchip] at (6.77,-4.85) {SnapKV\\[0.7pt]
  {\fontsize{6}{7}\selectfont\color{methodRankKVInk}+RankKV}};
\node[rkchip] at (8.75,-4.85) {Ada-SnapKV\\[0.7pt]
  {\fontsize{6}{7}\selectfont\color{methodRankKVInk}+RankKV}};
\draw[band,draw=protocolLine,fill=protocolSurface]
  (9.94,-3.36) rectangle (13.35,-5.33);
\node[gtitle,text=protocolMuted] at (11.645,-3.60) {3 controls};
\node[chip,draw=methodPureValueEdge,fill=methodPureValueTint,minimum width=1.45cm]
  at (10.845,-4.15) {$\mu{\to}+\infty$};
\node[chip,draw=methodFixedEdge,fill=methodFixedTint,minimum width=1.45cm]
  at (12.445,-4.15) {fixed $\mu$};
\node[chip,draw=methodRandomEdge,fill=methodRandomTint,minimum width=3.05cm]
  at (11.645,-4.85) {Random KV\;
    {\fontsize{6}{7.5}\selectfont multi-seed}};
\draw[arr] (6.775,-5.52) -- (6.775,-5.86);
\draw[band,fill=protocolSurface] (0,-5.86) rectangle (13.55,-7.00);
\draw[figRk,line width=2.2pt] (0.22,-6.05) -- (0.22,-6.28);
\node[hdr] at (0.40,-6.165) {(c)\; Results layer};
\foreach \n/\lab in {0/NativeScore,1/FactRecall,2/{Unsupp.},3/Rep4,4/Len}{
  \pgfmathsetmacro{\cx}{1.06+1.905*\n}
  \node[metchip] at (\cx,-6.68) {\lab};
}
\node[frichip] at ({1.06+1.905*5},-6.68) {$\FRI$};
\node[metchip] at ({1.06+1.905*6},-6.68) {$\Delta$};
\end{tikzpicture}%
\endgroup%

%% file: sections/nested_wins.tex
\begin{table}[htbp]
\captionsetup{font=small}
\caption{RankKV FRI wins across nested sample sizes. Denominators are the same twelve model--host settings. Shared prefixes assess sample-count sensitivity; these are point wins, not independent replications or significance counts.}
\label{tab:nested_fri_wins}
\centering\small
\renewcommand{\arraystretch}{1.0}
\begin{tabular*}{0.96\linewidth}{@{\extracolsep{\fill}}lrrrr@{}}
\toprule
Comparator & 150 prompts & 200 prompts & 250 prompts & 300 prompts \\\midrule
\cellcolor[HTML]{FBEBCF}Base & 9/12 & 9/12 & 9/12 & 9/12 \\
\cellcolor[HTML]{E1F0E7}Fixed $\mu$ & 9/12 & 10/12 & 8/12 & 9/12 \\
\cellcolor[HTML]{EBEDF0}Pure value ($\mu{\to}{+}\infty$) & 8/12 & 7/12 & 7/12 & 6/12 \\
\cellcolor[HTML]{E8E4F2}CriticalKV & 9/12 & 8/12 & 9/12 & 9/12 \\
\cellcolor[HTML]{F8E1DA}Random & 11/12 & 11/12 & 11/12 & 11/12 \\
\bottomrule\end{tabular*}
\end{table}

%% file: sections/transfer_story.tex
\begin{table}[htbp]
  \centering\small
  \captionsetup{font=footnotesize}
  \caption{SnapKV transfer on both benchmarks, models and budgets. B/R/C: Base/RankKV/CriticalKV. Overall: task-equal official mean; U/H: within-group score difference. Bold: best displayed overall score, including ties. RULER uses 100 inputs/task; all hosts appear in \cref{tab:transfer_account,tab:ruler13_expanded_matrix}.}
  \label{tab:transfer_story}
  \setlength{\tabcolsep}{1.5pt}
  \renewcommand{\arraystretch}{0.95}
  \begin{tabular*}{\linewidth}{@{\extracolsep{\fill}}l l r r l r r@{}}
    \toprule
    & \multicolumn{3}{c}{\textit{LongBench: SnapKV}} & \multicolumn{3}{c}{\textit{RULER (16k): SnapKV}} \\
    Model/keep & Overall B/R/C & U: R$-$C & \cellcolor[HTML]{F7F4EC}H: R$-$C & Overall B/R/C & U: R$-$C & \cellcolor[HTML]{F7F4EC}H: R$-$C \\
    Llama/40\% & 44.03/\textbf{46.84}/46.82 & +4.32 & -1.48 & 45.23/\textbf{75.28}/67.48 & +13.46 & +1.21 \\
    Llama/20\% & 38.79/\textbf{43.23}/42.54 & +8.16 & -3.16 & 31.16/\textbf{58.25}/46.73 & +17.14 & -2.46 \\
    Mistral/40\% & 41.60/44.99/\textbf{45.06} & +3.26 & -2.25 & 31.05/\textbf{56.29}/47.09 & +16.74 & -6.97 \\
    Mistral/20\% & 37.03/\textbf{41.48}/40.07 & +13.63 & -2.16 & 24.51/\textbf{36.14}/29.82 & +9.24 & -2.58 \\
    \bottomrule
  \end{tabular*}
\end{table}

%% file: figures/tab_wrap_summaries.tex
\begin{table}[H]
  \caption{Official \HtO{} wrap. Qwen2.5-14B Random is the unweighted 3-task mean (arXiv 8 seeds 42--49). Unweighted task mean per model. $\Delta$FRI only on wrap$+$RankKV. NS $=$ NativeScore, FR $=$ FactRecall, U $=$ UnsupportedRate, Len $=$ mean output tokens. Bold marks the best displayed compressed method within each model (ties included); Full and length are not ranked.}
  \label{tab:wrap_h2o}
  \centering
  \small
  \setlength{\tabcolsep}{3pt}
  \begin{tabular*}{\textwidth}{@{\extracolsep{\fill}}llccccccc@{}}
    \toprule
    Model & Method & NS$\uparrow$ & FR$\uparrow$ & U$\downarrow$ & Rep4$\downarrow$ & Len & FRI & $\Delta$FRI \\
    \midrule
    \multirow{4}{*}{Llama-3.1-8B}
      & Full KV & 0.146 & 0.301 & 0.273 & 0.286 & 490 & 1.000 & \blankcell \\
       & \cellcolor[HTML]{FBEBCF}\HtO & 0.133 & 0.281 & \textbf{0.289} & 0.349 & 490 & 0.938 & \blankcell \\
       & \cellcolor[HTML]{D5E8F6}\HtO{}+RK & \textbf{0.140} & \textbf{0.296} & 0.298 & \textbf{0.314} & 487 & \textbf{0.968} & $+0.030$ \\
       & \cellcolor[HTML]{F8E1DA}Random & 0.126 & 0.265 & 0.310 & 0.367 & 496 & 0.895 & \blankcell \\
    \midrule
    \multirow{4}{*}{Qwen2.5-14B}
      & Full KV & 0.122 & 0.305 & 0.280 & 0.315 & 500 & 1.000 & \blankcell \\
       & \cellcolor[HTML]{FBEBCF}\HtO & 0.118 & 0.293 & 0.286 & 0.326 & 504 & 0.969 & \blankcell \\
       & \cellcolor[HTML]{D5E8F6}\HtO{}+RK & \textbf{0.124} & \textbf{0.305} & \textbf{0.283} & \textbf{0.298} & 502 & \textbf{1.002} & $+0.033$ \\
       & \cellcolor[HTML]{F8E1DA}Random & 0.116 & 0.281 & 0.303 & 0.310 & 505 & 0.945 & \blankcell \\
    \midrule
    \multirow{4}{*}{Qwen3-32B}
      & Full KV & 0.126 & 0.310 & 0.317 & 0.337 & 484 & 1.000 & \blankcell \\
       & \cellcolor[HTML]{FBEBCF}\HtO & 0.123 & 0.299 & \textbf{0.315} & 0.345 & 486 & 0.980 & \blankcell \\
       & \cellcolor[HTML]{D5E8F6}\HtO{}+RK & \textbf{0.133} & 0.308 & 0.319 & \textbf{0.291} & 485 & \textbf{1.013} & $+0.033$ \\
       & \cellcolor[HTML]{F8E1DA}Random & 0.119 & \textbf{0.355} & 0.393 & 0.410 & 524 & 0.992 & \blankcell \\
    \bottomrule
  \end{tabular*}
\end{table}
\vspace{4pt}

\begin{table}[H]
  \caption{SnapKV wrap. Random is the shared wrap-agnostic control (same numbers as \cref{tab:wrap_h2o}), not remeasured per wrap. Unweighted task mean per model. $\Delta$FRI only on wrap$+$RankKV. NS $=$ NativeScore, FR $=$ FactRecall, U $=$ UnsupportedRate, Len $=$ mean output tokens. Bold marks the best displayed compressed method within each model (ties included); Full and length are not ranked.}
  \label{tab:wrap_snapkv}
  \centering
  \small
  \setlength{\tabcolsep}{3pt}
  \begin{tabular*}{\textwidth}{@{\extracolsep{\fill}}llccccccc@{}}
    \toprule
    Model & Method & NS$\uparrow$ & FR$\uparrow$ & U$\downarrow$ & Rep4$\downarrow$ & Len & FRI & $\Delta$FRI \\
    \midrule
    \multirow{4}{*}{Llama-3.1-8B}
      & Full KV & 0.146 & 0.301 & 0.273 & 0.286 & 490 & 1.000 & \blankcell \\
       & \cellcolor[HTML]{FBEBCF}SnapKV & 0.133 & 0.279 & 0.307 & 0.351 & 488 & 0.929 & \blankcell \\
       & \cellcolor[HTML]{D5E8F6}SnapKV+RK & \textbf{0.139} & \textbf{0.297} & \textbf{0.301} & \textbf{0.319} & 488 & \textbf{0.966} & $+0.037$ \\
       & \cellcolor[HTML]{F8E1DA}Random & 0.126 & 0.265 & 0.310 & 0.367 & 496 & 0.895 & \blankcell \\
    \midrule
    \multirow{4}{*}{Qwen2.5-14B}
      & Full KV & 0.122 & 0.305 & 0.280 & 0.315 & 500 & 1.000 & \blankcell \\
       & \cellcolor[HTML]{FBEBCF}SnapKV & \textbf{0.120} & 0.299 & 0.289 & 0.319 & 503 & 0.979 & \blankcell \\
       & \cellcolor[HTML]{D5E8F6}SnapKV+RK & \textbf{0.120} & \textbf{0.304} & \textbf{0.281} & 0.314 & 503 & \textbf{0.990} & $+0.011$ \\
       & \cellcolor[HTML]{F8E1DA}Random & 0.116 & 0.281 & 0.303 & \textbf{0.310} & 505 & 0.945 & \blankcell \\
    \midrule
    \multirow{4}{*}{Qwen3-32B}
      & Full KV & 0.126 & 0.310 & 0.317 & 0.337 & 484 & 1.000 & \blankcell \\
       & \cellcolor[HTML]{FBEBCF}SnapKV & \textbf{0.128} & 0.303 & \textbf{0.323} & 0.331 & 487 & 0.990 & \blankcell \\
       & \cellcolor[HTML]{D5E8F6}SnapKV+RK & \textbf{0.128} & 0.310 & 0.326 & \textbf{0.315} & 485 & \textbf{0.998} & $+0.009$ \\
       & \cellcolor[HTML]{F8E1DA}Random & 0.119 & \textbf{0.355} & 0.393 & 0.410 & 524 & 0.992 & \blankcell \\
    \bottomrule
  \end{tabular*}
\end{table}
\vspace{-4pt}

\begin{table}[H]
  \caption{PyramidKV wrap. Random is the shared wrap-agnostic control (same numbers as \cref{tab:wrap_h2o}), not remeasured per wrap. Unweighted task mean per model. $\Delta$FRI only on wrap$+$RankKV. NS $=$ NativeScore, FR $=$ FactRecall, U $=$ UnsupportedRate, Len $=$ mean output tokens. Bold marks the best displayed compressed method within each model (ties included); Full and length are not ranked.}
  \label{tab:wrap_pyramidkv}
  \centering
  \small
  \setlength{\tabcolsep}{3pt}
  \begin{tabular*}{\textwidth}{@{\extracolsep{\fill}}llccccccc@{}}
    \toprule
    Model & Method & NS$\uparrow$ & FR$\uparrow$ & U$\downarrow$ & Rep4$\downarrow$ & Len & FRI & $\Delta$FRI \\
    \midrule
    \multirow{4}{*}{Llama-3.1-8B}
      & Full KV & 0.146 & 0.301 & 0.273 & 0.286 & 490 & 1.000 & \blankcell \\
       & \cellcolor[HTML]{FBEBCF}PyramidKV & 0.129 & 0.278 & 0.302 & 0.367 & 492 & 0.918 & \blankcell \\
       & \cellcolor[HTML]{D5E8F6}PyramidKV+RK & \textbf{0.134} & \textbf{0.290} & \textbf{0.296} & \textbf{0.337} & 489 & \textbf{0.947} & $+0.029$ \\
       & \cellcolor[HTML]{F8E1DA}Random & 0.126 & 0.265 & 0.310 & 0.367 & 496 & 0.895 & \blankcell \\
    \midrule
    \multirow{4}{*}{Qwen2.5-14B}
      & Full KV & 0.122 & 0.305 & 0.280 & 0.315 & 500 & 1.000 & \blankcell \\
       & \cellcolor[HTML]{FBEBCF}PyramidKV & 0.115 & 0.288 & \textbf{0.285} & 0.344 & 503 & 0.954 & \blankcell \\
       & \cellcolor[HTML]{D5E8F6}PyramidKV+RK & 0.114 & \textbf{0.291} & 0.286 & 0.340 & 501 & \textbf{0.958} & $+0.004$ \\
       & \cellcolor[HTML]{F8E1DA}Random & \textbf{0.116} & 0.281 & 0.303 & \textbf{0.310} & 505 & 0.945 & \blankcell \\
    \midrule
    \multirow{4}{*}{Qwen3-32B}
      & Full KV & 0.126 & 0.310 & 0.317 & 0.337 & 484 & 1.000 & \blankcell \\
       & \cellcolor[HTML]{FBEBCF}PyramidKV & 0.120 & 0.287 & \textbf{0.324} & \textbf{0.331} & 490 & 0.952 & \blankcell \\
       & \cellcolor[HTML]{D5E8F6}PyramidKV+RK & \textbf{0.121} & 0.286 & 0.344 & 0.332 & 487 & 0.943 & $-0.010$ \\
       & \cellcolor[HTML]{F8E1DA}Random & 0.119 & \textbf{0.355} & 0.393 & 0.410 & 524 & \textbf{0.992} & \blankcell \\
    \bottomrule
  \end{tabular*}
\end{table}
\vspace{-4pt}

\begin{table}[H]
  \caption{Ada-SnapKV wrap. Random is the shared wrap-agnostic control (same numbers as \cref{tab:wrap_h2o}), not remeasured per wrap. Unweighted task mean per model. $\Delta$FRI only on wrap$+$RankKV. NS $=$ NativeScore, FR $=$ FactRecall, U $=$ UnsupportedRate, Len $=$ mean output tokens. Bold marks the best displayed compressed method within each model (ties included); Full and length are not ranked.}
  \label{tab:wrap_ada}
  \centering
  \small
  \setlength{\tabcolsep}{3pt}
  \begin{tabular*}{\textwidth}{@{\extracolsep{\fill}}llccccccc@{}}
    \toprule
    Model & Method & NS$\uparrow$ & FR$\uparrow$ & U$\downarrow$ & Rep4$\downarrow$ & Len & FRI & $\Delta$FRI \\
    \midrule
    \multirow{4}{*}{Llama-3.1-8B}
      & Full KV & 0.146 & 0.301 & 0.273 & 0.286 & 490 & 1.000 & \blankcell \\
       & \cellcolor[HTML]{FBEBCF}Ada-SnapKV & 0.129 & 0.269 & 0.291 & 0.358 & 482 & 0.912 & \blankcell \\
       & \cellcolor[HTML]{D5E8F6}Ada-SnapKV+RK & \textbf{0.132} & \textbf{0.281} & \textbf{0.288} & \textbf{0.349} & 489 & \textbf{0.938} & $+0.027$ \\
       & \cellcolor[HTML]{F8E1DA}Random & 0.126 & 0.265 & 0.310 & 0.367 & 496 & 0.895 & \blankcell \\
    \midrule
    \multirow{4}{*}{Qwen2.5-14B}
      & Full KV & 0.122 & 0.305 & 0.280 & 0.315 & 500 & 1.000 & \blankcell \\
       & \cellcolor[HTML]{FBEBCF}Ada-SnapKV & 0.115 & 0.290 & 0.303 & 0.348 & 504 & 0.947 & \blankcell \\
       & \cellcolor[HTML]{D5E8F6}Ada-SnapKV+RK & \textbf{0.116} & \textbf{0.297} & \textbf{0.288} & 0.318 & 500 & \textbf{0.971} & $+0.024$ \\
       & \cellcolor[HTML]{F8E1DA}Random & \textbf{0.116} & 0.281 & 0.303 & \textbf{0.310} & 505 & 0.945 & \blankcell \\
    \midrule
    \multirow{4}{*}{Qwen3-32B}
      & Full KV & 0.126 & 0.310 & 0.317 & 0.337 & 484 & 1.000 & \blankcell \\
       & \cellcolor[HTML]{FBEBCF}Ada-SnapKV & 0.124 & 0.295 & 0.320 & 0.336 & 486 & 0.972 & \blankcell \\
       & \cellcolor[HTML]{D5E8F6}Ada-SnapKV+RK & \textbf{0.125} & 0.308 & \textbf{0.314} & \textbf{0.324} & 483 & \textbf{0.995} & $+0.023$ \\
       & \cellcolor[HTML]{F8E1DA}Random & 0.119 & \textbf{0.355} & 0.393 & 0.410 & 524 & 0.992 & \blankcell \\
    \bottomrule
  \end{tabular*}
\end{table}

%% file: sections/controls.tex
\FloatBarrier
\Needspace{8\baselineskip}
\section{Intervention controls and external-method comparison}
\label{app:controls300}
\paragraph{One paired evaluation endpoint.}
The additional comparison uses 300 prompts per model/host setting: 70 QMSum, 115 GovReport and 115 arXiv prompts from 249 source documents. Twelve settings share inputs across hosts; 3,600 setting-prompt positions are not 3,600 independent documents. Full, Base, RankKV, pure value ($\mu\to+\infty$) and Random are reused. Fixed $\mu$ weights and the CriticalKV adaptation are the additional generated controls. Pure value ($\mu\to+\infty$) is one historical reference per model; it is not a newly matched infinite-weight run for each host.

\paragraph{Development and metrics.}
On 71 Llama/H2O development prompts from 42 documents disjoint from evaluation, the grid is $\{0,.003,.01,.03,.1,.3,1,3,10\}$. We maximize each task's official ROUGE-L, break ties toward smaller weights, and transfer .1/.1/.3 without target-specific tuning. FRI is computed from aggregate components within task and then averaged equally across tasks. Group plots show mean per-prompt FRI. Undefined FRI remains in absolute-score accounting. The strategy comparisons below and the paired figures use the same frozen 300-prompt subset. Pure-value ($\mu\to+\infty$) metrics are recomputed on that subset from the shared historical predictions, rather than copied from the original full-support averages.

\input{sections/scoring_family_matrix.tex}

\paragraph{Implementation details.}
RankKV follows \cref{alg:rankkv,app:decode_guard}; comparator configurations and archived-run settings are recorded in the experiment manifests. Eligible attention is scaled by its maximum, preserving coverage ratios; the value score retains its declared normalization.

\begin{figure}[H]\centering
\includegraphics[width=\linewidth]{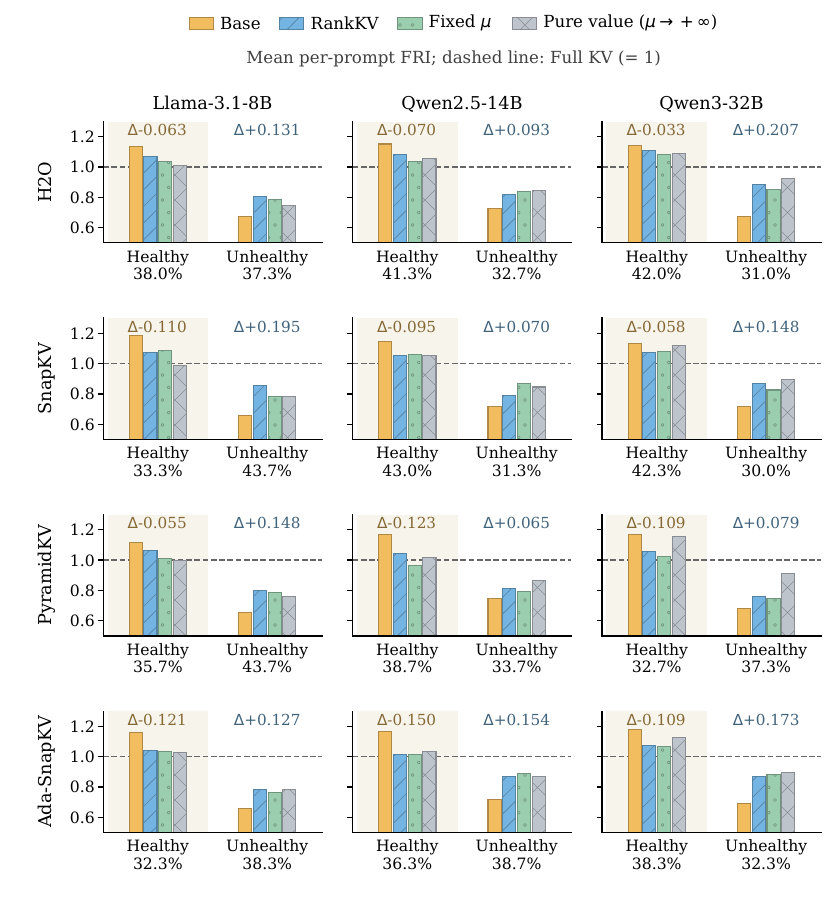}
\caption{Mean per-prompt FRI on fixed Base-defined groups: healthy (H: FRI$>.98$) and unhealthy (U: FRI$\le.90$). Shares use all 300 prompts per setting. Annotations give RankKV$-$Base group-mean $\Delta$FRI. The vertical axis starts at .5; the dashed line is Full KV. Middle and undefined cases remain in overall scores; pure value ($\mu\to+\infty$) reuses historical per-model predictions.}
\label{fig:scoring_family300}
\end{figure}
\FloatBarrier
\begin{figure}[htbp]\centering
\includegraphics[width=\linewidth]{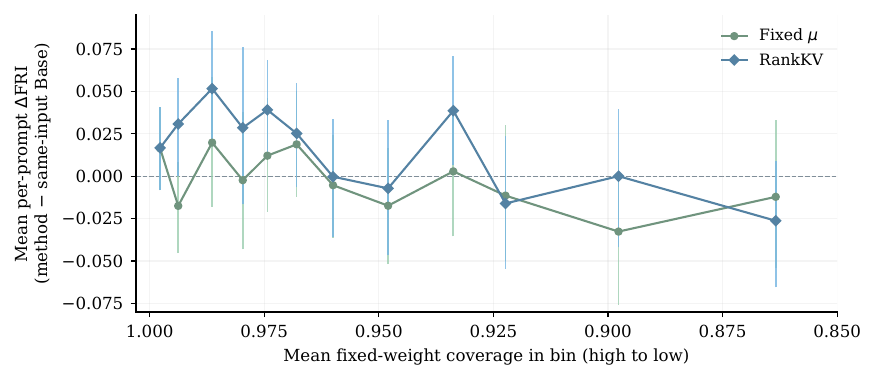}
\caption{Fixed $\mu$ and RankKV on identical coverage groups. All 3,600 positions are ordered by fixed-weight coverage into twelve tied-value-preserving groups (300 each, except 299/301 in two groups). Both curves use the same members and fixed-weight mean coverage as their horizontal coordinate, decreasing left to right. The ordinate is mean per-prompt FRI minus the same-input Base; bars show exploratory paired source-document bootstrap 95\% intervals. RankKV has higher point means in ten groups; five direct RankKV-minus-fixed intervals exclude zero on the positive side. Intervals are pointwise and unadjusted.}
\label{fig:fixed_coverage}
\end{figure}
\paragraph{What the diagnostic establishes.}
Two observations support controlling intervention strength. \textbf{First, the matched comparison supports input-adaptive intervention.} Both methods use identical inputs and the same Base within each group, so their vertical gap is a direct mean FRI difference. RankKV is higher in ten of twelve groups, supporting the practical benefit of its adaptive system over transferred fixed weights. Two point contrasts are negative; the lowest-coverage group gives $-.0141$ [$-.0673$, $.0335$].

\textbf{Second, the fixed-weight curve motivates a coverage floor.} Moving right means lower fixed-weight coverage and thus greater loss of host attention mass. The fixed-weight curve fluctuates but generally shifts toward negative mean gains as coverage falls. Several lower-coverage groups have negative mean $\Delta$FRI relative to Base, consistent with over-intervention risk. Together, the observations motivate adapting intervention to each input while explicitly limiting the attention mass it can sacrifice.

The curves summarize fixed cross-input groups; their horizontal coordinate is the measured coverage of fixed weighting. The theory in \cref{app:coverage_bound} explains how retained attention mass enters the output-perturbation bound.

\FloatBarrier
\input{sections/critical_fri.tex}
\begin{figure}[H]\centering
\includegraphics[width=\linewidth]{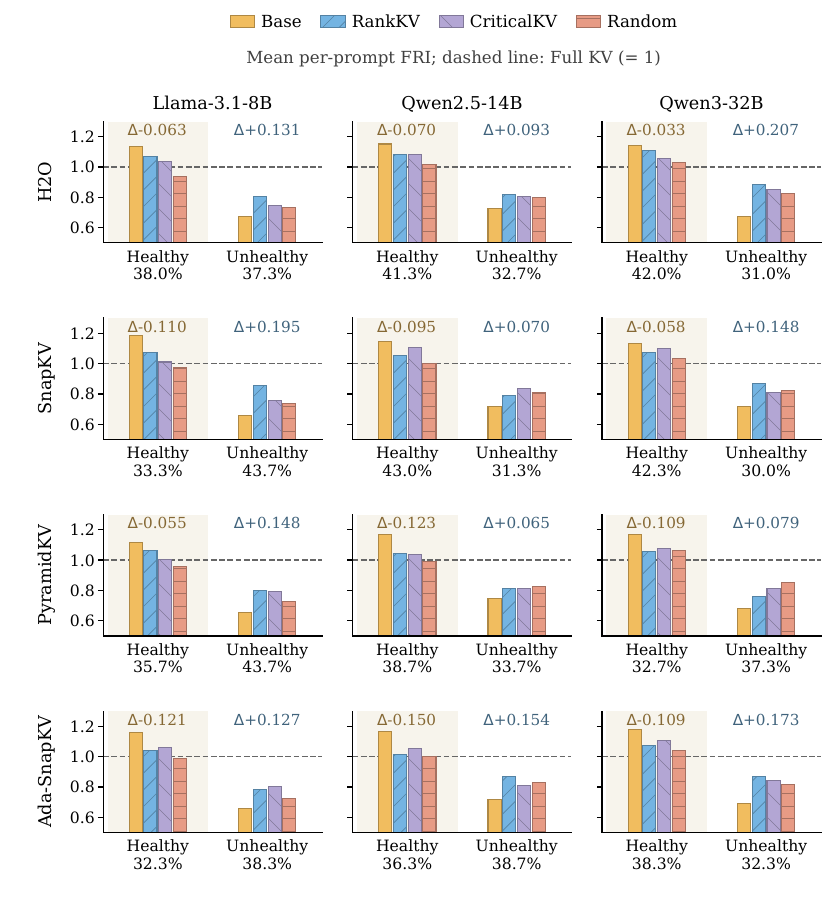}
\caption{External-method comparison with the same groups and presentation as \cref{fig:scoring_family300}. Base and Random anchor the overall and distributional comparison. Random can also show H decreases and U increases; conditional direction alone does not identify a repair mechanism.}
\label{fig:external_methods300}
\end{figure}

%% file: sections/scoring_family_matrix.tex
\begin{table}[H]
  \caption{H2O: attention--value strategies on the same 300 prompts per model. Component scores are task-equal means; FRI is computed from aggregate components within task. $\Delta$FRI is relative to the corresponding Base. NS $=$ NativeScore, FR $=$ FactRecall, U $=$ UnsupportedRate, Len $=$ mean output tokens. Bold marks the best displayed value among the four methods (ties included); length and $\Delta$FRI are not ranked. Pure value ($\mu\to+\infty$) reuses one historical prediction set per model across hosts.}
  \label{tab:logic2_strategy_master}
  \centering\small
  \setlength{\tabcolsep}{3pt}
  \renewcommand{\arraystretch}{1.06}
  \begin{tabular*}{\textwidth}{@{\extracolsep{\fill}}llrrrrrrr@{}}
    \toprule
    Model & Method & NS$\uparrow$ & FR$\uparrow$ & U$\downarrow$ & Rep4$\downarrow$ & Len & FRI & $\Delta$FRI \\
    \midrule
      \multirow{4}{*}{Llama-3.1-8B} & \cellcolor[HTML]{FBEBCF}Base & 0.135 & 0.285 & 0.278 & 0.357 & 492 & 0.928 & \blankcell \\
       & \cellcolor[HTML]{E1F0E7}Fixed $\mu$ & 0.136 & 0.292 & \textbf{0.268} & 0.350 & 493 & 0.942 & $+0.014$ \\
       & \cellcolor[HTML]{D5E8F6}RankKV & \textbf{0.142} & \textbf{0.298} & 0.286 & \textbf{0.319} & 490 & \textbf{0.955} & $+0.027$ \\
       & \cellcolor[HTML]{EBEDF0}Pure value ($\mu{\to}{+}\infty$) & 0.126 & 0.292 & 0.277 & 0.384 & 492 & 0.911 & $-0.016$ \\
    \midrule
      \multirow{4}{*}{Qwen2.5-14B} & \cellcolor[HTML]{FBEBCF}Base & 0.120 & \textbf{0.301} & 0.261 & 0.330 & 506 & 0.972 & \blankcell \\
       & \cellcolor[HTML]{E1F0E7}Fixed $\mu$ & 0.119 & 0.295 & 0.281 & 0.325 & 500 & 0.958 & $-0.013$ \\
       & \cellcolor[HTML]{D5E8F6}RankKV & \textbf{0.126} & 0.299 & \textbf{0.260} & 0.293 & 503 & \textbf{0.986} & $+0.015$ \\
       & \cellcolor[HTML]{EBEDF0}Pure value ($\mu{\to}{+}\infty$) & 0.123 & 0.290 & 0.271 & \textbf{0.285} & 504 & 0.971 & $0.000$ \\
    \midrule
      \multirow{4}{*}{Qwen3-32B} & \cellcolor[HTML]{FBEBCF}Base & 0.126 & 0.310 & 0.300 & 0.347 & 486 & 0.963 & \blankcell \\
       & \cellcolor[HTML]{E1F0E7}Fixed $\mu$ & 0.131 & 0.324 & 0.306 & 0.315 & 487 & 0.987 & $+0.024$ \\
       & \cellcolor[HTML]{D5E8F6}RankKV & \textbf{0.137} & 0.324 & \textbf{0.297} & \textbf{0.283} & 484 & \textbf{1.010} & $+0.047$ \\
       & \cellcolor[HTML]{EBEDF0}Pure value ($\mu{\to}{+}\infty$) & 0.134 & \textbf{0.326} & 0.304 & 0.302 & 484 & 0.998 & $+0.035$ \\
    \bottomrule
  \end{tabular*}
\end{table}

\begin{table}[H]
  \caption{SnapKV: attention--value strategies on the same 300 prompts per model. Component scores are task-equal means; FRI is computed from aggregate components within task. $\Delta$FRI is relative to the corresponding Base. Metric definitions and bolding follow \cref{tab:logic2_strategy_master}.}
  \label{tab:logic2_strategy_snap}
  \centering\small
  \setlength{\tabcolsep}{3pt}
  \renewcommand{\arraystretch}{1.06}
  \begin{tabular*}{\textwidth}{@{\extracolsep{\fill}}llrrrrrrr@{}}
    \toprule
    Model & Method & NS$\uparrow$ & FR$\uparrow$ & U$\downarrow$ & Rep4$\downarrow$ & Len & FRI & $\Delta$FRI \\
    \midrule
      \multirow{4}{*}{Llama-3.1-8B} & \cellcolor[HTML]{FBEBCF}Base & 0.134 & 0.277 & 0.306 & 0.352 & 490 & 0.906 & \blankcell \\
       & \cellcolor[HTML]{E1F0E7}Fixed $\mu$ & 0.136 & 0.283 & \textbf{0.273} & 0.353 & 492 & 0.932 & $+0.027$ \\
       & \cellcolor[HTML]{D5E8F6}RankKV & \textbf{0.141} & \textbf{0.299} & 0.292 & \textbf{0.320} & 491 & \textbf{0.952} & $+0.047$ \\
       & \cellcolor[HTML]{EBEDF0}Pure value ($\mu{\to}{+}\infty$) & 0.126 & 0.292 & 0.277 & 0.384 & 492 & 0.911 & $+0.006$ \\
    \midrule
      \multirow{4}{*}{Qwen2.5-14B} & \cellcolor[HTML]{FBEBCF}Base & \textbf{0.124} & 0.299 & 0.276 & 0.317 & 504 & 0.973 & \blankcell \\
       & \cellcolor[HTML]{E1F0E7}Fixed $\mu$ & 0.122 & \textbf{0.306} & 0.277 & 0.329 & 502 & \textbf{0.978} & $+0.005$ \\
       & \cellcolor[HTML]{D5E8F6}RankKV & 0.122 & 0.298 & \textbf{0.265} & 0.308 & 503 & 0.969 & $-0.004$ \\
       & \cellcolor[HTML]{EBEDF0}Pure value ($\mu{\to}{+}\infty$) & 0.123 & 0.290 & 0.271 & \textbf{0.285} & 504 & 0.971 & $-0.002$ \\
    \midrule
      \multirow{4}{*}{Qwen3-32B} & \cellcolor[HTML]{FBEBCF}Base & 0.130 & 0.305 & \textbf{0.294} & 0.320 & 489 & 0.972 & \blankcell \\
       & \cellcolor[HTML]{E1F0E7}Fixed $\mu$ & 0.130 & 0.313 & 0.301 & 0.321 & 486 & 0.976 & $+0.004$ \\
       & \cellcolor[HTML]{D5E8F6}RankKV & 0.132 & 0.320 & 0.306 & \textbf{0.302} & 487 & 0.986 & $+0.014$ \\
       & \cellcolor[HTML]{EBEDF0}Pure value ($\mu{\to}{+}\infty$) & \textbf{0.134} & \textbf{0.326} & 0.304 & \textbf{0.302} & 484 & \textbf{0.998} & $+0.026$ \\
    \bottomrule
  \end{tabular*}
\end{table}

\begin{table}[H]
  \caption{PyramidKV: attention--value strategies on the same 300 prompts per model. Component scores are task-equal means; FRI is computed from aggregate components within task. $\Delta$FRI is relative to the corresponding Base. Metric definitions and bolding follow \cref{tab:logic2_strategy_master}.}
  \label{tab:logic2_strategy_pyramid}
  \centering\small
  \setlength{\tabcolsep}{3pt}
  \renewcommand{\arraystretch}{1.06}
  \begin{tabular*}{\textwidth}{@{\extracolsep{\fill}}llrrrrrrr@{}}
    \toprule
    Model & Method & NS$\uparrow$ & FR$\uparrow$ & U$\downarrow$ & Rep4$\downarrow$ & Len & FRI & $\Delta$FRI \\
    \midrule
      \multirow{4}{*}{Llama-3.1-8B} & \cellcolor[HTML]{FBEBCF}Base & 0.130 & 0.281 & 0.308 & 0.369 & 491 & 0.895 & \blankcell \\
       & \cellcolor[HTML]{E1F0E7}Fixed $\mu$ & 0.130 & 0.287 & 0.297 & 0.367 & 491 & 0.906 & $+0.012$ \\
       & \cellcolor[HTML]{D5E8F6}RankKV & \textbf{0.136} & \textbf{0.300} & 0.290 & \textbf{0.347} & 491 & \textbf{0.939} & $+0.044$ \\
       & \cellcolor[HTML]{EBEDF0}Pure value ($\mu{\to}{+}\infty$) & 0.126 & 0.292 & \textbf{0.277} & 0.384 & 492 & 0.911 & $+0.017$ \\
    \midrule
      \multirow{4}{*}{Qwen2.5-14B} & \cellcolor[HTML]{FBEBCF}Base & 0.119 & \textbf{0.295} & \textbf{0.261} & 0.339 & 501 & 0.963 & \blankcell \\
       & \cellcolor[HTML]{E1F0E7}Fixed $\mu$ & 0.112 & 0.281 & 0.308 & 0.348 & 501 & 0.913 & $-0.050$ \\
       & \cellcolor[HTML]{D5E8F6}RankKV & 0.117 & 0.289 & 0.273 & 0.347 & 503 & 0.947 & $-0.016$ \\
       & \cellcolor[HTML]{EBEDF0}Pure value ($\mu{\to}{+}\infty$) & \textbf{0.123} & 0.290 & 0.271 & \textbf{0.285} & 504 & \textbf{0.971} & $+0.008$ \\
    \midrule
      \multirow{4}{*}{Qwen3-32B} & \cellcolor[HTML]{FBEBCF}Base & 0.122 & 0.301 & 0.316 & 0.332 & 492 & 0.933 & \blankcell \\
       & \cellcolor[HTML]{E1F0E7}Fixed $\mu$ & 0.117 & 0.293 & 0.311 & 0.330 & 491 & 0.916 & $-0.017$ \\
       & \cellcolor[HTML]{D5E8F6}RankKV & 0.120 & 0.294 & 0.329 & 0.341 & 490 & 0.917 & $-0.016$ \\
       & \cellcolor[HTML]{EBEDF0}Pure value ($\mu{\to}{+}\infty$) & \textbf{0.134} & \textbf{0.326} & \textbf{0.304} & \textbf{0.302} & 484 & \textbf{0.998} & $+0.065$ \\
    \bottomrule
  \end{tabular*}
\end{table}

\begin{table}[H]
  \caption{Ada-SnapKV: attention--value strategies on the same 300 prompts per model. Component scores are task-equal means; FRI is computed from aggregate components within task. $\Delta$FRI is relative to the corresponding Base. Metric definitions and bolding follow \cref{tab:logic2_strategy_master}.}
  \label{tab:logic2_strategy_ada}
  \centering\small
  \setlength{\tabcolsep}{3pt}
  \renewcommand{\arraystretch}{1.06}
  \begin{tabular*}{\textwidth}{@{\extracolsep{\fill}}llrrrrrrr@{}}
    \toprule
    Model & Method & NS$\uparrow$ & FR$\uparrow$ & U$\downarrow$ & Rep4$\downarrow$ & Len & FRI & $\Delta$FRI \\
    \midrule
      \multirow{4}{*}{Llama-3.1-8B} & \cellcolor[HTML]{FBEBCF}Base & 0.131 & 0.275 & 0.282 & \textbf{0.358} & 485 & 0.903 & \blankcell \\
       & \cellcolor[HTML]{E1F0E7}Fixed $\mu$ & \textbf{0.133} & 0.272 & 0.282 & 0.361 & 494 & 0.907 & $+0.004$ \\
       & \cellcolor[HTML]{D5E8F6}RankKV & \textbf{0.133} & 0.283 & 0.279 & 0.362 & 491 & \textbf{0.920} & $+0.017$ \\
       & \cellcolor[HTML]{EBEDF0}Pure value ($\mu{\to}{+}\infty$) & 0.126 & \textbf{0.292} & \textbf{0.277} & 0.384 & 492 & 0.911 & $+0.008$ \\
    \midrule
      \multirow{4}{*}{Qwen2.5-14B} & \cellcolor[HTML]{FBEBCF}Base & 0.116 & 0.289 & 0.284 & 0.358 & 504 & 0.938 & \blankcell \\
       & \cellcolor[HTML]{E1F0E7}Fixed $\mu$ & 0.119 & \textbf{0.299} & 0.279 & 0.314 & 503 & 0.964 & $+0.026$ \\
       & \cellcolor[HTML]{D5E8F6}RankKV & 0.117 & 0.296 & \textbf{0.271} & 0.321 & 500 & 0.962 & $+0.024$ \\
       & \cellcolor[HTML]{EBEDF0}Pure value ($\mu{\to}{+}\infty$) & \textbf{0.123} & 0.290 & \textbf{0.271} & \textbf{0.285} & 504 & \textbf{0.971} & $+0.033$ \\
    \midrule
      \multirow{4}{*}{Qwen3-32B} & \cellcolor[HTML]{FBEBCF}Base & 0.127 & 0.309 & 0.307 & 0.329 & 486 & 0.960 & \blankcell \\
       & \cellcolor[HTML]{E1F0E7}Fixed $\mu$ & 0.129 & 0.322 & 0.306 & 0.312 & 485 & 0.982 & $+0.021$ \\
       & \cellcolor[HTML]{D5E8F6}RankKV & 0.128 & 0.320 & \textbf{0.296} & 0.321 & 484 & 0.981 & $+0.021$ \\
       & \cellcolor[HTML]{EBEDF0}Pure value ($\mu{\to}{+}\infty$) & \textbf{0.134} & \textbf{0.326} & 0.304 & \textbf{0.302} & 484 & \textbf{0.998} & $+0.038$ \\
    \bottomrule
  \end{tabular*}
\end{table}

%% file: sections/critical_fri.tex
\begin{table}[H]
  \caption{H2O: post-processor comparison on the same 300 prompts per model. Component scores are task-equal means; FRI is computed from aggregate components within task. $\Delta$FRI is relative to the corresponding Base. NS $=$ NativeScore, FR $=$ FactRecall, U $=$ UnsupportedRate, Len $=$ mean output tokens. Bold marks the best displayed value among the four methods (ties included); length and $\Delta$FRI are not ranked. CriticalKV is the declared adaptation; Random is the archived seed mean.}
  \label{tab:critical_fri}
  \centering\small
  \setlength{\tabcolsep}{3pt}
  \renewcommand{\arraystretch}{1.06}
  \begin{tabular*}{\textwidth}{@{\extracolsep{\fill}}llrrrrrrr@{}}
    \toprule
    Model & Method & NS$\uparrow$ & FR$\uparrow$ & U$\downarrow$ & Rep4$\downarrow$ & Len & FRI & $\Delta$FRI \\
    \midrule
      \multirow{4}{*}{Llama-3.1-8B} & \cellcolor[HTML]{FBEBCF}Base & 0.135 & 0.285 & 0.278 & 0.357 & 492 & 0.928 & \blankcell \\
       & \cellcolor[HTML]{D5E8F6}RankKV & \textbf{0.142} & \textbf{0.298} & 0.286 & \textbf{0.319} & 490 & \textbf{0.955} & $+0.027$ \\
       & \cellcolor[HTML]{E8E4F2}CriticalKV & 0.135 & 0.289 & \textbf{0.275} & 0.356 & 491 & 0.933 & $+0.006$ \\
       & \cellcolor[HTML]{F8E1DA}Random & 0.128 & 0.264 & 0.307 & 0.374 & 497 & 0.874 & $-0.054$ \\
    \midrule
      \multirow{4}{*}{Qwen2.5-14B} & \cellcolor[HTML]{FBEBCF}Base & 0.120 & \textbf{0.301} & 0.261 & 0.330 & 506 & 0.972 & \blankcell \\
       & \cellcolor[HTML]{D5E8F6}RankKV & \textbf{0.126} & 0.299 & 0.260 & \textbf{0.293} & 503 & \textbf{0.986} & $+0.015$ \\
       & \cellcolor[HTML]{E8E4F2}CriticalKV & 0.123 & 0.295 & \textbf{0.256} & 0.321 & 504 & 0.977 & $+0.006$ \\
       & \cellcolor[HTML]{F8E1DA}Random & 0.119 & 0.280 & 0.293 & 0.307 & 506 & 0.935 & $-0.036$ \\
    \midrule
      \multirow{4}{*}{Qwen3-32B} & \cellcolor[HTML]{FBEBCF}Base & 0.126 & 0.310 & 0.300 & 0.347 & 486 & 0.963 & \blankcell \\
       & \cellcolor[HTML]{D5E8F6}RankKV & \textbf{0.137} & \textbf{0.324} & \textbf{0.297} & \textbf{0.283} & 484 & \textbf{1.010} & $+0.047$ \\
       & \cellcolor[HTML]{E8E4F2}CriticalKV & 0.127 & 0.314 & 0.299 & 0.340 & 487 & 0.972 & $+0.009$ \\
       & \cellcolor[HTML]{F8E1DA}Random & 0.128 & 0.306 & 0.318 & 0.302 & 489 & 0.957 & $-0.006$ \\
    \bottomrule
  \end{tabular*}
\end{table}

\begin{table}[H]
  \caption{SnapKV: post-processor comparison on the same 300 prompts per model. Component scores are task-equal means; FRI is computed from aggregate components within task. $\Delta$FRI is relative to the corresponding Base. Metric definitions and bolding follow \cref{tab:critical_fri}.}
  \label{tab:critical_components_snap}
  \centering\small
  \setlength{\tabcolsep}{3pt}
  \renewcommand{\arraystretch}{1.06}
  \begin{tabular*}{\textwidth}{@{\extracolsep{\fill}}llrrrrrrr@{}}
    \toprule
    Model & Method & NS$\uparrow$ & FR$\uparrow$ & U$\downarrow$ & Rep4$\downarrow$ & Len & FRI & $\Delta$FRI \\
    \midrule
      \multirow{4}{*}{Llama-3.1-8B} & \cellcolor[HTML]{FBEBCF}Base & 0.134 & 0.277 & 0.306 & 0.352 & 490 & 0.906 & \blankcell \\
       & \cellcolor[HTML]{D5E8F6}RankKV & \textbf{0.141} & \textbf{0.299} & 0.292 & \textbf{0.320} & 491 & \textbf{0.952} & $+0.047$ \\
       & \cellcolor[HTML]{E8E4F2}CriticalKV & 0.130 & 0.280 & \textbf{0.281} & 0.368 & 494 & 0.906 & $0.000$ \\
       & \cellcolor[HTML]{F8E1DA}Random & 0.128 & 0.264 & 0.307 & 0.374 & 497 & 0.874 & $-0.032$ \\
    \midrule
      \multirow{4}{*}{Qwen2.5-14B} & \cellcolor[HTML]{FBEBCF}Base & \textbf{0.124} & 0.299 & 0.276 & 0.317 & 504 & 0.973 & \blankcell \\
       & \cellcolor[HTML]{D5E8F6}RankKV & 0.122 & 0.298 & \textbf{0.265} & 0.308 & 503 & 0.969 & $-0.004$ \\
       & \cellcolor[HTML]{E8E4F2}CriticalKV & \textbf{0.124} & \textbf{0.305} & 0.268 & 0.319 & 501 & \textbf{0.989} & $+0.016$ \\
       & \cellcolor[HTML]{F8E1DA}Random & 0.119 & 0.280 & 0.293 & \textbf{0.307} & 506 & 0.935 & $-0.038$ \\
    \midrule
      \multirow{4}{*}{Qwen3-32B} & \cellcolor[HTML]{FBEBCF}Base & 0.130 & 0.305 & \textbf{0.294} & 0.320 & 489 & 0.972 & \blankcell \\
       & \cellcolor[HTML]{D5E8F6}RankKV & \textbf{0.132} & \textbf{0.320} & 0.306 & \textbf{0.302} & 487 & \textbf{0.986} & $+0.014$ \\
       & \cellcolor[HTML]{E8E4F2}CriticalKV & 0.131 & 0.313 & 0.301 & 0.323 & 484 & 0.981 & $+0.009$ \\
       & \cellcolor[HTML]{F8E1DA}Random & 0.128 & 0.306 & 0.318 & \textbf{0.302} & 489 & 0.957 & $-0.015$ \\
    \bottomrule
  \end{tabular*}
\end{table}

\newpage
\begin{table}[H]
  \caption{PyramidKV: post-processor comparison on the same 300 prompts per model. Component scores are task-equal means; FRI is computed from aggregate components within task. $\Delta$FRI is relative to the corresponding Base. Metric definitions and bolding follow \cref{tab:critical_fri}.}
  \label{tab:critical_components_pyramid}
  \centering\small
  \setlength{\tabcolsep}{3pt}
  \renewcommand{\arraystretch}{1.06}
  \begin{tabular*}{\textwidth}{@{\extracolsep{\fill}}llrrrrrrr@{}}
    \toprule
    Model & Method & NS$\uparrow$ & FR$\uparrow$ & U$\downarrow$ & Rep4$\downarrow$ & Len & FRI & $\Delta$FRI \\
    \midrule
      \multirow{4}{*}{Llama-3.1-8B} & \cellcolor[HTML]{FBEBCF}Base & 0.130 & 0.281 & 0.308 & 0.369 & 491 & 0.895 & \blankcell \\
       & \cellcolor[HTML]{D5E8F6}RankKV & \textbf{0.136} & \textbf{0.300} & \textbf{0.290} & \textbf{0.347} & 491 & \textbf{0.939} & $+0.044$ \\
       & \cellcolor[HTML]{E8E4F2}CriticalKV & 0.131 & 0.287 & 0.304 & 0.361 & 490 & 0.908 & $+0.014$ \\
       & \cellcolor[HTML]{F8E1DA}Random & 0.128 & 0.264 & 0.307 & 0.374 & 497 & 0.874 & $-0.021$ \\
    \midrule
      \multirow{4}{*}{Qwen2.5-14B} & \cellcolor[HTML]{FBEBCF}Base & \textbf{0.119} & \textbf{0.295} & \textbf{0.261} & 0.339 & 501 & \textbf{0.963} & \blankcell \\
       & \cellcolor[HTML]{D5E8F6}RankKV & 0.117 & 0.289 & 0.273 & 0.347 & 503 & 0.947 & $-0.016$ \\
       & \cellcolor[HTML]{E8E4F2}CriticalKV & 0.115 & \textbf{0.295} & 0.278 & 0.351 & 500 & 0.946 & $-0.018$ \\
       & \cellcolor[HTML]{F8E1DA}Random & \textbf{0.119} & 0.280 & 0.293 & \textbf{0.307} & 506 & 0.935 & $-0.028$ \\
    \midrule
      \multirow{4}{*}{Qwen3-32B} & \cellcolor[HTML]{FBEBCF}Base & 0.122 & 0.301 & 0.316 & 0.332 & 492 & 0.933 & \blankcell \\
       & \cellcolor[HTML]{D5E8F6}RankKV & 0.120 & 0.294 & 0.329 & 0.341 & 490 & 0.917 & $-0.016$ \\
       & \cellcolor[HTML]{E8E4F2}CriticalKV & 0.125 & \textbf{0.311} & \textbf{0.298} & 0.318 & 489 & \textbf{0.962} & $+0.028$ \\
       & \cellcolor[HTML]{F8E1DA}Random & \textbf{0.128} & 0.306 & 0.318 & \textbf{0.302} & 489 & 0.957 & $+0.024$ \\
    \bottomrule
  \end{tabular*}
\end{table}

\begin{table}[H]
  \caption{Ada-SnapKV: post-processor comparison on the same 300 prompts per model. Component scores are task-equal means; FRI is computed from aggregate components within task. $\Delta$FRI is relative to the corresponding Base. Metric definitions and bolding follow \cref{tab:critical_fri}.}
  \label{tab:critical_components_ada}
  \centering\small
  \setlength{\tabcolsep}{3pt}
  \renewcommand{\arraystretch}{1.06}
  \begin{tabular*}{\textwidth}{@{\extracolsep{\fill}}llrrrrrrr@{}}
    \toprule
    Model & Method & NS$\uparrow$ & FR$\uparrow$ & U$\downarrow$ & Rep4$\downarrow$ & Len & FRI & $\Delta$FRI \\
    \midrule
      \multirow{4}{*}{Llama-3.1-8B} & \cellcolor[HTML]{FBEBCF}Base & 0.131 & 0.275 & 0.282 & 0.358 & 485 & 0.903 & \blankcell \\
       & \cellcolor[HTML]{D5E8F6}RankKV & 0.133 & \textbf{0.283} & 0.279 & 0.362 & 491 & 0.920 & $+0.017$ \\
       & \cellcolor[HTML]{E8E4F2}CriticalKV & \textbf{0.134} & 0.274 & \textbf{0.267} & \textbf{0.356} & 491 & \textbf{0.921} & $+0.018$ \\
       & \cellcolor[HTML]{F8E1DA}Random & 0.128 & 0.264 & 0.307 & 0.374 & 497 & 0.874 & $-0.030$ \\
    \midrule
      \multirow{4}{*}{Qwen2.5-14B} & \cellcolor[HTML]{FBEBCF}Base & 0.116 & 0.289 & 0.284 & 0.358 & 504 & 0.938 & \blankcell \\
       & \cellcolor[HTML]{D5E8F6}RankKV & 0.117 & \textbf{0.296} & \textbf{0.271} & 0.321 & 500 & \textbf{0.962} & $+0.024$ \\
       & \cellcolor[HTML]{E8E4F2}CriticalKV & 0.118 & 0.289 & 0.275 & 0.333 & 500 & 0.947 & $+0.009$ \\
       & \cellcolor[HTML]{F8E1DA}Random & \textbf{0.119} & 0.280 & 0.293 & \textbf{0.307} & 506 & 0.935 & $-0.003$ \\
    \midrule
      \multirow{4}{*}{Qwen3-32B} & \cellcolor[HTML]{FBEBCF}Base & 0.127 & 0.309 & 0.307 & 0.329 & 486 & 0.960 & \blankcell \\
       & \cellcolor[HTML]{D5E8F6}RankKV & 0.128 & \textbf{0.320} & \textbf{0.296} & 0.321 & 484 & \textbf{0.981} & $+0.021$ \\
       & \cellcolor[HTML]{E8E4F2}CriticalKV & \textbf{0.129} & 0.315 & 0.300 & 0.318 & 483 & 0.978 & $+0.018$ \\
       & \cellcolor[HTML]{F8E1DA}Random & 0.128 & 0.306 & 0.318 & \textbf{0.302} & 489 & 0.957 & $-0.003$ \\
    \bottomrule
  \end{tabular*}
\end{table}

%% file: sections/robustness.tex
\FloatBarrier
\Needspace{7\baselineskip}
\section{Robustness across sample counts and cache budgets}
\label{app:robustness}
The frozen evaluation order gives nested sets of 150, 200, 250 and 300 prompts per setting. \Cref{tab:nested_fri_wins} reports all endpoints using the same FRI comparison rule. These are sample-count sensitivity checks, not independent repetitions; changes in task composition accompany expansion. The cache-budget sweep is in \cref{fig:budget}, with point estimates at every available budget.

\paragraph{Paired uncertainty.}
Intervals use 10,000 task-stratified paired source-document bootstrap draws, keeping questions from one document together and recomputing FRI from aggregate components. For example, RankKV minus fixed weighting is +.0324 [.0155, .0501] on Llama/PyramidKV; against CriticalKV it is +.0467 [.0205, .0720] on Llama/SnapKV and $-.0444$ [$-.0698$, $-.0183$] on Qwen3/PyramidKV. Intervals are pointwise 95\% intervals.

%% file: sections/health.tex
\FloatBarrier
\Needspace{8\baselineskip}
\section{Redistributive transfer: recovery and preservation}
\label{app:health_recovery}
\paragraph{Shared groups and denominators.}
For official scores $F_i,B_i,R_i,C_i$ (Full, Base, RankKV, CriticalKV), U contains inputs with $F_i\ge50$ and $F_i-B_i\ge20$; H contains inputs with $F_i\ge50$ and $F_i-B_i\le5$. Both methods use these fixed Base-defined groups. The table reports each method's mean score change from Base on U and H, together with group sizes and shares. All other inputs remain in the task-equal overall scores. Official task metrics are rescaled to 0--100; their meanings remain task-specific.

\input{sections/transfer_account.tex}

\paragraph{Recovery depth and preservation cost.}
On LongBench, SnapKV has stronger U recovery and greater H loss under RankKV in all four settings. On Mistral/20\%, RankKV gains 39.40 points over Base on U, compared with CriticalKV's 25.78; its H loss is 6.92 points versus 4.77. The direct U advantage is +13.63 [10.15, 17.16], accompanied by an H difference of $-2.16$ [$-3.53$, $-.78$] and a positive overall difference of +1.41 [.56, 2.25]. Dynamic Mistral also recovers more U score, but its H costs accompany negative overall differences. Dynamic Llama instead preserves H better while recovering U less.

On RULER, the four SnapKV settings all have stronger U recovery and higher overall scores under RankKV than CriticalKV. Overall gains are +11.63--30.05 points over Base and +6.32--11.51 over CriticalKV, with the four direct paired intervals above zero. For Llama/40\%, RankKV changes U by +58.05 points over Base versus +44.59 for CriticalKV; H changes are -4.57 and -5.78 points. The direct U difference is +13.46 [+10.84, +16.12], the H difference +1.21 [-0.49, +2.95], and the overall difference +7.80 [+6.12, +9.50]. The other three native settings incur greater H loss. Dynamic RULER has a different balance: RankKV's U gain over CriticalKV ranges from -9.86 to +3.22 points, and only two of eight H contrasts are positive point estimates. Thus stronger recovery is specific to the host and setting. These pointwise intervals do not establish equivalence or guarantee small losses for each H input.

\paragraph{Why the RULER mean can rise substantially.}
Under SnapKV, the initially unhealthy group occupies 55.2--71.9\% of RULER inputs, versus 7.7--13.0\% on LongBench. For RULER/Llama/40\%, U contains 718/1,300 inputs and gains 58.05 points over Base; H contains 507/1,300 and loses 4.57. Because all thirteen tasks contain 100 inputs, raw group shares equal their overall weights: U contributes +32.06 overall points, H contributes $-1.78$, and the other groups contribute $-0.23$ in total, yielding the +30.05 overall gain. Thus the recovery is large enough to improve total quality while paying the preservation cost. This is an outcome decomposition, not a causal explanation of the host interaction.

SnapKV+RankKV also attains the highest observed compressed mean among the nine tested host/method combinations at each RULER model/budget setting (\cref{tab:ruler13_expanded_matrix}). This is descriptive: native and dynamic protocols differ, and cross-host paired intervals are not estimated. In particular, the Mistral/20\% lead over the next-highest combination is only 0.37 points. The controlled evidence is the same-host comparison with Base and CriticalKV.

\paragraph{Reading the table with overall quality.}
Each displayed U/H change weights the inputs in that group equally. Overall benchmark scores weight tasks equally and include every input. On LongBench, unequal task sizes mean that raw group shares cannot reconstruct the overall result; the equal-sized RULER tasks permit the decomposition above. Group means, transitions, task-weighted contributions and paired intervals remain in the released evidence. Intervals use 10,000 paired document-cluster draws within task, with fixed H/U groups; they are exploratory pointwise intervals.

\paragraph{Grouping sensitivity.}
An alternative groups by relative official-score loss $\max(0,1-B_i/F_i)$ for $F_i>0$, with H below .02 and U at least .10. H/U mean-contrast directions agree with the primary grouping in all twelve LongBench configurations and 12/12 RULER configurations; zero-Full inputs remain in overall scores. This checks these two threshold choices, not arbitrary thresholds. The analysis describes recovery and preservation across inputs; grouping alone does not identify a causal mechanism or eliminate regression to the mean.

%% file: sections/transfer_account.tex
\begin{table}[htbp]
  \centering\small
  \caption{Recovery and preservation on the same Base-defined groups. Entries are within-group mean official-score changes from Base (points; higher is better). U shows recovery; negative H entries show preservation cost. Shares use 3,750 LongBench or 1,300 RULER inputs per configuration; RULER uses 100 inputs/task at 16k. Bold marks the larger displayed change, including ties. These group means are not additive contributions to the task-equal overall score.}
  \label{tab:transfer_account}
  \setlength{\tabcolsep}{2.5pt}
  \renewcommand{\arraystretch}{1.12}
  \begin{tabular*}{\linewidth}{@{\extracolsep{\fill}}lrrrrrr@{}}
    \toprule
    Model/keep & U: $n$ (share) & \multicolumn{2}{c}{U: $\Delta$score $\uparrow$} & H: $n$ (share) & \multicolumn{2}{c}{\cellcolor[HTML]{F7F4EC}H: $\Delta$score $\uparrow$} \\
    \cmidrule(lr){3-4}\cmidrule(lr){6-7}
    & & \cellcolor[HTML]{E8E4F2}CriticalKV & \cellcolor[HTML]{D5E8F6}RankKV & & \cellcolor[HTML]{E8E4F2}CriticalKV & \cellcolor[HTML]{D5E8F6}RankKV \\
    \midrule
    \multicolumn{7}{@{}l}{\textit{LongBench: SnapKV}} \\[2pt]
    Llama/40\% & 297 (7.9\%) & +34.24 & \textbf{+38.55} & 1313 (35.0\%) & \textbf{-2.89} & -4.37 \\
    Llama/20\% & 476 (12.7\%) & +28.49 & \textbf{+36.65} & 1106 (29.5\%) & \textbf{-3.38} & -6.55 \\
    Mistral/40\% & 288 (7.7\%) & +44.08 & \textbf{+47.34} & 1258 (33.5\%) & \textbf{-2.27} & -4.53 \\
    Mistral/20\% & 486 (13.0\%) & +25.78 & \textbf{+39.40} & 1038 (27.7\%) & \textbf{-4.77} & -6.92 \\
    \midrule
    \multicolumn{7}{@{}l}{\textit{LongBench: dynamic H2O}} \\[2pt]
    Llama/40\% & 106 (2.8\%) & \textbf{+10.28} & +4.64 & 1493 (39.8\%) & -0.67 & \textbf{-0.18} \\
    Llama/20\% & 194 (5.2\%) & \textbf{+8.21} & +4.67 & 1358 (36.2\%) & -0.78 & \textbf{-0.16} \\
    Mistral/40\% & 107 (2.9\%) & +7.63 & \textbf{+18.63} & 1442 (38.5\%) & \textbf{-1.92} & -5.40 \\
    Mistral/20\% & 245 (6.5\%) & +10.62 & \textbf{+12.26} & 1277 (34.1\%) & \textbf{-2.73} & -5.51 \\
    \midrule
    \multicolumn{7}{@{}l}{\textit{LongBench: dynamic PyramidKV}} \\[2pt]
    Llama/40\% & 128 (3.4\%) & \textbf{+12.09} & +5.91 & 1464 (39.0\%) & -0.58 & \textbf{-0.40} \\
    Llama/20\% & 220 (5.9\%) & \textbf{+5.52} & +2.45 & 1337 (35.7\%) & -1.03 & \textbf{-0.19} \\
    Mistral/40\% & 134 (3.6\%) & +11.27 & \textbf{+16.51} & 1405 (37.5\%) & \textbf{-2.78} & -6.38 \\
    Mistral/20\% & 267 (7.1\%) & +7.15 & \textbf{+11.74} & 1248 (33.3\%) & \textbf{-2.54} & -5.89 \\
    \midrule
    \multicolumn{7}{@{}l}{\textit{RULER: SnapKV}} \\[2pt]
    Llama/40\% & 718 (55.2\%) & +44.59 & \textbf{+58.05} & 507 (39.0\%) & -5.78 & \textbf{-4.57} \\
    Llama/20\% & 917 (70.5\%) & +23.83 & \textbf{+40.97} & 315 (24.2\%) & \textbf{-4.11} & -6.57 \\
    Mistral/40\% & 834 (64.2\%) & +28.22 & \textbf{+44.96} & 340 (26.2\%) & \textbf{-8.13} & -15.10 \\
    Mistral/20\% & 935 (71.9\%) & +9.81 & \textbf{+19.05} & 239 (18.4\%) & \textbf{-10.56} & -13.14 \\
    \midrule
    \multicolumn{7}{@{}l}{\textit{RULER: dynamic H2O}} \\[2pt]
    Llama/40\% & 568 (43.7\%) & \textbf{+20.25} & +11.68 & 643 (49.5\%) & \textbf{-1.93} & -2.62 \\
    Llama/20\% & 770 (59.2\%) & \textbf{+2.35} & +2.30 & 454 (34.9\%) & -4.63 & \textbf{-4.15} \\
    Mistral/40\% & 718 (55.2\%) & +1.94 & \textbf{+3.08} & 449 (34.5\%) & \textbf{-3.59} & -6.39 \\
    Mistral/20\% & 825 (63.5\%) & +2.02 & \textbf{+3.09} & 360 (27.7\%) & \textbf{-1.03} & -8.78 \\
    \midrule
    \multicolumn{7}{@{}l}{\textit{RULER: dynamic PyramidKV}} \\[2pt]
    Llama/40\% & 663 (51.0\%) & \textbf{+16.09} & +6.23 & 546 (42.0\%) & -4.72 & \textbf{-4.30} \\
    Llama/20\% & 820 (63.1\%) & \textbf{+1.66} & -0.40 & 403 (31.0\%) & \textbf{-3.33} & -3.37 \\
    Mistral/40\% & 810 (62.3\%) & +3.64 & \textbf{+6.86} & 381 (29.3\%) & \textbf{-1.96} & -4.97 \\
    Mistral/20\% & 863 (66.4\%) & \textbf{+1.91} & +1.90 & 334 (25.7\%) & \textbf{-1.42} & -10.29 \\
    \bottomrule
  \end{tabular*}
\end{table}

%% file: sections/transfer_tasks.tex
\FloatBarrier
\Needspace{8\baselineskip}
\section{LongBench and RULER: protocol and complete task scores}
\label{app:longbench_extension}
\label{app:logic4_final}
LongBench covers all sixteen English/code tasks (3,750 inputs/model); RULER covers all thirteen tasks at 16k (100 inputs/task). Both benchmarks use two models, SnapKV, dynamic H2O and dynamic PyramidKV, at 40\%/20\% retention. Tables~\ref{tab:longbench_expanded_matrix} and~\ref{tab:ruler13_expanded_matrix} summarize the twelve configurations per benchmark; the following tables give every task score. B/R/C denote Base/RankKV/CriticalKV; 40/20 denote retention percentages. Scores use official task metrics; overall scores weight tasks equally. Intervals use paired source-document bootstrap resampling within task.

SnapKV compresses context before the question, using FP16, SDPA, a 16,384-token input cap, observation window 64 and pooling kernel 5. Both post-processors share its candidate interface and physical budget; CriticalKV uses the authors' implementation. Dynamic hosts use the common-host CriticalKV adaptation (two-stage ratio .5, $\epsilon=10^{-4}$, projected-value norms and shared sink/local protection). Native and dynamic protocols are reported separately. The released manifests identify reused predictions, truncation and run configurations.

\input{sections/longbench_matrix.tex}

\FloatBarrier
\begin{table}[htbp]\centering\small
\setlength{\tabcolsep}{2pt}
\begin{tabular*}{\linewidth}{@{\extracolsep{\fill}}llrrrrrrrr@{}}
\toprule
Dataset & Metric & $n$ & Full & \cellcolor[HTML]{FBEBCF}B40 & \cellcolor[HTML]{D5E8F6}R40 & \cellcolor[HTML]{E8E4F2}C40 & \cellcolor[HTML]{FBEBCF}B20 & \cellcolor[HTML]{D5E8F6}R20 & \cellcolor[HTML]{E8E4F2}C20 \\
\midrule
narrativeqa & F1 & 200 & 25.32 & 24.62 & 25.62 & \textbf{26.95} & 22.72 & \textbf{27.83} & 23.34 \\
qasper & F1 & 200 & 44.13 & 35.63 & \textbf{42.63} & 38.39 & 28.80 & \textbf{33.72} & 30.76 \\
multifieldqa\_en & F1 & 150 & 56.12 & 39.33 & \textbf{50.62} & 47.54 & 29.70 & \textbf{38.02} & 33.10 \\
hotpotqa & F1 & 200 & 57.37 & 53.15 & \textbf{56.62} & 55.33 & 47.31 & \textbf{50.66} & 46.37 \\
2wikimqa & F1 & 200 & 49.74 & 42.13 & 41.54 & \textbf{44.35} & 33.27 & \textbf{37.03} & 35.73 \\
musique & F1 & 200 & 33.18 & 26.72 & \textbf{29.72} & 28.87 & 19.94 & 25.68 & \textbf{26.65} \\
gov\_report & ROUGE-L & 200 & 34.70 & 30.06 & \textbf{31.99} & 31.53 & 27.13 & \textbf{29.12} & 28.87 \\
qmsum & ROUGE-L & 200 & 25.32 & 22.93 & \textbf{23.86} & 23.75 & 21.36 & \textbf{23.33} & 22.60 \\
multi\_news & ROUGE-L & 200 & 26.78 & 24.64 & \textbf{25.54} & 25.24 & 22.20 & \textbf{23.85} & 22.64 \\
trec & Class. acc. & 200 & 72.50 & 58.00 & 58.00 & \textbf{64.00} & 50.50 & 50.00 & \textbf{55.50} \\
triviaqa & F1 & 200 & 91.83 & \textbf{91.90} & 91.40 & \textbf{91.90} & \textbf{91.94} & 91.47 & \textbf{91.94} \\
samsum & ROUGE-L & 200 & 43.79 & 43.38 & \textbf{43.96} & 43.49 & 43.61 & 42.99 & \textbf{43.93} \\
passage\_count & Count & 200 & 9.33 & 7.70 & 6.53 & \textbf{9.40} & 5.54 & 6.17 & \textbf{9.30} \\
passage\_retrieval\_en & Retrieval & 200 & 100.00 & 84.00 & 99.00 & \textbf{99.50} & 54.50 & \textbf{90.50} & 89.00 \\
lcc & CodeSim & 500 & 63.50 & \textbf{64.15} & 62.82 & 61.67 & \textbf{65.03} & 62.51 & 64.10 \\
repobench-p & CodeSim & 500 & 56.38 & 56.06 & \textbf{59.53} & 57.23 & 57.12 & \textbf{58.86} & 56.86 \\
\bottomrule\end{tabular*}
\caption{Bold marks the highest displayed score among B/R/C at each budget, including ties; Full is excluded. Complete LongBench tasks: snap, Llama-3.1-8B. B/R/C denote bare host/RankKV/CriticalKV; 40/20 denote retention percentages. All official inputs and regressions are retained.}
\label{tab:tasks_snap_llama}
\end{table}

\FloatBarrier
\begin{table}[htbp]\centering\small
\setlength{\tabcolsep}{2pt}
\begin{tabular*}{\linewidth}{@{\extracolsep{\fill}}llrrrrrrrr@{}}
\toprule
Dataset & Metric & $n$ & Full & \cellcolor[HTML]{FBEBCF}B40 & \cellcolor[HTML]{D5E8F6}R40 & \cellcolor[HTML]{E8E4F2}C40 & \cellcolor[HTML]{FBEBCF}B20 & \cellcolor[HTML]{D5E8F6}R20 & \cellcolor[HTML]{E8E4F2}C20 \\
\midrule
narrativeqa & F1 & 200 & 26.57 & 22.64 & 23.33 & \textbf{25.69} & 19.39 & 20.28 & \textbf{22.66} \\
qasper & F1 & 200 & 36.84 & 29.82 & \textbf{35.47} & 32.43 & 25.39 & \textbf{31.03} & 28.86 \\
multifieldqa\_en & F1 & 150 & 50.21 & 39.83 & \textbf{47.33} & 46.15 & 31.73 & \textbf{41.48} & 37.13 \\
hotpotqa & F1 & 200 & 50.37 & \textbf{51.31} & 47.14 & 47.93 & 43.43 & 45.15 & \textbf{45.55} \\
2wikimqa & F1 & 200 & 38.42 & 33.91 & \textbf{40.02} & 37.58 & 30.64 & \textbf{36.67} & 34.20 \\
musique & F1 & 200 & 27.94 & 20.22 & \textbf{27.41} & 26.91 & 19.52 & \textbf{21.90} & 19.06 \\
gov\_report & ROUGE-L & 200 & 34.38 & 30.58 & \textbf{33.17} & 32.46 & 27.15 & \textbf{29.85} & 28.95 \\
qmsum & ROUGE-L & 200 & 25.15 & 22.29 & \textbf{24.02} & 23.63 & 20.79 & \textbf{22.59} & 22.09 \\
multi\_news & ROUGE-L & 200 & 26.40 & 24.33 & \textbf{25.83} & 25.09 & 22.48 & \textbf{23.91} & 22.89 \\
trec & Class. acc. & 200 & 75.50 & 63.50 & 63.50 & \textbf{69.50} & 54.50 & 55.00 & \textbf{59.50} \\
triviaqa & F1 & 200 & 88.82 & 89.18 & 88.69 & \textbf{89.31} & 89.32 & \textbf{89.71} & 89.61 \\
samsum & ROUGE-L & 200 & 46.52 & \textbf{46.90} & 45.91 & 46.47 & \textbf{46.80} & 44.88 & 46.13 \\
passage\_count & Count & 200 & 4.50 & 3.00 & 3.00 & \textbf{4.00} & 4.12 & \textbf{4.62} & \textbf{4.62} \\
passage\_retrieval\_en & Retrieval & 200 & 97.50 & 63.50 & \textbf{92.00} & 91.00 & 34.00 & \textbf{72.50} & 56.50 \\
lcc & CodeSim & 500 & 62.38 & \textbf{63.60} & 62.18 & 63.51 & 62.80 & \textbf{63.52} & 62.97 \\
repobench-p & CodeSim & 500 & 59.82 & \textbf{60.91} & 60.73 & 59.27 & 60.44 & \textbf{60.66} & 60.45 \\
\bottomrule\end{tabular*}
\caption{Complete LongBench tasks: snap, Mistral-7B. B/R/C denote bare host/RankKV/CriticalKV; 40/20 denote retention percentages. All official inputs and regressions are retained.}
\label{tab:tasks_snap_second}
\end{table}

\FloatBarrier
\begin{table}[htbp]\centering\small
\setlength{\tabcolsep}{2pt}
\begin{tabular*}{\linewidth}{@{\extracolsep{\fill}}llrrrrrrrr@{}}
\toprule
Dataset & Metric & $n$ & Full & \cellcolor[HTML]{FBEBCF}B40 & \cellcolor[HTML]{D5E8F6}R40 & \cellcolor[HTML]{E8E4F2}C40 & \cellcolor[HTML]{FBEBCF}B20 & \cellcolor[HTML]{D5E8F6}R20 & \cellcolor[HTML]{E8E4F2}C20 \\
\midrule
narrativeqa & F1 & 200 & 25.32 & 24.96 & \textbf{25.17} & 24.88 & 24.57 & 24.56 & \textbf{24.80} \\
qasper & F1 & 200 & 44.13 & 41.17 & 40.93 & \textbf{41.84} & 34.59 & 34.52 & \textbf{35.22} \\
multifieldqa\_en & F1 & 150 & 56.15 & \textbf{54.22} & 54.18 & 53.45 & 47.68 & \textbf{48.98} & 48.71 \\
hotpotqa & F1 & 200 & 57.36 & 57.43 & 57.46 & \textbf{57.78} & 57.41 & 57.28 & \textbf{57.67} \\
2wikimqa & F1 & 200 & 49.74 & 48.93 & \textbf{49.18} & 48.90 & 46.96 & 48.19 & \textbf{48.26} \\
musique & F1 & 200 & 33.18 & 32.28 & \textbf{32.62} & 32.58 & \textbf{31.18} & 30.86 & 30.56 \\
gov\_report & ROUGE-L & 200 & 34.69 & \textbf{32.81} & 32.55 & 32.61 & \textbf{30.18} & 30.03 & 30.08 \\
qmsum & ROUGE-L & 200 & 25.35 & 25.12 & 24.95 & \textbf{25.17} & \textbf{24.59} & 24.37 & 24.33 \\
multi\_news & ROUGE-L & 200 & 26.78 & 24.71 & 24.89 & \textbf{25.04} & \textbf{23.36} & \textbf{23.36} & 23.17 \\
trec & Class. acc. & 200 & 73.00 & 70.00 & 70.00 & \textbf{70.50} & 66.50 & 66.50 & \textbf{67.00} \\
triviaqa & F1 & 200 & 91.83 & 91.33 & \textbf{91.58} & 91.38 & 90.64 & \textbf{90.94} & 90.76 \\
samsum & ROUGE-L & 200 & 43.98 & 42.93 & 42.54 & \textbf{42.99} & 41.81 & \textbf{41.96} & 41.94 \\
passage\_count & Count & 200 & 9.83 & \textbf{9.72} & 9.38 & 9.68 & \textbf{9.38} & 9.05 & \textbf{9.38} \\
passage\_retrieval\_en & Retrieval & 200 & 100.00 & \textbf{98.50} & \textbf{98.50} & 97.00 & 96.50 & \textbf{97.00} & 95.50 \\
lcc & CodeSim & 500 & 63.46 & 63.07 & \textbf{63.17} & 62.67 & 62.45 & 62.35 & \textbf{62.47} \\
repobench-p & CodeSim & 500 & 56.53 & 56.01 & \textbf{56.40} & 56.38 & 54.35 & \textbf{54.94} & 54.82 \\
\bottomrule\end{tabular*}
\caption{Complete LongBench tasks: h2o, Llama-3.1-8B. B/R/C denote bare host/RankKV/CriticalKV; 40/20 denote retention percentages. All official inputs and regressions are retained.}
\label{tab:tasks_h2o_llama}
\end{table}

\FloatBarrier
\begin{table}[htbp]\centering\small
\setlength{\tabcolsep}{2pt}
\begin{tabular*}{\linewidth}{@{\extracolsep{\fill}}llrrrrrrrr@{}}
\toprule
Dataset & Metric & $n$ & Full & \cellcolor[HTML]{FBEBCF}B40 & \cellcolor[HTML]{D5E8F6}R40 & \cellcolor[HTML]{E8E4F2}C40 & \cellcolor[HTML]{FBEBCF}B20 & \cellcolor[HTML]{D5E8F6}R20 & \cellcolor[HTML]{E8E4F2}C20 \\
\midrule
narrativeqa & F1 & 200 & 26.95 & \textbf{26.62} & 26.31 & 26.46 & 25.25 & 25.12 & \textbf{26.51} \\
qasper & F1 & 200 & 36.69 & 34.44 & 34.74 & \textbf{34.85} & 31.30 & 30.88 & \textbf{31.70} \\
multifieldqa\_en & F1 & 150 & 50.31 & 46.51 & \textbf{46.92} & 46.14 & \textbf{43.09} & 41.70 & 42.20 \\
hotpotqa & F1 & 200 & 50.67 & 49.71 & \textbf{50.25} & 49.86 & 49.44 & \textbf{49.54} & 49.37 \\
2wikimqa & F1 & 200 & 38.42 & 36.17 & \textbf{37.67} & 36.01 & 35.18 & \textbf{35.71} & 35.10 \\
musique & F1 & 200 & 27.94 & \textbf{27.76} & 25.98 & 27.43 & 24.98 & 24.84 & \textbf{26.31} \\
gov\_report & ROUGE-L & 200 & 34.48 & \textbf{33.13} & 32.02 & 32.62 & \textbf{31.25} & 29.70 & 31.01 \\
qmsum & ROUGE-L & 200 & 25.12 & 24.55 & \textbf{24.63} & 24.30 & 23.55 & 24.23 & \textbf{24.27} \\
multi\_news & ROUGE-L & 200 & 26.37 & \textbf{25.37} & 25.14 & 25.23 & \textbf{23.56} & 23.22 & 23.51 \\
trec & Class. acc. & 200 & 75.50 & \textbf{75.50} & \textbf{75.50} & 75.00 & 73.50 & 73.00 & \textbf{74.00} \\
triviaqa & F1 & 200 & 89.07 & \textbf{90.31} & 90.01 & 90.14 & \textbf{89.62} & 89.26 & 89.12 \\
samsum & ROUGE-L & 200 & 46.66 & 44.66 & \textbf{45.22} & 44.69 & \textbf{44.74} & 44.56 & 44.30 \\
passage\_count & Count & 200 & 4.50 & \textbf{4.50} & 4.00 & \textbf{4.50} & \textbf{5.00} & 3.50 & 4.50 \\
passage\_retrieval\_en & Retrieval & 200 & 97.50 & \textbf{93.50} & 65.50 & 85.00 & \textbf{65.00} & 48.50 & 58.50 \\
lcc & CodeSim & 500 & 62.35 & \textbf{62.05} & 61.48 & 61.74 & \textbf{61.01} & 60.38 & 60.63 \\
repobench-p & CodeSim & 500 & 59.87 & 59.02 & 59.33 & \textbf{59.41} & 59.02 & 58.72 & \textbf{59.85} \\
\bottomrule\end{tabular*}
\caption{Complete LongBench tasks: h2o, Mistral-7B. B/R/C denote bare host/RankKV/CriticalKV; 40/20 denote retention percentages. All official inputs and regressions are retained.}
\label{tab:tasks_h2o_second}
\end{table}

\FloatBarrier
\begin{table}[htbp]\centering\small
\setlength{\tabcolsep}{2pt}
\begin{tabular*}{\linewidth}{@{\extracolsep{\fill}}llrrrrrrrr@{}}
\toprule
Dataset & Metric & $n$ & Full & \cellcolor[HTML]{FBEBCF}B40 & \cellcolor[HTML]{D5E8F6}R40 & \cellcolor[HTML]{E8E4F2}C40 & \cellcolor[HTML]{FBEBCF}B20 & \cellcolor[HTML]{D5E8F6}R20 & \cellcolor[HTML]{E8E4F2}C20 \\
\midrule
narrativeqa & F1 & 200 & 25.32 & 25.46 & \textbf{25.66} & 25.10 & 24.44 & 24.36 & \textbf{24.48} \\
qasper & F1 & 200 & 44.13 & 40.17 & 39.90 & \textbf{41.07} & 34.15 & \textbf{34.30} & 34.19 \\
multifieldqa\_en & F1 & 150 & 56.15 & 52.22 & 53.68 & \textbf{53.74} & \textbf{48.32} & 48.04 & 47.42 \\
hotpotqa & F1 & 200 & 57.36 & \textbf{57.42} & 57.19 & 57.37 & 56.15 & \textbf{56.76} & 56.54 \\
2wikimqa & F1 & 200 & 49.74 & 48.97 & 48.21 & \textbf{49.77} & 46.33 & \textbf{47.08} & 46.38 \\
musique & F1 & 200 & 33.18 & 32.00 & 33.11 & \textbf{33.53} & 31.42 & 31.42 & \textbf{31.79} \\
gov\_report & ROUGE-L & 200 & 34.69 & \textbf{32.19} & 32.09 & 32.17 & 29.70 & \textbf{29.86} & 29.75 \\
qmsum & ROUGE-L & 200 & 25.35 & 25.31 & \textbf{25.49} & 25.10 & 24.57 & 24.63 & \textbf{24.82} \\
multi\_news & ROUGE-L & 200 & 26.78 & 24.75 & \textbf{24.88} & 24.70 & \textbf{23.40} & 23.34 & 23.22 \\
trec & Class. acc. & 200 & 73.00 & \textbf{71.50} & \textbf{71.50} & \textbf{71.50} & 66.50 & 66.50 & \textbf{67.00} \\
triviaqa & F1 & 200 & 91.83 & \textbf{91.73} & 91.58 & 91.52 & 89.75 & 90.25 & \textbf{90.35} \\
samsum & ROUGE-L & 200 & 43.98 & 42.40 & 42.63 & \textbf{42.64} & \textbf{41.64} & 41.63 & 41.59 \\
passage\_count & Count & 200 & 9.83 & \textbf{9.60} & 9.38 & \textbf{9.60} & 9.22 & 9.22 & \textbf{9.38} \\
passage\_retrieval\_en & Retrieval & 200 & 100.00 & \textbf{97.50} & \textbf{97.50} & \textbf{97.50} & \textbf{98.00} & \textbf{98.00} & 95.67 \\
lcc & CodeSim & 500 & 63.46 & 62.42 & 62.40 & \textbf{62.62} & 61.83 & 61.79 & \textbf{61.98} \\
repobench-p & CodeSim & 500 & 56.53 & 55.19 & \textbf{55.47} & 55.41 & 54.16 & \textbf{54.21} & 53.67 \\
\bottomrule\end{tabular*}
\caption{Complete LongBench tasks: pyramidkv, Llama-3.1-8B. B/R/C denote bare host/RankKV/CriticalKV; 40/20 denote retention percentages. All official inputs and regressions are retained.}
\label{tab:tasks_pyramidkv_llama}
\end{table}

\FloatBarrier
\begin{table}[htbp]\centering\small
\setlength{\tabcolsep}{2pt}
\begin{tabular*}{\linewidth}{@{\extracolsep{\fill}}llrrrrrrrr@{}}
\toprule
Dataset & Metric & $n$ & Full & \cellcolor[HTML]{FBEBCF}B40 & \cellcolor[HTML]{D5E8F6}R40 & \cellcolor[HTML]{E8E4F2}C40 & \cellcolor[HTML]{FBEBCF}B20 & \cellcolor[HTML]{D5E8F6}R20 & \cellcolor[HTML]{E8E4F2}C20 \\
\midrule
narrativeqa & F1 & 200 & 26.95 & \textbf{26.72} & 26.48 & 26.71 & 25.63 & 25.34 & \textbf{26.09} \\
qasper & F1 & 200 & 36.69 & 33.90 & \textbf{34.77} & 34.20 & \textbf{30.86} & 28.72 & 30.75 \\
multifieldqa\_en & F1 & 150 & 50.31 & 45.69 & 45.16 & \textbf{46.76} & 40.44 & 38.50 & \textbf{41.99} \\
hotpotqa & F1 & 200 & 50.67 & \textbf{50.09} & 48.56 & 49.96 & 48.53 & 47.59 & \textbf{49.02} \\
2wikimqa & F1 & 200 & 38.42 & 36.54 & \textbf{38.31} & 36.06 & 35.35 & 35.45 & \textbf{35.55} \\
musique & F1 & 200 & 27.94 & \textbf{26.59} & 25.58 & 25.82 & \textbf{24.93} & 22.82 & 24.69 \\
gov\_report & ROUGE-L & 200 & 34.48 & 32.28 & 31.59 & \textbf{32.74} & 30.44 & 29.09 & \textbf{30.74} \\
qmsum & ROUGE-L & 200 & 25.12 & 24.18 & \textbf{24.66} & 24.45 & 23.94 & 23.44 & \textbf{24.12} \\
multi\_news & ROUGE-L & 200 & 26.37 & \textbf{25.10} & 24.86 & 25.02 & \textbf{23.52} & 23.18 & 23.37 \\
trec & Class. acc. & 200 & 75.50 & \textbf{75.50} & \textbf{75.50} & \textbf{75.50} & 73.00 & 72.50 & \textbf{73.50} \\
triviaqa & F1 & 200 & 89.07 & 90.31 & 89.96 & \textbf{90.81} & 89.23 & 88.50 & \textbf{89.56} \\
samsum & ROUGE-L & 200 & 46.66 & 44.97 & \textbf{45.84} & 44.68 & 44.65 & 44.72 & \textbf{45.17} \\
passage\_count & Count & 200 & 4.50 & \textbf{4.50} & 3.50 & \textbf{4.50} & 4.50 & 3.00 & \textbf{5.00} \\
passage\_retrieval\_en & Retrieval & 200 & 97.50 & \textbf{89.00} & 58.50 & 78.00 & \textbf{62.50} & 51.00 & 54.50 \\
lcc & CodeSim & 500 & 62.35 & 60.65 & \textbf{60.92} & 60.47 & 60.55 & 60.62 & \textbf{60.86} \\
repobench-p & CodeSim & 500 & 59.87 & \textbf{59.28} & 58.93 & 59.07 & 58.38 & 57.73 & \textbf{58.42} \\
\bottomrule\end{tabular*}
\caption{Complete LongBench tasks: pyramidkv, Mistral-7B. B/R/C denote bare host/RankKV/CriticalKV; 40/20 denote retention percentages. All official inputs and regressions are retained.}
\label{tab:tasks_pyramidkv_second}
\end{table}

\FloatBarrier
\input{sections/ruler13_matrix100.tex}

%% file: sections/longbench_matrix.tex
\FloatBarrier
\begin{table}[htbp]
\centering\small
\setlength{\tabcolsep}{3pt}
\begin{tabular*}{\linewidth}{@{\extracolsep{\fill}}lrrrrrr@{}}
\toprule
Model/keep & Full & \cellcolor[HTML]{FBEBCF}Base & \cellcolor[HTML]{D5E8F6}RankKV & \cellcolor[HTML]{E8E4F2}CriticalKV & $\Delta$ & 95\% CI \\
\midrule
\multicolumn{7}{@{}l}{\textit{SnapKV}} \\[2pt]
Llama/40\% & 49.37 & 44.03 & \textbf{46.84} & 46.82 & +0.02 & [-0.71, +0.75] \\
Llama/20\% & 49.37 & 38.79 & \textbf{43.23} & 42.54 & +0.69 & [-0.18, +1.55] \\
Mistral/40\% & 46.96 & 41.60 & 44.99 & \textbf{45.06} & -0.07 & [-0.82, +0.66] \\
Mistral/20\% & 46.96 & 37.03 & \textbf{41.48} & 40.07 & +1.41 & [+0.56, +2.25] \\
\midrule
\multicolumn{7}{@{}l}{\textit{dynamic H2O}} \\[2pt]
Llama/40\% & 49.46 & 48.33 & \textbf{48.34} & 48.30 & +0.04 & [-0.22, +0.30] \\
Llama/20\% & 49.46 & 46.38 & \textbf{46.55} & 46.54 & +0.01 & [-0.27, +0.30] \\
Mistral/40\% & 47.03 & \textbf{45.86} & 44.04 & 45.21 & -1.17 & [-1.65, -0.69] \\
Mistral/20\% & 47.03 & \textbf{42.84} & 41.43 & 42.55 & -1.12 & [-1.63, -0.63] \\
\midrule
\multicolumn{7}{@{}l}{\textit{dynamic PyramidKV}} \\[2pt]
Llama/40\% & 49.46 & 48.05 & 48.17 & \textbf{48.33} & -0.17 & [-0.42, +0.08] \\
Llama/20\% & 49.46 & 46.22 & \textbf{46.34} & 46.14 & +0.20 & [-0.10, +0.50] \\
Mistral/40\% & 47.03 & \textbf{45.33} & 43.32 & 44.67 & -1.35 & [-1.91, -0.82] \\
Mistral/20\% & 47.03 & \textbf{42.28} & 40.76 & 42.08 & -1.32 & [-1.89, -0.76] \\
\bottomrule
\end{tabular*}
\caption{All twelve LongBench settings: 16 English/code tasks, 3,750 inputs per configuration. Scores are official task-equal means. Bold marks the highest displayed compressed score, including ties; Full is excluded. $\Delta$ is RankKV minus CriticalKV. Intervals are exploratory pointwise paired within-task document-cluster bootstrap intervals. SnapKV and dynamic H2O/PyramidKV use separate protocols; dynamic CriticalKV is an adaptation.}
\label{tab:longbench_expanded_matrix}
\end{table}

%% file: sections/ruler13_matrix100.tex
\FloatBarrier
\begin{table}[htbp]
\centering\small
\setlength{\tabcolsep}{3pt}
\begin{tabular*}{\linewidth}{@{\extracolsep{\fill}}lrrrrrr@{}}
\toprule
Model/keep & Full & \cellcolor[HTML]{FBEBCF}Base & \cellcolor[HTML]{D5E8F6}RankKV & \cellcolor[HTML]{E8E4F2}CriticalKV & $\Delta$ & 95\% CI \\
\midrule
\multicolumn{7}{@{}l}{\textit{SnapKV}} \\[2pt]
Llama/40\% & 93.24 & 45.23 & \textbf{75.28} & 67.48 & +7.80 & [+6.12, +9.50] \\
Llama/20\% & 93.24 & 31.16 & \textbf{58.25} & 46.73 & +11.51 & [+9.61, +13.35] \\
Mistral/40\% & 90.07 & 31.05 & \textbf{56.29} & 47.09 & +9.20 & [+7.08, +11.35] \\
Mistral/20\% & 90.07 & 24.51 & \textbf{36.14} & 29.82 & +6.32 & [+4.47, +8.07] \\
\midrule
\multicolumn{7}{@{}l}{\textit{dynamic H2O}} \\[2pt]
Llama/40\% & 93.23 & 58.75 & 62.33 & \textbf{66.58} & -4.25 & [-5.49, -3.00] \\
Llama/20\% & 93.23 & \textbf{42.06} & 41.81 & 41.67 & +0.14 & [-0.81, +1.14] \\
Mistral/40\% & 90.13 & \textbf{39.67} & 39.23 & 39.63 & -0.41 & [-1.41, +0.60] \\
Mistral/20\% & 90.13 & 34.64 & 34.02 & \textbf{35.77} & -1.75 & [-2.74, -0.78] \\
\midrule
\multicolumn{7}{@{}l}{\textit{dynamic PyramidKV}} \\[2pt]
Llama/40\% & 93.23 & 52.18 & 53.24 & \textbf{58.26} & -5.02 & [-6.44, -3.61] \\
Llama/20\% & 93.23 & \textbf{38.03} & 36.51 & 37.80 & -1.30 & [-2.19, -0.44] \\
Mistral/40\% & 90.13 & 35.96 & \textbf{38.67} & 37.71 & +0.96 & [-0.16, +2.08] \\
Mistral/20\% & 90.13 & 32.89 & 31.23 & \textbf{33.85} & -2.62 & [-3.61, -1.65] \\
\bottomrule
\end{tabular*}
\caption{All twelve RULER settings: 13 tasks, 100 inputs/task, 16k. Scores are official task-equal means. Bold marks the highest displayed compressed score, including ties; Full is excluded. $\Delta$ is RankKV minus CriticalKV. Intervals are exploratory pointwise paired within-task document-cluster bootstrap intervals. SnapKV and dynamic H2O/PyramidKV use separate protocols; dynamic CriticalKV is an adaptation.}
\label{tab:ruler13_expanded_matrix}
\end{table}

\FloatBarrier
\begin{table}[htbp]
\centering\small
\setlength{\tabcolsep}{3pt}
\begin{tabular*}{\linewidth}{@{\extracolsep{\fill}}lrrrrrrrr@{}}
\toprule
Task & $n$ & Full & \cellcolor[HTML]{FBEBCF}B40 & \cellcolor[HTML]{D5E8F6}R40 & \cellcolor[HTML]{E8E4F2}C40 & \cellcolor[HTML]{FBEBCF}B20 & \cellcolor[HTML]{D5E8F6}R20 & \cellcolor[HTML]{E8E4F2}C20 \\
\midrule
niah\_single\_1 & 100 & 100.00 & 99.00 & \textbf{100.00} & 98.00 & 97.00 & \textbf{100.00} & 94.00 \\
niah\_single\_2 & 100 & 100.00 & 45.00 & \textbf{98.00} & 93.00 & 21.00 & \textbf{95.00} & 68.00 \\
niah\_single\_3 & 100 & 100.00 & 1.00 & \textbf{41.00} & 19.00 & 1.00 & \textbf{5.00} & 1.00 \\
niah\_multikey\_1 & 100 & 100.00 & 47.00 & \textbf{98.00} & 97.00 & 24.00 & \textbf{88.00} & 60.00 \\
niah\_multikey\_2 & 100 & 100.00 & 29.00 & \textbf{60.00} & 38.00 & 7.00 & \textbf{13.00} & 11.00 \\
niah\_multikey\_3 & 100 & 99.00 & \textbf{14.00} & 4.00 & 7.00 & 2.00 & 0.00 & \textbf{3.00} \\
niah\_multivalue & 100 & 99.75 & 22.25 & \textbf{94.75} & 88.00 & 11.25 & \textbf{78.25} & 48.00 \\
niah\_multiquery & 100 & 98.25 & 43.25 & \textbf{96.00} & 95.50 & 23.25 & \textbf{89.75} & 70.50 \\
vt & 100 & 100.00 & 91.20 & \textbf{99.20} & 94.80 & 72.80 & \textbf{93.20} & 80.40 \\
cwe & 100 & 84.40 & 23.90 & \textbf{72.00} & 49.60 & 1.50 & \textbf{27.00} & 11.30 \\
fwe & 100 & 89.67 & 84.33 & \textbf{89.67} & 88.33 & 72.33 & \textbf{77.00} & 76.33 \\
qa\_1 & 100 & 85.00 & 36.00 & \textbf{74.00} & 61.00 & 28.00 & \textbf{52.00} & 38.00 \\
qa\_2 & 100 & 56.00 & \textbf{52.00} & \textbf{52.00} & 48.00 & 44.00 & 39.00 & \textbf{46.00} \\
\bottomrule
\end{tabular*}
\caption{Complete RULER task scores: Llama, SnapKV, 100 inputs/task, 16k. B/R/C denote Base/RankKV/CriticalKV; 40/20 denote retention percentages. Bold marks the highest displayed B/R/C score at each budget, including ties; Full is excluded.}
\label{tab:ruler13_llama_snapkv}
\label{tab:logic4_ruler13}
\end{table}

\FloatBarrier
\begin{table}[htbp]
\centering\small
\setlength{\tabcolsep}{3pt}
\begin{tabular*}{\linewidth}{@{\extracolsep{\fill}}lrrrrrrrr@{}}
\toprule
Task & $n$ & Full & \cellcolor[HTML]{FBEBCF}B40 & \cellcolor[HTML]{D5E8F6}R40 & \cellcolor[HTML]{E8E4F2}C40 & \cellcolor[HTML]{FBEBCF}B20 & \cellcolor[HTML]{D5E8F6}R20 & \cellcolor[HTML]{E8E4F2}C20 \\
\midrule
niah\_single\_1 & 100 & 92.00 & 51.00 & \textbf{55.00} & 54.00 & 40.00 & \textbf{61.00} & 41.00 \\
niah\_single\_2 & 100 & 99.00 & 9.00 & \textbf{80.00} & 63.00 & 4.00 & \textbf{27.00} & 15.00 \\
niah\_single\_3 & 100 & 100.00 & 2.00 & \textbf{7.00} & 4.00 & \textbf{0.00} & \textbf{0.00} & \textbf{0.00} \\
niah\_multikey\_1 & 100 & 99.00 & 16.00 & \textbf{76.00} & 53.00 & 10.00 & \textbf{24.00} & 16.00 \\
niah\_multikey\_2 & 100 & 99.00 & \textbf{17.00} & 13.00 & \textbf{17.00} & \textbf{6.00} & 3.00 & 5.00 \\
niah\_multikey\_3 & 100 & 89.00 & \textbf{11.00} & 1.00 & 8.00 & 0.00 & 1.00 & \textbf{2.00} \\
niah\_multivalue & 100 & 90.25 & 8.25 & \textbf{60.50} & 39.75 & 7.00 & \textbf{26.75} & 10.25 \\
niah\_multiquery & 100 & 90.50 & 14.75 & \textbf{60.50} & 43.50 & 10.00 & \textbf{16.25} & 15.25 \\
vt & 100 & 97.80 & 15.20 & \textbf{94.40} & 50.20 & 12.00 & \textbf{64.80} & 38.40 \\
cwe & 100 & 91.30 & 85.10 & \textbf{88.70} & \textbf{88.70} & 73.60 & 81.70 & \textbf{82.40} \\
fwe & 100 & 95.00 & 91.33 & \textbf{94.67} & 94.00 & \textbf{90.00} & 87.33 & 89.33 \\
qa\_1 & 100 & 78.00 & 40.00 & \textbf{60.00} & 50.00 & 28.00 & \textbf{37.00} & 30.00 \\
qa\_2 & 100 & 50.00 & 43.00 & 41.00 & \textbf{47.00} & 38.00 & 40.00 & \textbf{43.00} \\
\bottomrule
\end{tabular*}
\caption{Complete RULER task scores: Mistral, SnapKV, 100 inputs/task, 16k. B/R/C denote Base/RankKV/CriticalKV; 40/20 denote retention percentages. Bold marks the highest displayed B/R/C score at each budget, including ties; Full is excluded.}
\label{tab:ruler13_mistral_snapkv}
\end{table}

\FloatBarrier
\begin{table}[htbp]
\centering\small
\setlength{\tabcolsep}{3pt}
\begin{tabular*}{\linewidth}{@{\extracolsep{\fill}}lrrrrrrrr@{}}
\toprule
Task & $n$ & Full & \cellcolor[HTML]{FBEBCF}B40 & \cellcolor[HTML]{D5E8F6}R40 & \cellcolor[HTML]{E8E4F2}C40 & \cellcolor[HTML]{FBEBCF}B20 & \cellcolor[HTML]{D5E8F6}R20 & \cellcolor[HTML]{E8E4F2}C20 \\
\midrule
niah\_single\_1 & 100 & 100.00 & \textbf{100.00} & \textbf{100.00} & \textbf{100.00} & \textbf{100.00} & \textbf{100.00} & \textbf{100.00} \\
niah\_single\_2 & 100 & 100.00 & 57.00 & 59.00 & \textbf{79.00} & \textbf{12.00} & 10.00 & 10.00 \\
niah\_single\_3 & 100 & 100.00 & \textbf{1.00} & \textbf{1.00} & \textbf{1.00} & \textbf{1.00} & \textbf{1.00} & \textbf{1.00} \\
niah\_multikey\_1 & 100 & 100.00 & 56.00 & 73.00 & \textbf{77.00} & 27.00 & \textbf{30.00} & 25.00 \\
niah\_multikey\_2 & 100 & 100.00 & 58.00 & 78.00 & \textbf{88.00} & 17.00 & 17.00 & \textbf{21.00} \\
niah\_multikey\_3 & 100 & 99.00 & 7.00 & \textbf{8.00} & 3.00 & \textbf{3.00} & \textbf{3.00} & \textbf{3.00} \\
niah\_multivalue & 100 & 99.75 & 53.50 & 55.00 & \textbf{61.75} & 22.00 & \textbf{22.75} & 20.00 \\
niah\_multiquery & 100 & 98.25 & 43.00 & 54.25 & \textbf{64.50} & 13.75 & \textbf{15.00} & 13.75 \\
vt & 100 & 100.00 & \textbf{100.00} & \textbf{100.00} & \textbf{100.00} & 98.60 & 99.00 & \textbf{99.60} \\
cwe & 100 & 84.30 & 78.60 & 70.00 & \textbf{79.60} & \textbf{60.80} & 49.50 & 53.70 \\
fwe & 100 & 89.67 & \textbf{87.67} & 85.00 & 85.67 & 80.67 & 82.33 & \textbf{84.67} \\
qa\_1 & 100 & 85.00 & 70.00 & \textbf{75.00} & 72.00 & 64.00 & \textbf{66.00} & 63.00 \\
qa\_2 & 100 & 56.00 & 52.00 & 52.00 & \textbf{54.00} & 47.00 & \textbf{48.00} & 47.00 \\
\bottomrule
\end{tabular*}
\caption{Complete RULER task scores: Llama, dynamic H2O, 100 inputs/task, 16k. B/R/C denote Base/RankKV/CriticalKV; 40/20 denote retention percentages. Bold marks the highest displayed B/R/C score at each budget, including ties; Full is excluded.}
\label{tab:ruler13_llama_h2o}
\end{table}

\FloatBarrier
\begin{table}[htbp]
\centering\small
\setlength{\tabcolsep}{3pt}
\begin{tabular*}{\linewidth}{@{\extracolsep{\fill}}lrrrrrrrr@{}}
\toprule
Task & $n$ & Full & \cellcolor[HTML]{FBEBCF}B40 & \cellcolor[HTML]{D5E8F6}R40 & \cellcolor[HTML]{E8E4F2}C40 & \cellcolor[HTML]{FBEBCF}B20 & \cellcolor[HTML]{D5E8F6}R20 & \cellcolor[HTML]{E8E4F2}C20 \\
\midrule
niah\_single\_1 & 100 & 93.00 & \textbf{96.00} & 89.00 & 93.00 & 89.00 & 75.00 & \textbf{93.00} \\
niah\_single\_2 & 100 & 99.00 & 1.00 & \textbf{5.00} & 3.00 & \textbf{1.00} & \textbf{1.00} & \textbf{1.00} \\
niah\_single\_3 & 100 & 100.00 & \textbf{0.00} & \textbf{0.00} & \textbf{0.00} & \textbf{0.00} & \textbf{0.00} & \textbf{0.00} \\
niah\_multikey\_1 & 100 & 99.00 & 10.00 & 13.00 & \textbf{14.00} & 5.00 & \textbf{7.00} & 6.00 \\
niah\_multikey\_2 & 100 & 99.00 & \textbf{8.00} & 5.00 & 5.00 & \textbf{4.00} & 3.00 & \textbf{4.00} \\
niah\_multikey\_3 & 100 & 89.00 & \textbf{5.00} & 1.00 & 3.00 & \textbf{1.00} & \textbf{1.00} & \textbf{1.00} \\
niah\_multivalue & 100 & 90.25 & \textbf{8.25} & 5.00 & 5.75 & 1.75 & \textbf{2.00} & 1.50 \\
niah\_multiquery & 100 & 90.25 & \textbf{9.00} & 3.50 & 4.75 & 2.00 & \textbf{2.75} & 2.25 \\
vt & 100 & 97.80 & \textbf{97.40} & 94.60 & 96.40 & 95.00 & 87.80 & \textbf{95.60} \\
cwe & 100 & 91.40 & 84.00 & 83.50 & \textbf{88.00} & 69.20 & 67.40 & \textbf{73.70} \\
fwe & 100 & 95.00 & \textbf{92.00} & 90.33 & 90.33 & 85.33 & \textbf{88.33} & 88.00 \\
qa\_1 & 100 & 78.00 & 61.00 & \textbf{73.00} & 69.00 & 56.00 & \textbf{62.00} & 57.00 \\
qa\_2 & 100 & 50.00 & 44.00 & \textbf{47.00} & 43.00 & 41.00 & \textbf{45.00} & 42.00 \\
\bottomrule
\end{tabular*}
\caption{Complete RULER task scores: Mistral, dynamic H2O, 100 inputs/task, 16k. B/R/C denote Base/RankKV/CriticalKV; 40/20 denote retention percentages. Bold marks the highest displayed B/R/C score at each budget, including ties; Full is excluded.}
\label{tab:ruler13_mistral_h2o}
\end{table}

\FloatBarrier
\begin{table}[htbp]
\centering\small
\setlength{\tabcolsep}{3pt}
\begin{tabular*}{\linewidth}{@{\extracolsep{\fill}}lrrrrrrrr@{}}
\toprule
Task & $n$ & Full & \cellcolor[HTML]{FBEBCF}B40 & \cellcolor[HTML]{D5E8F6}R40 & \cellcolor[HTML]{E8E4F2}C40 & \cellcolor[HTML]{FBEBCF}B20 & \cellcolor[HTML]{D5E8F6}R20 & \cellcolor[HTML]{E8E4F2}C20 \\
\midrule
niah\_single\_1 & 100 & 100.00 & \textbf{100.00} & \textbf{100.00} & \textbf{100.00} & \textbf{100.00} & \textbf{100.00} & \textbf{100.00} \\
niah\_single\_2 & 100 & 100.00 & 61.00 & 58.00 & \textbf{80.00} & \textbf{9.00} & 8.00 & \textbf{9.00} \\
niah\_single\_3 & 100 & 100.00 & \textbf{1.00} & \textbf{1.00} & \textbf{1.00} & \textbf{1.00} & \textbf{1.00} & \textbf{1.00} \\
niah\_multikey\_1 & 100 & 100.00 & 41.00 & 50.00 & \textbf{52.00} & \textbf{20.00} & \textbf{20.00} & \textbf{20.00} \\
niah\_multikey\_2 & 100 & 100.00 & 36.00 & 46.00 & \textbf{72.00} & 8.00 & 11.00 & \textbf{12.00} \\
niah\_multikey\_3 & 100 & 99.00 & 7.00 & \textbf{8.00} & 5.00 & \textbf{3.00} & \textbf{3.00} & \textbf{3.00} \\
niah\_multivalue & 100 & 99.75 & 38.50 & 44.50 & \textbf{46.75} & 14.25 & 14.00 & \textbf{15.75} \\
niah\_multiquery & 100 & 98.25 & 37.25 & 38.75 & \textbf{40.75} & 11.75 & 11.75 & \textbf{12.00} \\
vt & 100 & 100.00 & 99.20 & \textbf{100.00} & 99.80 & 97.80 & 97.80 & \textbf{98.20} \\
cwe & 100 & 84.30 & \textbf{61.00} & 45.50 & 58.10 & \textbf{44.30} & 31.70 & 33.50 \\
fwe & 100 & 89.67 & \textbf{81.33} & 79.33 & 80.00 & \textbf{76.33} & 68.33 & 75.00 \\
qa\_1 & 100 & 85.00 & 67.00 & \textbf{71.00} & 70.00 & 62.00 & 61.00 & \textbf{64.00} \\
qa\_2 & 100 & 56.00 & 48.00 & 50.00 & \textbf{52.00} & 47.00 & 47.00 & \textbf{48.00} \\
\bottomrule
\end{tabular*}
\caption{Complete RULER task scores: Llama, dynamic PyramidKV, 100 inputs/task, 16k. B/R/C denote Base/RankKV/CriticalKV; 40/20 denote retention percentages. Bold marks the highest displayed B/R/C score at each budget, including ties; Full is excluded.}
\label{tab:ruler13_llama_pyramidkv}
\end{table}

\FloatBarrier
\begin{table}[htbp]
\centering\small
\setlength{\tabcolsep}{3pt}
\begin{tabular*}{\linewidth}{@{\extracolsep{\fill}}lrrrrrrrr@{}}
\toprule
Task & $n$ & Full & \cellcolor[HTML]{FBEBCF}B40 & \cellcolor[HTML]{D5E8F6}R40 & \cellcolor[HTML]{E8E4F2}C40 & \cellcolor[HTML]{FBEBCF}B20 & \cellcolor[HTML]{D5E8F6}R20 & \cellcolor[HTML]{E8E4F2}C20 \\
\midrule
niah\_single\_1 & 100 & 93.00 & \textbf{93.00} & 90.00 & 92.00 & 90.00 & 73.00 & \textbf{93.00} \\
niah\_single\_2 & 100 & 99.00 & 1.00 & \textbf{12.00} & 2.00 & \textbf{1.00} & \textbf{1.00} & \textbf{1.00} \\
niah\_single\_3 & 100 & 100.00 & \textbf{0.00} & \textbf{0.00} & \textbf{0.00} & \textbf{0.00} & \textbf{0.00} & \textbf{0.00} \\
niah\_multikey\_1 & 100 & 99.00 & 8.00 & \textbf{16.00} & 14.00 & 5.00 & 5.00 & \textbf{6.00} \\
niah\_multikey\_2 & 100 & 99.00 & \textbf{5.00} & 3.00 & 4.00 & \textbf{4.00} & 3.00 & \textbf{4.00} \\
niah\_multikey\_3 & 100 & 89.00 & \textbf{4.00} & 1.00 & 2.00 & \textbf{1.00} & \textbf{1.00} & \textbf{1.00} \\
niah\_multivalue & 100 & 90.00 & 4.50 & \textbf{5.75} & \textbf{5.75} & 1.50 & \textbf{3.25} & 1.25 \\
niah\_multiquery & 100 & 90.25 & 4.75 & \textbf{7.50} & 4.50 & 2.00 & \textbf{2.50} & 2.00 \\
vt & 100 & 97.80 & 96.40 & 93.00 & \textbf{96.60} & 92.60 & 86.20 & \textbf{93.80} \\
cwe & 100 & 91.70 & 62.80 & 73.40 & \textbf{73.70} & 51.20 & 46.70 & \textbf{54.30} \\
fwe & 100 & 95.00 & 85.00 & 88.00 & \textbf{88.67} & 84.33 & 83.33 & \textbf{84.67} \\
qa\_1 & 100 & 78.00 & 59.00 & \textbf{67.00} & 63.00 & 54.00 & \textbf{56.00} & 55.00 \\
qa\_2 & 100 & 50.00 & 44.00 & \textbf{46.00} & 44.00 & 41.00 & \textbf{45.00} & 44.00 \\
\bottomrule
\end{tabular*}
\caption{Complete RULER task scores: Mistral, dynamic PyramidKV, 100 inputs/task, 16k. B/R/C denote Base/RankKV/CriticalKV; 40/20 denote retention percentages. Bold marks the highest displayed B/R/C score at each budget, including ties; Full is excluded.}
\label{tab:ruler13_mistral_pyramidkv}
\end{table}

%% file: sections/theory.tex
\FloatBarrier
\Needspace{8\baselineskip}
\begingroup
\setlength{\parskip}{0pt}
\everydisplay{\abovedisplayskip=2pt \belowdisplayskip=2pt \abovedisplayshortskip=2pt \belowdisplayshortskip=2pt}
\section{Coverage rationale}
\label{app:editorial_statistics}
\subsection{Projected-value perturbation and attention coverage}
\label{app:coverage_bound}
Fix one attention distribution $A_i\ge0$, $\sum_iA_i=1$, and projected values $\mathcal V_{i,:}=V_{i,:}W^O$. A nonempty mask $N_i\in\{0,1\}$ retains absolute mass $p_S=\sum_iN_iA_i>0$. After deletion and renormalization, $o=\sum_iA_i\mathcal V_{i,:}$ and $o_S=p_S^{-1}\sum_iN_iA_i\mathcal V_{i,:}$.

\begin{proposition}[Retained mass and projected-value contribution]
Writing $T_S=\sum_iN_iA_i\|\mathcal V_{i,:}\|_1$ and $C=\sum_iA_i\|\mathcal V_{i,:}\|_1$, the fixed-attention output perturbation satisfies
\[
\mathcal L=\|o-o_S\|_1\le (C-T_S)+\frac{1-p_S}{p_S}T_S
=C-\left(2-\frac{1}{p_S}\right)T_S.
\]
This is the retained-mass bound of CriticalKV~\citep{feng2025criticalkv}, Theorem 3.3.
\end{proposition}
\begin{proof}
Subtracting the renormalized retained contribution gives
\[
o-o_S=\sum_{N_i=0}A_i\mathcal V_{i,:}
-\frac{1-p_S}{p_S}\sum_{N_i=1}A_i\mathcal V_{i,:}.
\]
The triangle inequality bounds the two terms by $C-T_S$ and $(1-p_S)T_S/p_S$, respectively.
\end{proof}

\paragraph{Uniform bound from retained attention mass.}
Let $M=\max_i\|\mathcal V_{i,:}\|_1$. Then $C-T_S\le M(1-p_S)$ and $T_S\le Mp_S$. Substituting these two bounds into the same decomposition gives
\[
\begin{aligned}
\mathcal L
&\le M(1-p_S)+\frac{1-p_S}{p_S}Mp_S\\
&=2M(1-p_S).
\end{aligned}
\]
The value-dependent bound retains the actual token norms; this uniform bound eliminates them and isolates the monotone role of absolute retained mass. Both follow from the same fixed-attention assumptions.

\paragraph{The meaning of one half.}
In the value-dependent bound, $2-1/p_S>0$ precisely when $p_S>1/2$. At a fixed such mass, increasing $T_S$ lowers the bound; for $T_S>0$, the bound is below $C$. At $p_S=1/2$ it equals $C$, while below one half the value term adds to $C$. CriticalKV fixes first-stage mass $\sigma>1/2$ and optimizes its relaxed second-stage bound with coefficient $2-1/\sigma$ (Assumption 3.4 and Theorem 3.5). By contrast, the uniform bound $2M(1-p_S)$ decreases throughout $0<p_S\le1$ and discards the value differences; minimizing it alone favors maximum attention coverage. Thus the half-mass condition explains the value term's sign, whereas the uniform bound explains the effect of coverage. Across keep sets, both $p_S$ and $T_S$ change, and upper-bound ordering need not match actual errors. Neither bound makes one half necessary for good generation: identical projected values give zero perturbation at any positive mass.

\paragraph{From the coverage floor to the trade-off coefficient.}
If host scores are proportional to this same attention and $p_* = \sum_{i\in S^*}A_i>0$, then
\[
\NDCG(S,S^*)=\frac{p_S}{p_*}\ge\delta
\quad\Longrightarrow\quad
p_S\ge\delta p_*,\qquad
\mathcal L\le2M(1-\delta p_*).
\]
Hence $\delta p_*>1/2$ is sufficient to certify the positive-coefficient regime of the value-dependent bound. It is stronger than $\delta>1/2$ and cannot be certified by a relative floor when $p_*\le1/2$. With a common protected set of mass $p_P$ and host editable mass $p_{*,E}$, the corresponding sufficient condition is $p_P+\delta p_{*,E}>1/2$.

The floor $\delta$ limits coverage loss; $\mu$ controls the score $a_i+\mu v_i$. RankKV increases $\mu$ within the coverage-feasible region, rather than requiring a lower bound on $\mu$. Lemma~\ref{lem:monotone} explains why larger $\mu$ can trade attention for auxiliary value. The implemented $v_i$ is a surrogate, not necessarily the projected norm in $T_S$. Actual host scores accumulate queries and heads and may be transformed, so their relative floor does not in general certify current-query absolute mass. The condition above is a conditional interpretation, not an additional algorithmic constraint or a generated-quality guarantee; the intervention trade-off is evaluated empirically.

\paragraph{Finite-search convention.}
The algorithm probes a finite set of coefficients and returns a feasible endpoint. The ideal continuous boundary written as a maximum in \cref{eq:rankkv_problem} is more generally a supremum, potentially unbounded or unattained; the implementation need not attain it or equality with the floor. Zero-mass cases and $\delta=1$ preserve the host. The operative guarantee is feasibility within the score family, not optimality over all keep sets or task scores.

\endgroup

%% file: sections/repetition_sensitivity.tex
\clearpage
\section{Repetition-penalty sensitivity}
\label{app:ns_sensitivity}

\paragraph{NativeScore and repetition penalty.}
For ROUGE-L $x$ and $r=\operatorname{Rep4}$, each output is scored by
\[
  \mathrm{NS}=x\,g(r),\qquad
  g(r)=\begin{cases}
    1, & r\le 0.3,\\
    (1-r)/0.7, & r>0.3.
  \end{cases}
\]
Rep4 is one minus the fraction of distinct overlapping word 4-grams after lowercasing and replacing punctuation with spaces (zero for fewer than four words). All methods and Full KV use this rule before aggregation. Removing the penalty gives NS$=$ROUGE-L.

\begin{figure}[htbp]
  \centering
  \includegraphics[width=\linewidth]{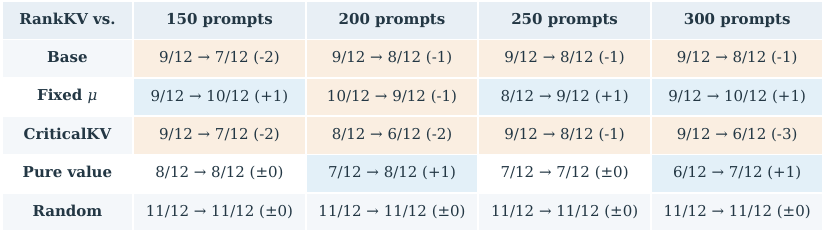}
  \caption{RankKV FRI wins before $\to$ after removing the NS penalty: wins/12 settings and signed net changes, including zero. Blue: more wins; orange: fewer; unshaded: unchanged. These are point comparisons on nested samples, not independent repetitions.}
  \label{fig:ns_penalty_wins}
\end{figure}

\paragraph{Overall FRI with and without the penalty.}
\Cref{fig:ns_penalty_wins} changes only NS to ROUGE-L for each method and Full KV. Outputs, inputs, FactRecall, source support and aggregation are unchanged: within-task ratios of means, then equal averaging across three tasks. Nested 150/200/250/300 subsets match \cref{tab:nested_fri_wins}. RankKV retains majority point wins over Base and fixed $\mu$ at every endpoint, and 11/12 over Random throughout. At 300 inputs, wins over Base, fixed $\mu$, CriticalKV and pure value change from 9/12, 9/12, 9/12 and 6/12 to 8/12, 10/12, 6/12 and 7/12.

\begin{figure}[p]
  \centering
  \includegraphics[width=\linewidth,height=0.875\textheight,keepaspectratio]{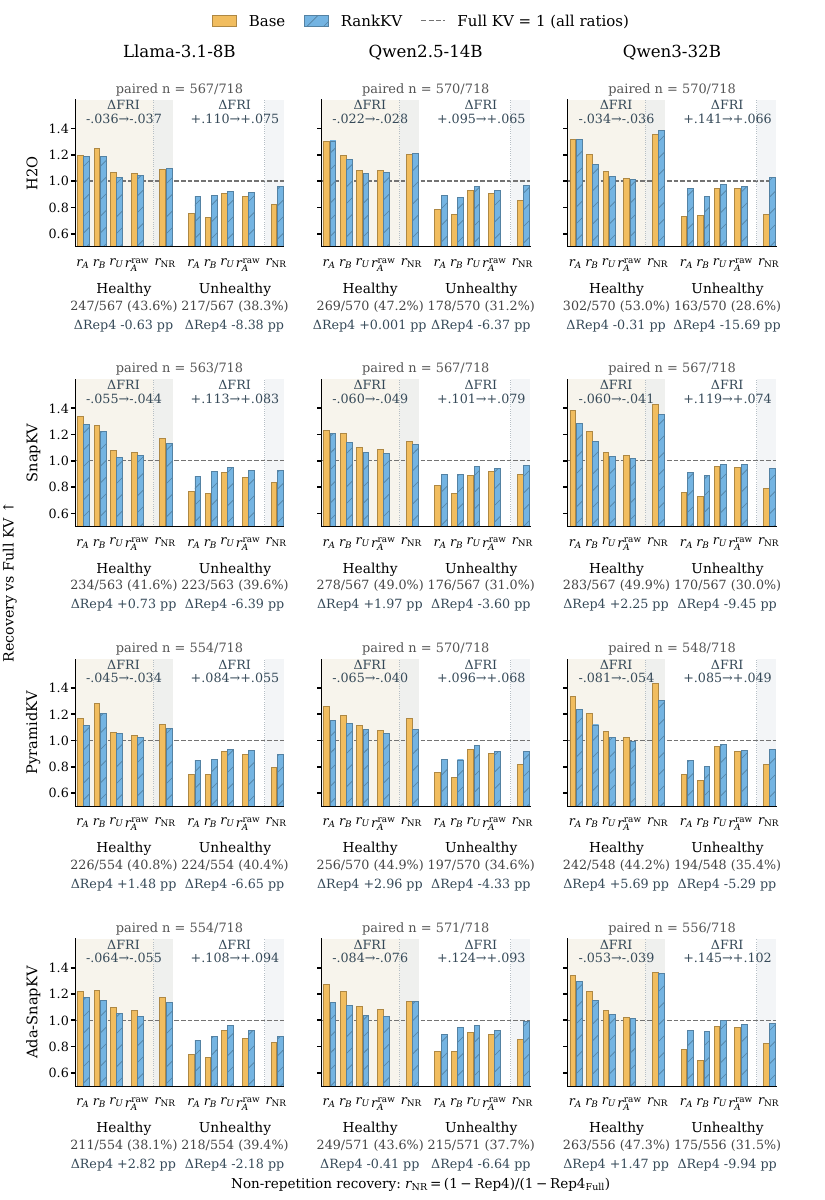}
  \caption{Fixed-group component recovery and repetition across twelve settings. Orange: Base; hatched blue: RankKV. Cream marks Healthy. Bars show mean per-prompt Full-relative ratios for NS ($r_A$), FactRecall ($r_B$), source support ($r_U$), unpenalized NS ($r_A^{\mathrm{raw}}$), and non-repetition ($r_{\mathrm{NR}}$). All five share the Full$=1$ reference, and higher is better. Counts and shares use the original finite pairs of \cref{fig:q2,fig:q2_wraps}. $\Delta\FRI$ shows mean paired per-prompt gains with $\to$ without the penalty. $\Delta$Rep4 is the group-mean RankKV-minus-Base difference in percentage points; negative means less repetition. The raw mean and normalized ratio weight prompts differently.}
  \label{fig:ns_penalty_groups}
\end{figure}

\paragraph{Fixed-group recovery and repetition.}
\Cref{fig:ns_penalty_groups} extends \cref{fig:q2,fig:q2_wraps} to twelve settings (including H2O), adding unpenalized NS recovery $r_A^{\mathrm{raw}}$ and non-repetition recovery $r_{\mathrm{NR}}=(1-\operatorname{Rep4})/(1-\operatorname{Rep4}_{\mathrm{Full}})$. NR denotes non-repetition; $r_{\mathrm{NR}}$ is excluded from FRI. We retain Base-defined Healthy/Unhealthy groups and positive finite pairs from 718 prompts/model. Ratios use each prompt's Full-KV reference before group averaging. $\Delta$Rep4 uses ordinary group means (percentage points). These groups differ from \cref{fig:ns_penalty_wins}'s nested subsets.

Without the penalty, Unhealthy-group NS recovery and mean per-prompt $\Delta\FRI_{\mathrm{raw}}$ improve in 12/12 settings, with smaller FRI gains. In all 24 H/U groups, absolute unpenalized NS recovery-ratio changes are smaller than FactRecall's. Unhealthy Rep4 falls 2.18--15.69 percentage points in all twelve settings. Healthy Rep4 falls in three and rises in nine (one negligibly), while unpenalized NS recovery declines in all twelve, showing preservation costs.

\begin{table}[htbp]
  \centering\small
  \setlength{\tabcolsep}{9pt}
  \begin{tabular}{lrr}
  \toprule
  Method & \shortstack{Rep4 wins against\\five alternatives} & \shortstack{RankKV Rep4 wins\\versus method}\\
  \midrule
  RankKV & \textbf{38/60} & \blankcell\\
  Random & \textbf{38/60} & 6/12\\
  Pure value & 34/60 & 6/12\\
  Fixed $\mu$ & 26/60 & 8/12\\
  CriticalKV & 24/60 & 9/12\\
  Base & 20/60 & 9/12\\
  \bottomrule
  \end{tabular}
  \caption{Rep4 wins on 300 paired inputs/setting (lower is better, full precision), equally averaging the three task means. Each method has $12\times5=60$ comparisons, not independent trials. Pure-value and Random outputs are shared across hosts. Bold: largest total.}
  \label{tab:rep4_direct}
\end{table}

\clearpage
